\documentclass[12pt,letterpaper]{article}
\usepackage[margin=0.9in,footskip=28pt]{geometry}
\usepackage[T1]{fontenc}
\usepackage{tgtermes,tgheros}

\usepackage{graphicx,xcolor,enumitem,lineno,fancyhdr,lastpage}
\usepackage{tikz}
\usetikzlibrary{arrows.meta,shapes.geometric}
\usepackage{amsmath,amssymb,booktabs,tabularx,array,multirow,float,placeins}
\usepackage[linesnumbered,ruled,vlined]{algorithm2e}
\DontPrintSemicolon
\SetKwInOut{Input}{Input}
  \SetKwInOut{Output}{Output}

\usepackage[labelfont={bf,it},labelsep=period]{caption}
\usepackage[colorlinks=true,urlcolor=blue,linkcolor=black,citecolor=blue]{hyperref}
\makeatletter
\renewcommand{\subsubsection}{\@startsection{subsubsection}{3}{\z@}%
  {-1.5ex \@plus -.4ex \@minus -.2ex}{.1pt}%
  {\normalfont\normalsize\itshape}}
\let\originalciteformat\@cite
\renewcommand{\@cite}[2]{\textcolor{blue}{\originalciteformat{#1}{#2}}}
\makeatother
\setlist{leftmargin=*,topsep=0.3em,itemsep=0.25em,parsep=0.25em}
  \SetAlgorithmName{Alg.}{Alg.}{List of Algorithms}

\newcommand{\planner}{HBT\textsuperscript{*}}
\newcommand{\xallow}{X_{\mathrm{allow}}}

\newcommand{\algline}[2]{\hyperlink{abc.#1.#2}{Alg.~\ref*{alg:#1},~line~#2}}

\definecolor{TablePaper}{HTML}{EEEEEE}
\newcommand{\PaperTableText}{\fontsize{9}{12}\selectfont}
\DeclareCaptionFont{paperTableCaption}{\fontsize{10}{13}\selectfont}
\newsavebox{\TablePanelBox}
\newenvironment{tablepanel}{%
  \begin{lrbox}{\TablePanelBox}\begin{minipage}{\linewidth}%
  \PaperTableText
  \renewcommand{\arraystretch}{1}%
  \setlength{\extrarowheight}{0pt}%
  \setlength{\aboverulesep}{2pt}%
  \setlength{\belowrulesep}{2pt}%
  \captionsetup{font=paperTableCaption,labelfont=bf,justification=raggedright,singlelinecheck=false,position=top,skip=6pt}%
  \setlength{\heavyrulewidth}{0.9pt}%
  \setlength{\lightrulewidth}{0.85pt}%
  \setlength{\cmidrulewidth}{0.45pt}%
  \renewcommand{\bottomrule}{\specialrule{0.55pt}{\aboverulesep}{0pt}}%
}{%
  \end{minipage}\end{lrbox}%
  \setlength{\fboxsep}{9pt}%
  \noindent\makebox[\linewidth][c]{\colorbox{TablePaper}{\usebox{\TablePanelBox}}}\par
}
\newenvironment{paperTable}{\begin{table}[H]\begin{tablepanel}}%
  {\end{tablepanel}\end{table}}

\begin{document}
% !TeX root = ../main.tex
\hypersetup{pdftitle={Honeybee-Inspired Delayed-Credit Recruitment for High-DOF Robotic Manipulation in Confined Spaces}}
\hypersetup{pdfauthor={Liding Zhang, Yijia Chen, Teng Sun, Fan Wu, Zhenshan Bing, Jian Huang, Zhonghua Miao, Alois Knoll}}
\nolinenumbers
\thispagestyle{empty}
\begingroup
\setlength{\unitlength}{1bp}
\AddToHookNext{shipout/foreground}{%
\put(109,-109){\includegraphics[width=180.75bp,height=76.5bp]{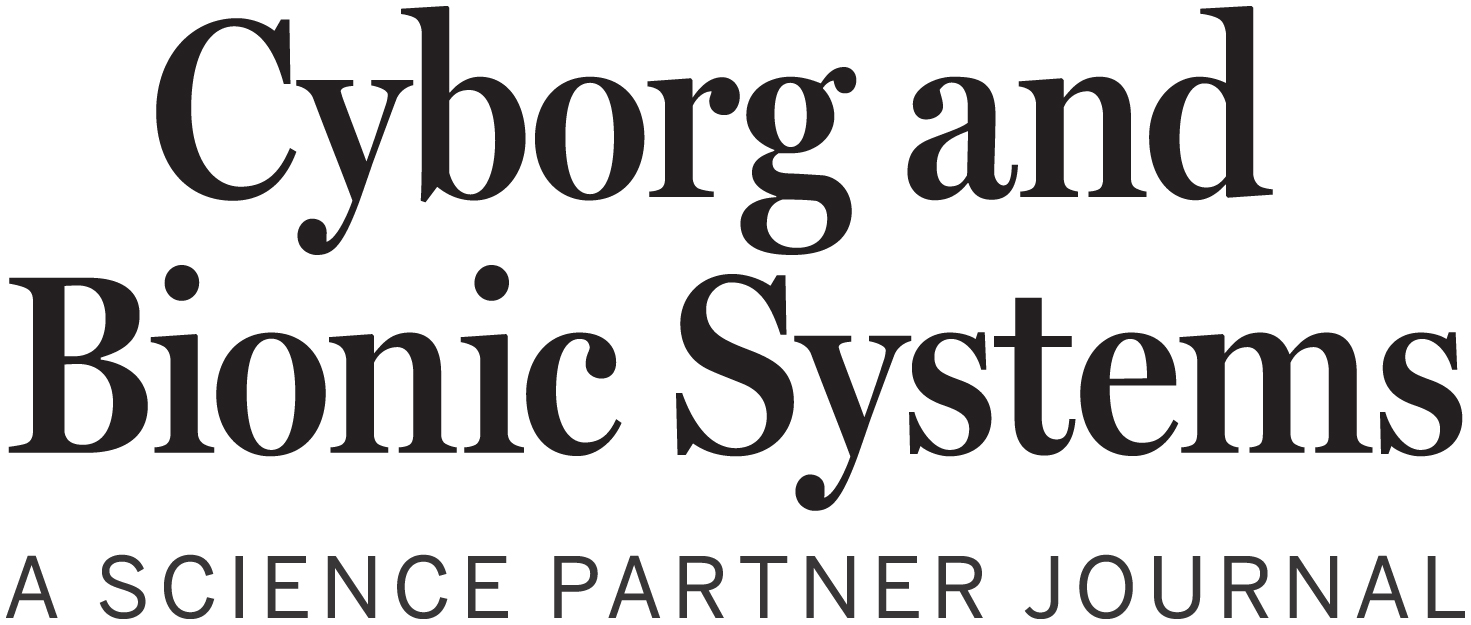}}%
\put(355,-109){\includegraphics[width=182.25bp,height=45bp]{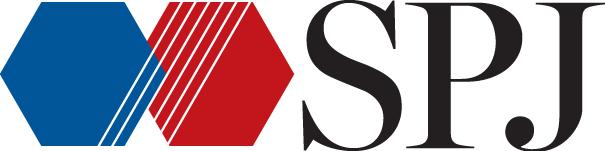}}%
\put(64.8,-162){\fontsize{18bp}{16bp}\selectfont \bfseries Honeybee-Inspired Delayed-Credit Recruitment for}%
\put(64.8,-183){\fontsize{18bp}{16bp}\selectfont \bfseries High-DOF Robotic Manipulation in Confined Spaces}%
\put(64.8,-209){\fontsize{12bp}{16bp}\selectfont \bfseries \mbox{Liding Zhang\textsuperscript{1,2,5}}, \mbox{Yijia Chen\textsuperscript{1,5}}, \mbox{Teng Sun\textsuperscript{1,5,*}}, \mbox{Fan Wu\textsuperscript{1,5}},}%
\put(64.8,-225){\fontsize{12bp}{16bp}\selectfont \bfseries \mbox{Zhenshan Bing\textsuperscript{3,2}}, \mbox{Jian Huang\textsuperscript{4}}, \mbox{Zhonghua Miao\textsuperscript{1,5}}, \mbox{Alois Knoll\textsuperscript{2}}, {Life Fellow, IEEE}}%
\put(64.8,-249){\fontsize{10.5bp}{16bp}\selectfont \makebox[1.2em][l]{\textsuperscript{1}}School of Mechatronics Engineering and Automation, Shanghai University, Shanghai, China}%
\put(64.8,-266){\fontsize{10.5bp}{16bp}\selectfont \makebox[1.2em][l]{\textsuperscript{2}}School of Computation, Information and Technology, Technical University of Munich, Munich, Germany}%
\put(64.8,-283){\fontsize{10.5bp}{16bp}\selectfont \makebox[1.2em][l]{\textsuperscript{3}}School of Intelligence Science and Technology, Nanjing University (Suzhou Campus), Suzhou, China}%
\put(64.8,-300){\fontsize{10.5bp}{16bp}\selectfont \makebox[1.2em][l]{\textsuperscript{4}}School of Artificial Intelligence and Automation, Huazhong University of Science and Technology (HUST),}%
\put(64.8,-313){\fontsize{10.5bp}{16bp}\selectfont \hspace{1.2em}Wuhan, China}%
\put(64.8,-330){\fontsize{10.5bp}{16bp}\selectfont \makebox[1.2em][l]{\textsuperscript{5}}SHU General Intelligent Robotics Research Institute, Shanghai University, Shanghai, China}%
\put(64.8,-347){\fontsize{10.5bp}{16bp}\selectfont \textsuperscript{*}Address correspondence to: \href{mailto:sunny315@shu.edu.cn}{\textcolor[HTML]{0066B3}{sunny315@shu.edu.cn}}~(T.S.)}%
\put(64.8,-371){\fontsize{12bp}{16bp}\selectfont \bfseries Abstract}%
\put(64.8,-391){\fontsize{12bp}{16bp}\selectfont Honeybee colonies continually explore multiple patches across a wide area while recruiting foragers}%
\put(64.8,-407){\fontsize{12bp}{16bp}\selectfont to specific, nectar-rich sites. In continuous, high-dimensional configuration spaces, the randomness}%
\put(64.8,-423){\fontsize{12bp}{16bp}\selectfont of sampling-based motion planning can leave critical regions such as narrow passages}%
\put(64.8,-439){\fontsize{12bp}{16bp}\selectfont underexplored. Honeybee recruitment suggests a way to direct more samples to these regions while}%
\put(64.8,-455){\fontsize{12bp}{16bp}\selectfont continuing to explore the wider space. In this article, we propose Honeybee Tree (\planner{}), a motion}%
\put(64.8,-471){\fontsize{12bp}{16bp}\selectfont planner that, inspired by how honeybees recruit foragers, allocates samples to regions using}%
\put(64.8,-487){\fontsize{12bp}{16bp}\selectfont feedback from the search. Employed bees test alternative region centers, and onlookers allocate}%
\put(64.8,-503){\fontsize{12bp}{16bp}\selectfont samples based on shared estimates of regional quality. Moreover, \planner{} uses delayed credit}%
\put(64.8,-519){\fontsize{12bp}{16bp}\selectfont assignment to update these estimates when samples from earlier batches extend reachability or}%
\put(64.8,-535){\fontsize{12bp}{16bp}\selectfont reduce path cost. \planner{} also attempts to connect the start and goal trees within a time limit. A}%
\put(64.8,-551){\fontsize{12bp}{16bp}\selectfont successful connection supplies the initial upper bound on path cost for informed sampling. These}%
\put(64.8,-567){\fontsize{12bp}{16bp}\selectfont mechanisms aim to accelerate the search for feasible paths and improve path quality under a fixed}%
\put(64.8,-583){\fontsize{12bp}{16bp}\selectfont time limit. A series of simulations and real-world experiments showed that, in terms of median}%
\put(64.8,-599){\fontsize{12bp}{16bp}\selectfont initial solution time and cost, \planner{} outperforms existing single-query, sampling-based planners for}%
\put(64.8,-615){\fontsize{12bp}{16bp}\selectfont problems in $\mathbb{R}^{4}$ to $\mathbb{R}^{32}$ and achieves high planning success rates across three real-world robotic}%
\put(64.8,-631){\fontsize{12bp}{16bp}\selectfont manipulation tasks. A website showcasing our method and experimental results is available at:}%
\put(64.8,-647){\fontsize{12bp}{16bp}\selectfont \href{https://robotzld-lab.github.io/HoneyBee_Tree}{\textcolor[HTML]{00559A}{https://robotzld-lab.github.io/HoneyBee\_Tree}}}%
\put(64.8,-694){\fontsize{12bp}{16bp}\selectfont \textbf{Keywords}\hspace{.45em}honeybee-inspired recruitment, bio-inspired regional sampling, delayed credit assignment,}%
\put(64.8,-710){\fontsize{12bp}{16bp}\selectfont sampling-based motion planning, high-DOF robotic manipulation}%
}
\null\clearpage
\endgroup

% !TeX root = ../main.tex
\section{INTRODUCTION}
\begingroup
\setlength{\parskip}{0.22em}

Honeybees efficiently forage across vast and complex environments by balancing the exploration of new food sources with the exploitation of promising ones. A similar balance is essential in robot motion planning, where the objective is to find a collision-free path from a start configuration to a goal set and minimize its cost within a given time limit \cite{cspace,rrtstar}. Achieving this balance is particularly challenging for high-DOF manipulators operating in confined environments \cite{marcucciGCS,ichnowskiGrasp}. Each independent joint variable adds a dimension to the configuration space (C-space), while collision avoidance requires considering the geometry and relative positions of robot links \cite{chenSelfModel,hiraoTwoArms}. Even when two configurations are collision-free, the motion between them may intersect an obstacle. Repeated motion validation can account for a substantial portion of the planning time.

Classical graph search algorithms, such as Dijkstra's algorithm \cite{dijkstra} and A* \cite{astar}, require a discrete representation of the continuous C-space. A coarse grid can miss narrow passages, whereas uniform refinement causes the number of vertices to grow exponentially with dimensionality \cite{lavalle,informed}.

Sampling-based planners approximate the configuration space without constructing a uniform grid. A Probabilistic Roadmap (PRM) attempts to connect nearby collision-free samples, whereas a Rapidly-exploring Random Tree (RRT) incrementally expands toward sampled configurations \cite{prm,rrt,orthey,zhangreview}. RRT-Connect accelerates feasible path discovery through bidirectional tree expansion \cite{rrtconnect} and has been applied to robotic manipulation tasks \cite{mengHandover}. RRT* improves path quality by rewiring the tree when lower-cost connections become available \cite{rrtstar}.

With a fixed planning time limit, the sampling distribution affects how quickly the planner finds a feasible path and how much it can improve that path in the remaining time. Sparse sampling in a narrow passage can delay the first connection. Once a path is available, Informed RRT* uses its cost to restrict sampling to configurations that could lie on a better path \cite{informed,irrt}. Even within this smaller domain, the planner may draw too few samples near the passage to find a shorter route.

The contribution of an individual sample may also take time to emerge. A sample in the passage may remain disconnected from the search tree until a later batch supplies nearby configurations. Scoring its source region at the end of the batch that generated it could therefore underestimate the region's value. The planner can use feedback from later batches to reassess the region and adjust the allocation of samples in the next batch.

\subsection{Related Work}

We first review how informed planners prioritize connections and how non-uniform samplers select regions to explore. We then examine how collective foraging can guide the allocation of samples among regions and how delayed feedback can inform that allocation.

\subsubsection{Informed sampling-based motion planning}

Optimal Probabilistic Roadmap (PRM*) and RRT* refine a roadmap or tree as samples arrive \cite{rrtstar,aoreview}. Fast Marching Tree (FMT*) instead expands a tree over a fixed batch in order of cost to come \cite{fmt}. The neighborhood of each state can be adaptively adjusted using elliptical regions~\cite{zhang2025apt}. Batch Informed Trees (BIT*) combines informed batch sampling with a heuristic search similar to Lifelong Planning A* (LPA*). It ranks candidate edges by estimated solution cost and refines an implicit random geometric graph with each new batch \cite{bit,lpa}. Alternatively, fully connected graphs eliminate the need for nearest-neighbor queries~\cite{wilson2025fcit}. Advanced Batch Informed Trees (ABIT*) uses heuristic inflation and search truncation to control the amount of search effort at each graph resolution \cite{abit}.

Directional filtering and directional cost heuristics can guide the selection of candidate edges~\cite{zhang2025dit}. Searching from the goal provides another way to prioritize connections. In RRT-Connect, joining the two trees yields a feasible path whose cost provides an upper bound for informed sampling \cite{rrtconnect}. In Adaptively Informed Trees (AIT*), the reverse search estimates the cost to go and guides the forward search \cite{aiticra}. Adaptive heuristics can also guide symmetric bidirectional search~\cite{li2023biait}. Effort Informed Trees (EIT*) also estimates the work required to validate candidate paths so that the forward search can avoid unnecessary collision checks \cite{ait}. In multiquery planning, reusing previously validated connections can further reduce collision-checking effort~\cite{hartmann2023eirm}.

When the graph needs further refinement, Flexible Informed Trees (FIT*) uses the current solution cost and its lower bound to determine the size of the next batch \cite{fit}. For a given batch size, where the samples fall determines which new connections the planner can attempt.

\subsubsection{Non-uniform sampling methods}

Obstacle geometry provides a direct cue for placing samples. Gaussian sampling draws a pair of nearby configurations and retains the free one when the other is in collision \cite{gaussian}. The bridge test favors narrow passages by retaining a collision-free midpoint between two configurations in collision \cite{bridgetest}.

Search outcomes can also guide sample placement. Before an initial solution is found, prior cost estimates can define an estimated informed set to guide adaptive sampling~\cite{zhang2025mit}. Adaptive Dynamic-Domain RRT adjusts the sampling radius around a vertex according to the outcome of an extension from that vertex \cite{dynamicrrt}. Once a path is available, Guided Incremental Local Densification (GuILD) selects beacons along it and increases sampling density in local subsets of the informed set \cite{guild}. Local subset optimization can also be combined with tree grafting to improve bidirectional connectivity~\cite{zhang2025g3t}. When several regions appear promising, the planner must decide how to divide a finite batch among them.

\subsubsection{Bio-inspired sampling and optimization}

Collective foraging offers a model for this allocation decision. In ant colony optimization~(ACO), pheromone updates influence how often ants follow a route \cite{ant,daiaco}. Other bio-inspired planners use a genetic algorithm~(GA) or grey wolf optimization~(GWO) to refine paths based on fitness \cite{haoga,hougwo}. Genetic programming has also been employed to evolve heuristic functions that incorporate environmental information into motion planning~\cite{ZHANG25GIT}.

Recent bio-inspired optimizers use different strategies to balance exploration and local refinement. Star-nosed mole optimization~(SNMO) combines parallel exploration with focused foraging~\cite{snmo}. The Swift Flight Optimizer~(SFO) uses three flight modes and a restart strategy triggered by stagnation~\cite{sfo2025}.

Cui et al.~\cite{pathabc} applied multi-objective artificial bee colony~(ABC) optimization to candidate paths for mobile robots. Lu et al.~\cite{hfabc} developed a multi-stage ABC algorithm~(HFABC) for clustering that uses a dynamic divide-and-conquer strategy to balance global and local search. In ABC, employed bees explore the neighborhoods of known food sources, onlookers select sources by quality, and scouts seek alternatives when a source stagnates \cite{abcreport,abc}.

Honeybees adjust how often they revisit a food source and recruit nestmates according to its profitability~\cite{seeley}. Fig.~\ref{fig:honeybee-foraging} illustrates how returning foragers convey information about the sources they have visited and influence where other bees forage.

\begingroup
\setlength{\intextsep}{5pt}
\begin{figure}[H]
\centering
\includegraphics[width=0.78\linewidth]{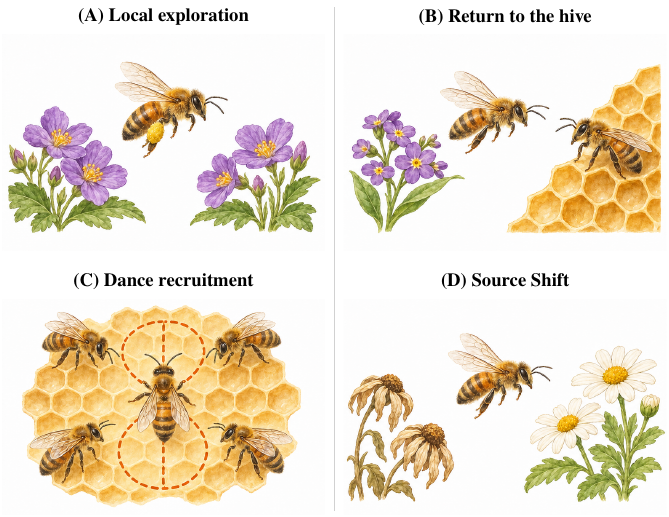}
\captionsetup{font=small,skip=4pt}
\caption{Honeybee foraging and recruitment. (A) A forager explores nearby flowers. (B) It returns to the hive after collecting food. (C) A returning forager may recruit nestmates to a profitable source through a waggle dance. (D) As the yield of a source declines, a forager may switch to another source.}
\label{fig:honeybee-foraging}
\end{figure}
\endgroup

For batch sampling, a food source can represent a region of configuration space. Recruitment then allocates samples among regions according to their estimated quality. The challenge is to estimate that quality when the search has yet to use some of the samples a region supplied.

\subsubsection{Delayed credit assignment}

Research on delayed feedback addresses two aspects of this problem. Joulani et al. studied how a learner can continue to select actions while feedback from earlier choices is pending \cite{delayedbandits}. Arjona-Medina et al. addressed the complementary problem of assigning credit once a reward arrives. Their method, Return Decomposition for Delayed Rewards (RUDDER), redistributes the return to earlier decisions that contributed to it \cite{rudder}.

A batch planner therefore needs a criterion for when to evaluate a sample and a way to trace a later connection or reduction in path cost to the region that supplied it.

\endgroup
\subsection{Proposed Method and Contributions}

To address these challenges, we propose Honeybee Tree (\planner{}), a sampling-based motion planner inspired by honeybee foraging. \planner{} treats local sampling regions in configuration space as food sources and evaluates their quality by tracking how samples contribute to subsequent searches. It then uses a honeybee-inspired recruitment mechanism to allocate samples among regions. \planner{} also uses symmetric and asymmetric search to find and refine a feasible path. Fig.~\ref{fig:region} illustrates the overall planning framework of \planner{}.

\begingroup\setlength{\intextsep}{6pt}\begin{figure}[H]
\centering
\includegraphics[trim=15bp 18bp 18bp 9bp,clip,width=\linewidth]{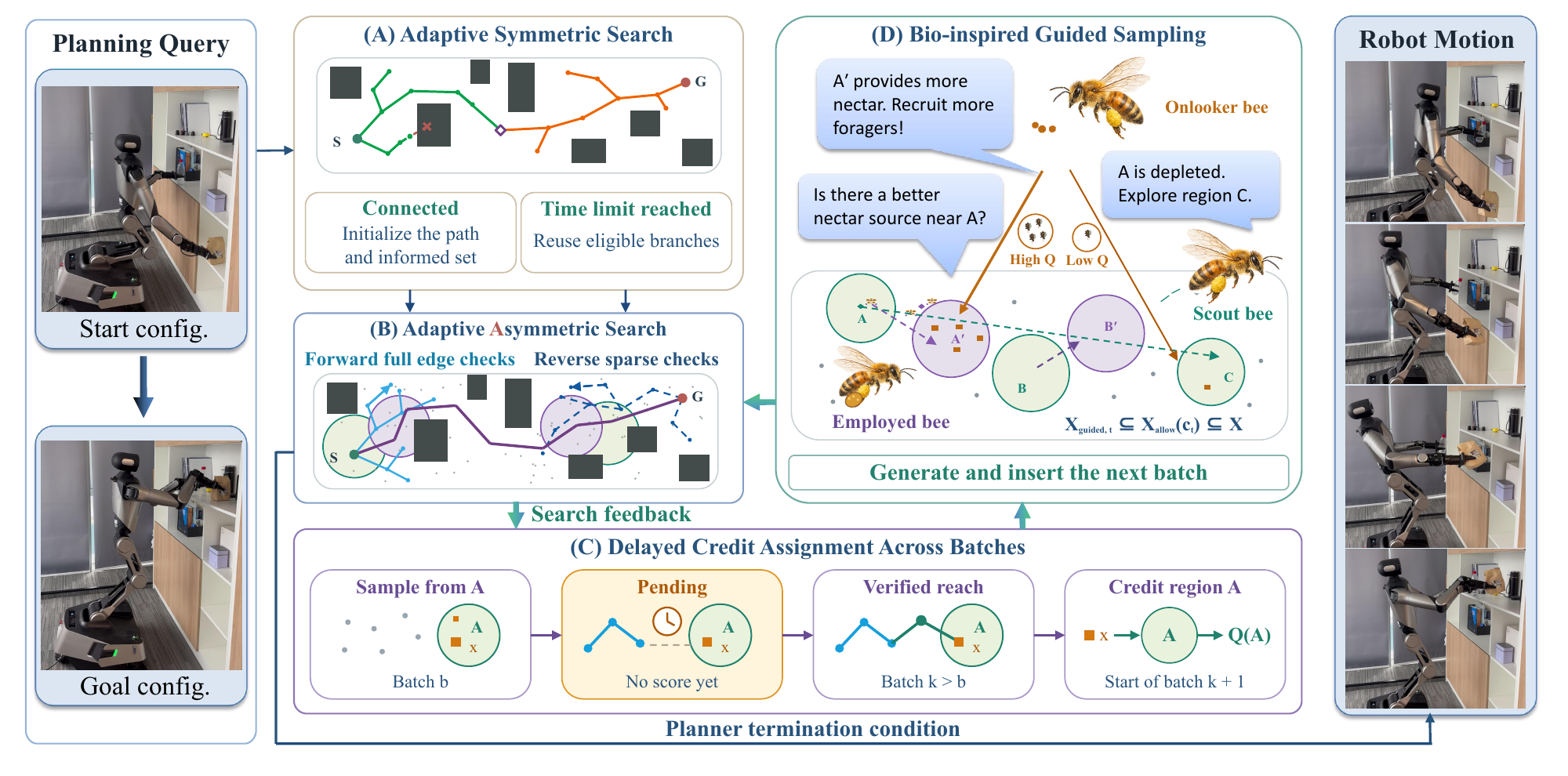}
\captionsetup{font=small}
\caption{Planning workflow of \planner{}. (A) Adaptive symmetric search extends the start and goal trees under a time limit. (B) Adaptive asymmetric search prioritizes sparse reverse checks. When reverse search pauses, forward search can validate a candidate edge in full. (C) In this example, sample $x$ from batch $b$ remains unscored until reached in batch $k>b$. Region A receives credit at the start of batch $k+1$. (D) The bee colony uses regional feedback to allocate the next batch.}
\label{fig:region}
\end{figure}\endgroup

The main contributions of this article are summarized as follows.
\begin{enumerate}[nosep]
\item \textbf{Honeybee-inspired regional sampling:}\hspace{0.25em}We introduce honeybee exploration and recruitment mechanisms into batch informed sampling. Employed bees, onlookers, and scouts cooperate to adjust region centers and sampling quotas, increasing sampling density in promising regions while maintaining base sampling.
\item \textbf{Delayed credit assignment across batches:}\hspace{0.25em}We retain sample origins across batches and first evaluate each sample after the forward search uses it. We attribute verified connections, newly reached states, and reductions in path cost to the regions that supplied the contributing samples. This feedback guides subsequent sample allocation.
\item \textbf{Adaptive bidirectional search mechanism:}\hspace{0.25em}We adapt the step sizes of both trees during symmetric search to find a feasible path early. In asymmetric search, the reverse search guides forward edge validation through sparse collision checks. When forward validation reveals an invalid edge in the reverse tree, we increase the density of reverse checks.
\item \textbf{Simulation and real-world validation:}\hspace{0.25em}We evaluate \planner{} on three simulated benchmarks spanning 4 to 32 dimensions and on three robotic platforms. Compared with AIT*, EIT*, and FIT*, \planner{} achieved the shortest median time to the first solution in all simulated cases and the lowest median initial cost in most cases. It also achieved high planning success rates in all three manipulation tasks in confined spaces.
\end{enumerate}
\FloatBarrier

% !TeX root = ../main.tex
\section{MATERIALS AND METHODS}

\subsection{Problem Definition}
\label{sec:problem}

\textbf{Definition 1 (Feasible path planning).} Let $(X,d_X)$ denote the robot's configuration space and its metric. The set $X_{\mathrm{invalid}}\subseteq X$ contains configurations that violate state constraints or cause collisions. Let $X_{\mathrm{free}}=X\setminus X_{\mathrm{invalid}}$ and let $\Sigma$ be the set of continuous paths $\sigma:[0,1]\to X_{\mathrm{free}}$ of bounded total variation. Given a start $x_s\in X_{\mathrm{free}}$ and a nonempty goal set $X_g\subseteq X_{\mathrm{free}}$, the task is to find any member of the feasible set
\begin{equation}
\Sigma_{s,g}=\{\sigma\in\Sigma\mid \sigma(0)=x_s,\ \sigma(1)\in X_g\}.
\label{eq:feasible-paths}
\end{equation}

\textbf{Definition 2 (Optimal path planning).} Given a nonnegative cost function $c:\Sigma\to[0,\infty)$, the objective, whenever the minimum is attained, is to find a globally optimal path
\begin{equation}
\sigma^\star \in \underset{\sigma\in\Sigma_{s,g}}{\operatorname{arg\,min}}\;c(\sigma).
\label{eq:optimal-path}
\end{equation}

We minimize geometric path length. The planner represents a path by vertices $x_0,\ldots,x_K$, with $x_0=x_s$ and $x_K\in X_g$, and interpolates between consecutive vertices. The path cost is the sum of the distances between consecutive vertices,
\begin{equation}
c(\sigma)=\sum_{k=0}^{K-1} d_X(x_k,x_{k+1}).
\label{eq:cost}
\end{equation}
The state space specifies the metric and interpolation, including any joint weights or periodic coordinates. The planner checks each vertex for collisions and validates each interpolated motion at the configured collision-checking resolution.

\textbf{Time-limited planning objective.} Given a time limit $T$, \planner{} seeks a feasible path as early as possible and uses the remaining time to reduce its cost. Let $\sigma_{\mathrm{best}}$ denote the best verified path and $c_{\mathrm{best}}(\tau)$ its cost at elapsed time $\tau$. Before a solution is found, $\sigma_{\mathrm{best}}=\varnothing$ and $c_{\mathrm{best}}(\tau)=\infty$. The first verified solution determines $t_{\mathrm{init}}$ and $c_{\mathrm{init}}=c_{\mathrm{best}}(t_{\mathrm{init}})$. Subsequent improvements affect the final cost $c_{\mathrm{final}}=c_{\mathrm{best}}(T)$ but leave the initial values unchanged. For an unsolved query, all three metrics are infinite. We omit the time argument when the current cost is clear.

Let $\widehat f(x)$ be a lower bound on the cost of any feasible path through $x$. Once a solution exists, a path through $x$ can improve it only if $\widehat f(x)<c_{\mathrm{best}}$. The admissible sampling domain is therefore
\begin{equation}
\xallow(c_{\mathrm{best}})=
\begin{cases}
X_{\mathrm{free}}, & c_{\mathrm{best}}=\infty,\\
\{x\in X_{\mathrm{free}}:\widehat f(x)<c_{\mathrm{best}}\}, & c_{\mathrm{best}}<\infty .
\end{cases}
\label{eq:allow}
\end{equation}

Before the first solution, base sampling covers $X_{\mathrm{free}}$. For a single start and goal in Euclidean space, the sum of distances to the endpoints defines an ellipsoidal improving region before collision filtering, provided that region is nonempty. Eq.~\eqref{eq:allow} determines which states could improve the path. Search feedback guides the allocation of samples within that domain.

\subsection{Overview of \texorpdfstring{\planner{}}{HBT*}}
\label{sec:overview}

Fig.~\ref{fig:region} and Alg.~\ref{alg:planner} show how \planner{} combines symmetric and asymmetric search. The symmetric phase seeks an early path to bound the sampling domain. Whether or not the trees connect, \planner{} then alternates between asymmetric search and graph refinement to find or improve a feasible path.

At each new batch boundary, the sampler traces search outcomes to the regions that supplied the contributing samples, even across batches. The updated regional qualities guide recruitment for the next batch. Search resumes after the full batch enters the graph. At termination, the planner returns the best verified path or $\varnothing$ if the query remains unsolved. Tab.~\ref{tab:method-notation} defines the shared notation.

\begingroup
\newcommand{\ABCfn}[1]{\mathop{\text{\normalfont\rmfamily #1}}\nolimits}
\newcommand{\ABCalg}[1]{Alg.~\ref{#1}}
\newcommand{\ABCEquation}[1]{\hyperref[#1]{Eq.~(\ref*{#1})}}
\newcommand{\ABCbar}{\makebox[.83em][l]{\textcolor{black!42}{\rule[-.36em]{.35pt}{1.43em}}}}
\newcommand{\ABCnest}[1]{\ifnum#1>0 \ABCbar\fi\ifnum#1>1 \ABCbar\fi
  \ifnum#1>2 \ABCbar\fi\ifnum#1>3 \ABCbar\fi}
\newcommand{\ABCrow}[4]{%
  {\footnotesize\mdseries \hypertarget{abc.\ABCkey.#1}{#1}}&\ABCnest{#2}#3&
  \if\relax\detokenize{#4}\relax\else
    {\footnotesize\textcolor{black!75}{\(\triangleright\)\nobreakspace #4}}\fi\tabularnewline}
\newcommand{\ABCformat}{\small\DontPrintSemicolon\LinesNotNumbered
  \SetAlgoCaptionSeparator{.}\SetAlCapFnt{\bfseries}\SetAlCapNameFnt{\normalfont}
  \setlength{\tabcolsep}{0pt}\renewcommand{\arraystretch}{1.12}}
\newcommand{\ABCbase}{\mathsf{base}}

\begin{nolinenumbers}
\begin{algorithm}[!tb]
\ABCformat
\caption{\planner{} motion planning}\label{alg:planner}\def\ABCkey{planner}
\Input{Query $\mathcal Q$ (start, goals, space, cost and validators), settings $\Theta$, stop condition $P$}
\Output{Lowest-cost verified path $\sigma_{\mathrm{best}}$ found by termination, or $\varnothing$}
\medskip
\begin{tabularx}{\hsize}{@{}r@{\hspace{.62em}}X@{\hspace{.36em}}>{\raggedleft\arraybackslash}p{.185\linewidth}@{}}
\ABCrow{1}{0}{$(\mathcal G,\sigma_{\mathrm{best}},m)\gets\ABCfn{InitQuery}(\mathcal Q,\Theta)$}{$c(\varnothing)=\infty$}
\multicolumn{3}{@{}l}{\bfseries Phase I: Adaptive Symmetric Search}\tabularnewline
\ABCrow{2}{0}{$T_C\gets\ABCfn{SymmetricSearchTimeLimit}(\Theta)$}{$0<T_C<T$}
\ABCrow{3}{0}{$(\pi,\mathcal T_s,\mathcal T_g)\gets\ABCfn{SymmetricSearch}(\mathcal Q,T_C,P)$}{\ABCEquation{eq:range}}
\ABCrow{4}{0}{\textbf{if} $\pi\ne\varnothing$, \quad $\sigma_{\mathrm{best}}\gets\ABCfn{ImportVerifiedPath}(\mathcal G,\pi)$}{verified path}
\ABCrow{5}{0}{\textbf{else} \quad $\ABCfn{ReuseBranches}(\mathcal G,\mathcal T_s,\mathcal T_g)$}{retain ancestors}
\ABCrow{6}{0}{$\mathcal S\gets\ABCfn{InitSampler}(\mathcal Q,\Theta,\sigma_{\mathrm{best}})$}{}
\multicolumn{3}{@{}l}{\bfseries Phase II: Adaptive Asymmetric Search}\tabularnewline
\ABCrow{7}{0}{\textbf{while} $\neg P()$ and planner work remains}{}
\ABCrow{8}{1}{\textbf{if} $\ABCfn{ReverseReady}(\mathcal G,\sigma_{\mathrm{best}})$}{}
\ABCrow{9}{2}{$\ABCfn{AsymmetricReverseSearch}(\mathcal G,m)$}{sparse checks}
\ABCrow{10}{1}{\textbf{else if} $\ABCfn{ForwardReady}(\mathcal G,\sigma_{\mathrm{best}})$}{}
\ABCrow{11}{2}{$(e,v)\gets\ABCfn{AsymmetricForwardCheck}(\mathcal G,\mathcal S)$}{record opportunity}
\ABCrow{12}{2}{\textbf{if} edge $e$ is valid ($v$)}{}
\ABCrow{13}{3}{$\pi\gets\ABCfn{RelaxAndRecordReach}(\mathcal G,\mathcal S,e)$}{\ABCEquation{eq:novelty}}
\ABCrow{14}{3}{\textbf{if} $c(\pi)<c(\sigma_{\mathrm{best}})$}{}
\ABCrow{15}{4}{$\ABCfn{CreditVerifiedPath}(\mathcal S,\pi,\sigma_{\mathrm{best}})$,\quad $\sigma_{\mathrm{best}}\gets\pi$}{\ABCEquation{eq:improvement}}
\ABCrow{16}{2}{\textbf{else if} the reverse tree depends on invalid edge $e$}{}
\ABCrow{17}{3}{$m\gets2m+1$,\quad $\ABCfn{RepairReverseSearch}(\mathcal G,e,m)$}{}
\ABCrow{18}{1}{\textbf{else}}{}
\ABCrow{19}{2}{$\mathcal B\gets\ABCfn{FillBatch}(\mathcal S,\mathcal G,\mathcal Q,\sigma_{\mathrm{best}},\Theta,P)$}{\ABCalg{alg:sampler}}
\ABCrow{20}{2}{\textbf{if} $|\mathcal B.X|=\mathcal B.N$}{}
\ABCrow{21}{3}{$\ABCfn{InsertAndRestart}(\mathcal G,\mathcal S,\mathcal B,\sigma_{\mathrm{best}})$}{clear pending batch}
\ABCrow{22}{0}{\textbf{return} $\sigma_{\mathrm{best}}$}{}
\end{tabularx}
\end{algorithm}
\end{nolinenumbers}
\endgroup

\label{sec:notation}

% Paired symbol glossaries, read down each half of the table.
\begin{paperTable}
\caption{Notation for graph search and regional sampling}
\label{tab:method-notation}
\centering
% Shared table typography.
\setlength{\tabcolsep}{3pt}
\newcommand{\NotationRow}[4]{$#1$ & #2 & $#3$ & #4\\}
\newcommand{\NotationGroup}[2]{%
  \multicolumn{2}{@{}l}{\bfseries#1}&
  \multicolumn{2}{@{}l@{}}{\bfseries#2}\\}
% English column shares including gaps: about 13/33/15/39.
\newcolumntype{L}{p{.118\linewidth}>{\hsize=.86\hsize\linewidth=\hsize\raggedright\arraybackslash}X}
  \newcolumntype{R}{p{.138\linewidth}>{\hsize=1.14\hsize\linewidth=\hsize\raggedright\arraybackslash}X}

\begin{tabularx}{\linewidth}{@{}L@{\hspace{16pt}}R@{}}
\toprule
Symbol & Meaning & Symbol & Meaning\\
\midrule
\NotationGroup{Planning and search}{Sampling and credit}
\NotationRow{X,\,X_{\mathrm{free}}}{Configuration and free spaces}{\mu_i,\,\nu_i,\,r_i}{Current center, trial center and radius}
\NotationRow{\mathcal Q,\,\Theta,\,P}{Query, settings and stop condition}{Q_i,\,a_i,\,\ell_i}{Quality, stagnation count and lifetime}
\NotationRow{T,\,T_C}{Total and connection time limits}{\omega(x)}{Actual sample origin}
\NotationRow{\mathcal G,\,m}{Graph and sparse check count}{t_{\mathrm{birth}}(x),\,n_F(x)}{Birth batch and forward-search use count}
\NotationRow{\sigma_{\mathrm{best}},\,c_t}{Best path and cost at batch start}{\Delta R_i,\,E_i}{New reward and evaluation count}
\NotationRow{\xallow(c_t)}{Admissible sampling domain}{N_t,\,\epsilon_t}{Batch target and base fraction}
\NotationRow{X_{\mathrm{guided},t}}{Guided sampling set}{\mathcal S,\,\mathcal B,\,\mathcal P_t}{Sampler, batch and slot plan}
\bottomrule
\end{tabularx}
\end{paperTable}

\subsection{Adaptive Bidirectional Search Mechanism}

In symmetric search, local failures determine how far each tree extends. In asymmetric search, forward validation determines how densely the reverse search checks edges.

\subsubsection{Adaptive Symmetric Search}

Before the first batch, \planner{} seeks a feasible path by symmetric search within a nominal time limit $T_C$, where $0<T_C<T$.

The temporary start and goal trees $\mathcal T_s$ and $\mathcal T_g$ use the same adaptive extension rule (\algline{planner}{3}). After extending the active tree, \planner{} repeatedly extends the opposite tree toward the new state. The trees switch roles when an extension is blocked or after $L_C$ consecutive connection steps. Repeated failures at a node suggest that the step size may exceed the local clearance. \planner{} therefore shortens the step at that node. Let $D_{\max}$ be the maximum extent of the state space and $h_0=\rho_C D_{\max}$ the base step size. For a node with failure count $f$, failure scale $f_{\mathrm{scale}}$, and count cap $f_{\max}$, the step size is
\begin{equation}
h(f)=\frac{h_0}{1+f/f_{\mathrm{scale}}}, \qquad 0\leq f\leq f_{\max}.
\label{eq:range}
\end{equation}

A failed extension increments $f$ up to $f_{\max}$, and a successful one halves the source node's count. \planner{} checks bounds, states, and motions, validating goal-tree edges in the final path direction. It checks $T_C$ and the stop condition between operations, so a validation may finish after $T_C$.

\subsubsection{Transition from Symmetric to Asymmetric Search}

\planner{} switches to asymmetric search when the trees connect or $T_C$ expires.

When the trees meet, \planner{} joins their parent chains, removes the duplicate meeting state, and verifies the start--goal pairing. It imports the intermediate states, forward links, costs, and validation records into the graph (\algline{planner}{4}). The path cost bounds the first sampling domain through Eq.~\eqref{eq:allow}.

On timeout, \planner{} reuses spatially separated branches of $\mathcal T_s$ and $\mathcal T_g$, retaining ancestor chains up to a per-tree limit on nonroot states (\algline{planner}{5}). A goal-rooted branch alone does not establish reachability from the start. These branches precede regional sampling and earn no credit. With no cost bound, the sampler can draw from the entire free space.

\subsubsection{Adaptive Asymmetric Search}

At each iteration, \planner{} gives priority to the reverse search, which uses sparse collision checks to estimate the remaining cost and validation effort. Only when the reverse search pauses does \planner{} check whether the forward search can proceed. If it can, the forward search fully validates a candidate edge selected using these estimates (Alg.~\ref{alg:planner}, lines~8--11). If a forward check invalidates a reverse tree edge, \planner{} increases the sparse check count from $m$ to $2m+1$ and repairs the reverse search (\algline{planner}{17}).

The forward search records sample use even when an edge fails. For a valid edge, it updates reachability and costs. In Alg.~\ref{alg:planner}, lines~13--15, $\pi$ denotes a verified path or $\varnothing$ if no complete path results. Only a verified improvement updates $\sigma_{\mathrm{best}}$ and earns solution credit.

If neither search can proceed, \planner{} fills the next batch and restarts the search after inserting the complete batch (Alg.~\ref{alg:planner}, lines~18--21).

\subsection{Honeybee-Inspired Adaptive Sampling}
\label{sec:adaptive-sampling}

Honeybees adjust recruitment as the profitability of food sources changes \cite{seeley}. In \planner{}, each food source represents a sampling region. Employed bees test alternative centers, scouts replace stagnant regions, and onlookers allocate samples according to regional quality (Tab.~\ref{tab:bee-roles}).

\begin{paperTable}
\caption{Foraging roles and regional sampling in \planner{}.}
\label{tab:bee-roles}
\centering
% Row spacing is set in table_style.tex.
\begin{tabularx}{\linewidth}{@{}>{\raggedright\arraybackslash}p{.17\linewidth}>{\raggedright\arraybackslash}p{.305\linewidth}>{\raggedright\arraybackslash}X@{}}
\toprule
Foraging behavior or~resource & Computational mechanism & Role in planning\\
\midrule
Food source & Persistent sampling region & Retain a promising neighborhood across batches.\\
Employed bee & Equal sample quotas at two centers & Test whether moving the center improves local sampling.\\
Onlooker bee & Recruitment by regional quality & Allocate guided samples among eligible regions.\\
Scout bee & Replacement after stagnation & Redirect sampling to a separated seed when available.\\
Nectar profitability & Regional quality from delayed feedback & Estimate the value of a region from verified search~outcomes.\\
Colony adaptation & Batch allocation between base and guided sampling & Balance broad exploration with local refinement.\\
\bottomrule
\end{tabularx}
\end{paperTable}

\subsubsection{Regional Representation and Initialization}

Each region $i$ has a center $\mu_i$, radius $r_i$, historical quality $Q_i$, and stagnation count $a_i$. A trial compares the current center with a candidate $\nu_i$. The lifetime identifier $\ell_i$ separates successive regions that share an index. The sampler updates $Q_i$ from search feedback across batches (Eq.~\eqref{eq:quality}).

\textbf{Definition 3 (Bio-inspired guided sampling set).} At the start of batch $t$, let $c_t$ denote the current best solution cost and let $\mathcal Z_t$ contain the region--center pairs assigned guided samples. Here $z=\mu_i$ for the current center or $z=\nu_i$ for a candidate under evaluation. Let $\mathcal N_X(z,r_i)$ denote the support of the local proposal distribution about $z$ at scale $r_i$. For a metric-ball sampler, $\mathcal N_X(z,r_i)=\{x\in X:d_X(x,z)\leq r_i\}$. We define the admissible region for each center and the guided sampling set for the batch by
\begin{equation}
\begin{aligned}
X_{i,t}(z)&=\mathcal N_X(z,r_i)\cap\xallow(c_t),\\
X_{\mathrm{guided},t}
&=\bigcup_{(i,z)\in\mathcal Z_t}X_{i,t}(z)
\subseteq\xallow(c_t)\subseteq X_{\mathrm{free}}\subseteq X .
\end{aligned}
\label{eq:guided-set}
\end{equation}
Before the first solution, each region covers its local free configurations. Once a path is found, Eq.~\eqref{eq:allow} clips each neighborhood to the informed set. Base sampling can still reach admissible states outside the union in Eq.~\eqref{eq:guided-set}.

The first batch uses only base sampling. From the second batch onward, the sampler initializes regions of radius $r_i=r_{\mathrm{ref}}=\rho_rD_{\max}$ from verified forward-reachable states and archived seeds. It favors recently reached states, breaking ties with the reverse estimate, and reserves part of the regional capacity for seeds. The seed archive stores base samples, first verified reaches, and verified source states of failed edges. A separate coverage archive tracks reached states for novelty evaluation. Both archives replace entries at random when full.

\subsubsection{Employed Bee Exploration}

An employed bee tests whether moving a region center yields more useful samples (Fig.~\ref{fig:region}D). In a real vector space, it chooses another region $k\ne i$ and a coordinate $j$, draws $u$ uniformly from $[-1,1]$, and changes only coordinate $j$:
\begin{equation}
\nu_{i,j}=\mu_{i,j}+u(\mu_{i,j}-\mu_{k,j}).
\label{eq:perturb}
\end{equation}
The sampler enforces bounds and limits displacement to $r_i$. In rotational or compound spaces it uses neighborhood sampling and interpolation with scale at most $\min(r_i,d_X(\mu_i,\mu_k))$. A candidate must pass validity, admission-domain, and separation checks.

Both sides of the trial use the same quota $n_{\rm tr}$ of accepted local samples. Trial slots can span batches, and fallback to base sampling releases the corresponding trial slot. The sampler compares the centers after both quotas are filled and the feedback for both sides has settled. For the current trial, $R_{\mathrm{old}}$ and $R_{\mathrm{cand}}$ are the two accumulated rewards, and $n_{\mathrm{old}}$ and $n_{\mathrm{cand}}$ are the corresponding evaluation counts. The comparison uses
\begin{equation}
\bar R_{\mathrm{old}}=\frac{R_{\mathrm{old}}}{n_{\mathrm{old}}},
\qquad
\bar R_{\mathrm{cand}}=\frac{R_{\mathrm{cand}}}{n_{\mathrm{cand}}}.
\label{eq:trial}
\end{equation}
The sampler accepts $\nu_i$ only if $\bar R_{\mathrm{cand}}>\bar R_{\mathrm{old}}$ and the candidate still meets the separation requirement (\algline{batch}{4}). It then clears the trial. The paired means determine the center location, whereas the historical quality $Q_i$ in Eq.~\eqref{eq:quality} determines recruitment.

\subsubsection{Scout Bee Replacement}

A scout redirects sampling when a region repeatedly fails to contribute. Pending samples are excluded from the failure count.

A nonpositive reward at first evaluation or a guided slot that exhausts its attempts increments $a_i$. A positive reward at first evaluation resets it. Once $a_i\geq L$, the scout searches the archive for an admissible seed at least $r_i$ from the old center and sufficiently far from other regions (\algline{batch}{7}). If the search succeeds, the sampler increments $\ell_i$ and resets the center, quality, counters, and trial state. Otherwise, it retains the region. Neither outcome moves existing graph vertices.

\subsubsection{Onlooker Bee Recruitment}

Before assigning samples to regions, the sampler uses $\epsilon_t$ to reserve a share of the $N_t$ slots in batch $t$ for base sampling. Before the first solution, the feasibility-first controller compares the mean novelty of newly reached states from guided and base sampling, $\bar\eta_{\mathrm{guided}}$ and $\bar\eta_{\mathrm{base}}$, after settling available feedback. Novelty measures separation from previously reached states (Eq.~\eqref{eq:novelty}). Starting from $e_0$, the controller updates the exploration variable $e$ using bounds $e_{\min},e_{\max}$, step sizes $\delta_e^-,\delta_e^+$, and threshold $\lambda_\eta$,
\begin{equation}
e_{\mathrm{next}}=
\begin{cases}
\max(e_{\min},e-\delta_e^-), &
  \text{both means available and }\bar\eta_{\mathrm{guided}}>\lambda_\eta\bar\eta_{\mathrm{base}},\\
\min(e_{\max},e+\delta_e^+), & \text{otherwise}.
\end{cases}
\label{eq:explore}
\end{equation}

If either mean is unavailable, the controller increases exploration. If summed guided novelty stays at or below $s_\eta$ for $L_\eta$ consecutive updates, it sets $e_{\mathrm{next}}=e_{\max}$. A larger sum resets the counter. The sampler sets $\epsilon_t=\max(\epsilon_{\min},e_{\mathrm{next}})$ while the controller is active and $\epsilon_t=\epsilon_{\min}$ once a solution exists.

Let $B_t$ and $G_t$ denote the base reservation and maximum number of guided slots. The trial fraction $\rho_{\mathrm{trial}}$ and regional fraction $\kappa$ determine the trial limit $T_t$ and the shared per-region limit $C_t$:
\begin{equation}
\begin{aligned}
B_t &=
\begin{cases}
N_t, & \text{if no region is eligible},\\
\lceil \epsilon_t N_t\rceil, & \text{otherwise},
\end{cases}
\\
G_t &= N_t-B_t, \qquad
T_t=\lceil\rho_{\mathrm{trial}}G_t\rceil, \qquad
C_t=\lceil\kappa G_t\rceil.
\end{aligned}
\label{eq:slot-limit}
\end{equation}
The plan initially assigns all slots to base sampling. The employed bees may reserve up to $T_t$ guided slots for trials. For each remaining guided slot, let $A_t$ be the set of eligible regions with capacity left and $\delta$ the positive recruitment weight floor. The probability of assigning the slot to region $i\in A_t$ is
\begin{equation}
w_i=\delta+\max(0,Q_i),
\qquad
p_i=\frac{w_i}{\sum_{j\in A_t} w_j}.
\label{eq:recruit}
\end{equation}
After each draw, the sampler recomputes $A_t$ and the probabilities in Eq.~\eqref{eq:recruit}. A region leaves $A_t$ when its trial and onlooker slots together reach $C_t$. Onlookers sample around the current center. Any unassigned slots remain available for base sampling.

The positive floor $\delta$ gives every eligible region a chance of recruitment, while $C_t$ limits concentration at a single source. The effectiveness of this rule depends on how the sampler evaluates a region whose samples may remain unused for several batches.

\subsection{Delayed Credit Assignment Across Batches}
\label{sec:delayed-credit}

\subsubsection{Sample Origin and Evaluation Eligibility}

To illustrate the sequence in Fig.~\ref{fig:region}C, consider a sample $x$ drawn in batch $b$ from a region A near a box opening. The gripper clears the lid at $x$, but the graph lacks a connection to the approach path. In batch $k>b$, a new neighbor allows forward search to reach $x$. The sampler credits A at the start of batch $k+1$. An immediate score of zero would penalize A before the search had tested $x$.

When the sampler accepts $x$, it records the actual origin $\omega(x)$ and birth batch $t_{\mathrm{birth}}(x)$ (\algline{sampler}{15}). A guided sample also carries the region lifetime and, where applicable, the trial identifier and side. Base samples, including those drawn after local attempts fail, carry $\omega_{\mathrm{base}}=-1$. Let $n_F(x)$ count uses of $x$ by the forward search. At the start of batch $t$, the sampler evaluates a sample for the first time when the following conditions hold (\algline{batch}{1}):
\begin{equation}
t_{\mathrm{birth}}(x)<t
\quad\text{and}\quad
n_F(x)>0.
\label{eq:mature}
\end{equation}

An unused sample remains pending and contributes neither a score nor an evaluation count. Pruning removes a pending record without scoring it. Under Eq.~\eqref{eq:mature}, a failed edge check also counts as forward use. A used sample may receive zero reward. A later verified connection or cost improvement can earn further credit without a second evaluation count. The lifetime identifier $\ell_i$ prevents a replacement region from receiving its predecessor's reward.

\subsubsection{Search-Based Rewards}

For a forward edge, the planner credits the target's region if available, then falls back to the source's region if necessary. Reusing a cached check can count as an opportunity to use a sample. Only a fresh full check can earn the edge reward or penalty in Tab.~\ref{tab:reference-settings}.

When a state $x$ first becomes reachable through verified edges, let $d_{\mathcal C}(x)$ be the distance to the nearest state in the coverage archive $\mathcal C$. Use $d_{\mathcal C}(x)=D_{\max}$ if the archive is empty. Its novelty score is
\begin{equation}
\eta(x)=\min\!\left(1,\frac{d_{\mathcal C}(x)}{r_{\mathrm{ref}}}\right).
\label{eq:novelty}
\end{equation}
The score saturates at one when the nearest archived state is at least $r_{\mathrm{ref}}$ away. For a state already reachable from the start, the relevant change is a reduction in the cost to reach it. We normalize the decrease from $c_{\mathrm{old}}$ to $c_{\mathrm{new}}$ using a denominator floor $c_{\mathrm{norm}}$,
\begin{equation}
\Delta(c_{\mathrm{old}},c_{\mathrm{new}})
=\min\!\left(1,\frac{c_{\mathrm{old}}-c_{\mathrm{new}}}
                         {\max(c_{\mathrm{norm}},|c_{\mathrm{old}}|)}\right),
\qquad c_{\mathrm{new}}<c_{\mathrm{old}}<\infty .
\label{eq:improvement}
\end{equation}
Improvements in the best complete path use the same rule. If regional sampling yields the initial solution, the sampler uses a configured initial improvement score and the pre-solution weight. Each distinct active region lifetime on the verified parent chain receives an equal share (\algline{planner}{15}). A path imported before regional sampling earns no regional credit.

Before a solution exists, the sampler downweights valid edges because they may only reconnect nearby states. After the first solution, it increases the weight for improving the complete path while keeping the first-reach weight unchanged. A sample can earn credit for at most $L_+$ valid and $L_-$ invalid edge events. Invalid, duplicate, or pruned local proposals incur the penalty in Tab.~\ref{tab:reference-settings}, normalized by $L_{\mathrm{try}}$ even when the controller permits fewer attempts.

\begin{paperTable}
\caption{Feedback rules and reference parameters of \planner{}. The weight $w$ depends on the event and the search phase. The pre-solution weights apply when the feasibility-first strategy is active.}
\label{tab:reference-settings}
\centering
\begin{tabularx}{\linewidth}{@{}l>{\raggedright\arraybackslash}Xcc@{}}
\toprule
\multicolumn{4}{@{}l}{\textbf{A. Feedback events and contribution weights}}\\
\midrule
Event & Contribution & Before first solution & After first solution\\
\midrule
Valid edge & $+w/L_+$ & 0.04 & 0.40\\
Invalid edge & $-w/L_-$ & 0.25 & 0.25\\
Rejected local proposal & $-w/L_{\mathrm{try}}$ to the proposing region & 0.25 & 0.25\\
First verified reach & $+w\,\eta(x)$ from Eq.~\eqref{eq:novelty} & 0.60 & 0.60\\
Lower cost to reach & $+w\,\Delta$ from Eq.~\eqref{eq:improvement} & 0.30 & 0.70\\
Improved solution & $+w\,\Delta$ shared across regions & 0.20 & 1.00\\
\midrule
\end{tabularx}\par
\begin{tabularx}{\linewidth}{@{}>{\hsize=1.28\hsize\linewidth=\hsize\raggedright\arraybackslash}X>{\hsize=.96\hsize\linewidth=\hsize\raggedright\arraybackslash}X>{\hsize=.76\hsize\linewidth=\hsize\raggedright\arraybackslash}X@{}}
\multicolumn{3}{@{}l}{\textbf{B. Reference parameters for search and sampling}}\\
\midrule
Decision & Parameters & Values\\
\midrule
Tree extension and step reduction & $L_C,f_{\mathrm{scale}},f_{\max}$ & $32,4,12$\\
Radius and quality smoothing & $\rho_r,\alpha$ & $0.12,0.3$\\
Trial quota and stagnation threshold & $n_{\rm tr},L$ & $2,32$\\
Trials, capacity and recruitment & $\rho_{\mathrm{trial}},\kappa,\delta$ & $0.5,0.35,0.1$\\
Base fraction and exploration bounds & $\epsilon_{\min},e_0,e_{\min},e_{\max}$ & $0.4,0.8,0.6,0.95$\\
Exploration steps and novelty ratio & $\delta_e^-,\delta_e^+,\lambda_\eta$ & $0.1,0.05,1.25$\\
Low novelty threshold and duration & $s_\eta,L_\eta$ & $0.25,2$\\
Batch growth before the first path & $N_{\mathrm{start}},\gamma_N$ & $64,2$\\
Local attempts per slot & $L_{\mathrm{early}},L_{\mathrm{try}}$ & $4,24$\\
Reused nonroot states per tree & State count & $64$\\
Region and archive capacities & Regions, states per archive & $12,256$\\
Capacity reserved for seeds & Fraction of regional capacity & Approximately one~quarter\\
Normalization and first-solution~improvement & $c_{\mathrm{norm}}$, first-solution $\Delta$ & $1,1$\\
Edge events credited per sample & $L_+,L_-$ & $4,8$\\
\bottomrule
\end{tabularx}\par
\smallskip
\raggedright
Each sample can receive credit for at most $L_+$ valid and $L_-$ invalid edges. For an improved solution, the reward is divided equally among the distinct active region lifetimes represented on the path.
\end{paperTable}

\subsubsection{Regional Quality Update}

Regions that receive more samples have more opportunities to earn rewards. To reduce this dependence, the sampler normalizes the accumulated reward and smooths the resulting score across batches.

The sampler combines these weighted events at the next batch boundary. Let $\Delta R_i$ be the new reward credited to region $i$ and $E_i$ the number of newly settled evaluations. If either is nonzero, update its historical quality with smoothing factor $\alpha$,
\begin{equation}
Q_i^{\mathrm{new}}
=(1-\alpha)Q_i+\alpha\frac{\Delta R_i}{\max(1,E_i)}.
\label{eq:quality}
\end{equation}

An exhausted local slot can count toward $E_i$. If a later improvement is the only event, $E_i=0$ and the denominator is one. If $E_i=\Delta R_i=0$, the quality remains unchanged. The sampler clears both accumulators after settlement.

Thus an improvement in batch $k$ can change the recruitment probability of a region in batch $k+1$ through Eq.~\eqref{eq:recruit}, even if the contributing sample was generated much earlier.

\subsection{Batch Generation and Sampling Distribution}

\subsubsection{Feedback-Guided Sample Allocation}

\hypertarget{hbt-batch-target}{}Before the first solution, the feasibility-first strategy sets the initial batch size to the smaller of $N_{\mathrm{start}}$ and $N_{\mathrm{cfg}}$. After each completed batch without a solution, it multiplies the target by $\gamma_N$, up to the maximum batch size $N_{\mathrm{cfg}}$. Once a solution exists, \planner{} adopts the adaptive batch-size policy of FIT* \cite{fit}. At the first batch boundary after finding or improving a solution, it updates the batch size using the best solution cost and its lower bound.

With the target $N_t$ set, Alg.~\ref{alg:sampler} calls Alg.~\ref{alg:batch}. The sampler settles eligible feedback, resolves completed trials, and replaces stagnant regions before allocating slots. It then computes the base fraction, prepares regions, and assigns paired trials and onlooker slots. The resulting plan $\mathcal P_t$ specifies the intended source of each sample.

\begingroup
\newcommand{\ABCfn}[1]{\mathop{\text{\normalfont\rmfamily #1}}\nolimits}
\newcommand{\ABCalg}[1]{Alg.~\ref{#1}}
\newcommand{\ABCEquation}[1]{\hyperref[#1]{Eq.~(\ref*{#1})}}
\newcommand{\ABCbar}{\makebox[.83em][l]{\textcolor{black!42}{\rule[-.36em]{.35pt}{1.43em}}}}
\newcommand{\ABCnest}[1]{\ifnum#1>0 \ABCbar\fi\ifnum#1>1 \ABCbar\fi
  \ifnum#1>2 \ABCbar\fi\ifnum#1>3 \ABCbar\fi}
\newcommand{\ABCrow}[4]{%
  {\footnotesize\mdseries \hypertarget{abc.\ABCkey.#1}{#1}}&\ABCnest{#2}#3&
  \if\relax\detokenize{#4}\relax\else
    {\footnotesize\textcolor{black!75}{\(\triangleright\)\nobreakspace #4}}\fi\tabularnewline}
\newcommand{\ABCformat}{\small\DontPrintSemicolon\LinesNotNumbered
  \SetAlgoCaptionSeparator{.}\SetAlCapFnt{\bfseries}\SetAlCapNameFnt{\normalfont}
  \setlength{\tabcolsep}{0pt}\renewcommand{\arraystretch}{1.12}}
\newcommand{\ABCbase}{\mathsf{base}}

\begin{nolinenumbers}
\begin{algorithm}[!tb]
\ABCformat
\caption{Regional bee-colony allocation (\textrm{PlanBeeBatch})}\label{alg:batch}\def\ABCkey{batch}
\Input{Batch $t$, target $N_t$, sampler $\mathcal S$, graph $\mathcal G$, best path $\sigma_{\mathrm{best}}$, settings $\Theta$}
\Output{Slot plan $\mathcal P_t$ of size $N_t$, with regions updated in place}
\medskip
\begin{tabularx}{\hsize}{@{}r@{\hspace{.62em}}X@{\hspace{.36em}}>{\raggedleft\arraybackslash}p{.235\linewidth}@{}}
\ABCrow{1}{0}{$\ABCfn{SettleEligibleFeedback}(\mathcal S,t)$}{\ABCEquation{eq:mature}, \ABCEquation{eq:quality}}
\ABCrow{2}{0}{\textbf{for each active region} $i\in\mathcal R$}{}
\ABCrow{3}{1}{\textbf{if} both trial sides have $n_{\rm tr}$ accepted samples and settled feedback}{}
\ABCrow{4}{2}{$\mu_i\gets\ABCfn{EmployedBeeCompare}(i,\mu_i,\nu_i)$}{\ABCEquation{eq:trial}}
\ABCrow{5}{2}{$\ABCfn{ClearCompletedTrial}(i)$}{}
\ABCrow{6}{1}{\textbf{if} $a_i\ge L$}{stagnation count}
\ABCrow{7}{2}{$z\gets\ABCfn{ScoutBeeFindSeed}(i,\mathcal S,\sigma_{\mathrm{best}})$}{seed archive}
\ABCrow{8}{2}{\textbf{if} $z\ne\varnothing$}{}
\ABCrow{9}{3}{$\ABCfn{ScoutBeeReplace}(i,z)$}{\(\ell_i\gets\ell_i+1\)}
\ABCrow{10}{0}{$\epsilon_t\gets\ABCfn{BaseFraction}(\mathcal S,\sigma_{\mathrm{best}},\Theta)$}{\ABCEquation{eq:explore}}
\ABCrow{11}{0}{$\ABCfn{PrepareRegions}(t,\mathcal S,\mathcal G,\sigma_{\mathrm{best}})$}{}
\ABCrow{12}{0}{$\ABCfn{EmployedBeePropose}(\mathcal R,\sigma_{\mathrm{best}})$}{\ABCEquation{eq:perturb}}
\ABCrow{13}{0}{$(B_t,G_t,T_t,C_t)\gets\ABCfn{AllocateSlots}(N_t,\epsilon_t,\mathcal R)$}{\ABCEquation{eq:slot-limit}}
\ABCrow{14}{0}{$\mathcal P_t\gets[\ABCbase]^{N_t}$}{reserve $B_t$ base slots}
\ABCrow{15}{0}{$\ABCfn{EmployedBeeAssignTrials}(\mathcal P_t,\mathcal R,n_{\rm tr},T_t,C_t)$}{matched quotas}
\ABCrow{16}{0}{\textbf{while} $\ABCfn{GuidedSlotsUsed}(\mathcal P_t)<G_t$}{}
\ABCrow{17}{1}{$A\gets\ABCfn{RegionsWithCapacity}(\mathcal R,\mathcal P_t,C_t)$}{}
\ABCrow{18}{1}{\textbf{if} $A=\varnothing$,\quad \textbf{break}}{}
\ABCrow{19}{1}{$i\gets\ABCfn{OnlookerBeeRecruit}(A,Q,\delta)$}{\ABCEquation{eq:recruit}}
\ABCrow{20}{1}{$\ABCfn{AssignGuidedSlot}(\mathcal P_t,i,\mu_i)$}{current center}
\ABCrow{21}{0}{\textbf{return} $\mathcal P_t$}{unused slots stay base}
\end{tabularx}
\end{algorithm}
\end{nolinenumbers}
\endgroup

\subsubsection{Sample Generation and Admission}

The sampler limits local attempts so that a region with little admissible volume cannot indefinitely delay a batch. Let $L_{\mathrm{slot},t}$ and $L_{\mathrm{batch},t}$ denote the per-slot and batch-wide limits, with early cap $L_{\mathrm{early}}$ and configured limit $L_{\mathrm{try}}$:
\begin{equation}
(L_{\mathrm{slot},t},L_{\mathrm{batch},t})=
\begin{cases}
(\min(L_{\mathrm{early}},L_{\mathrm{try}}),N_t), & \text{if the feasibility-first strategy is active},\\
(L_{\mathrm{try}},\infty), & \text{otherwise}.
\end{cases}
\label{eq:local-limits}
\end{equation}
Either limit triggers a fallback to base sampling when exhausted (\algline{sampler}{9}). Every accepted state must be valid, distinct from states already in the graph or batch, and admissible under the current pruning rule. If interrupted, the sampler retains the plan, accepted states, and attempt counts (Alg.~\ref{alg:sampler}). Only a full batch of $N_t$ accepted states enters the graph (\algline{planner}{21}).

When a guided slot falls back to the base sampler, the accepted state carries the base origin even if it lies inside a guided region.

\begingroup
\newcommand{\ABCfn}[1]{\mathop{\text{\normalfont\rmfamily #1}}\nolimits}
\newcommand{\ABCalg}[1]{Alg.~\ref{#1}}
\newcommand{\ABCEquation}[1]{\hyperref[#1]{Eq.~(\ref*{#1})}}
\newcommand{\ABCbar}{\makebox[.83em][l]{\textcolor{black!42}{\rule[-.36em]{.35pt}{1.43em}}}}
\newcommand{\ABCnest}[1]{\ifnum#1>0 \ABCbar\fi\ifnum#1>1 \ABCbar\fi
  \ifnum#1>2 \ABCbar\fi\ifnum#1>3 \ABCbar\fi}
\newcommand{\ABCrow}[4]{%
  {\footnotesize\mdseries \hypertarget{abc.\ABCkey.#1}{#1}}&\ABCnest{#2}#3&
  \if\relax\detokenize{#4}\relax\else
    {\footnotesize\textcolor{black!75}{\(\triangleright\)\nobreakspace #4}}\fi\tabularnewline}
\newcommand{\ABCformat}{\small\DontPrintSemicolon\LinesNotNumbered
  \SetAlgoCaptionSeparator{.}\SetAlCapFnt{\bfseries}\SetAlCapNameFnt{\normalfont}
  \setlength{\tabcolsep}{0pt}\renewcommand{\arraystretch}{1.12}}
\newcommand{\ABCbase}{\mathsf{base}}

\begin{nolinenumbers}
\begin{algorithm}[!tb]
\ABCformat
\caption{Resumable admission with actual sample origins (\textrm{FillBatch})}\label{alg:sampler}\def\ABCkey{sampler}
\Input{Sampler $\mathcal S$, graph $\mathcal G$, query $\mathcal Q$, best path $\sigma_{\mathrm{best}}$, settings $\Theta$, stop condition $P$}
\Output{Current batch $\mathcal B$ with target, slots, attempt counts and accepted samples}
\medskip
\begin{tabularx}{\hsize}{@{}r@{\hspace{.62em}}X@{\hspace{.36em}}>{\raggedleft\arraybackslash}p{.185\linewidth}@{}}
\ABCrow{1}{0}{$\mathcal B\gets\mathcal S.\mathrm{pendingBatch}$}{}
\ABCrow{2}{0}{\textbf{if} $\mathcal B=\varnothing$}{}
\ABCrow{3}{1}{$(t,N_t)\gets\ABCfn{NextBatchAndSize}(\mathcal S,\mathcal G,\sigma_{\mathrm{best}},\Theta)$}{\hyperlink{hbt-batch-target}{batch-size policy}}
\ABCrow{4}{1}{$\mathcal P_t\gets\ABCfn{PlanBeeBatch}(t,N_t,\mathcal S,\mathcal G,\sigma_{\mathrm{best}},\Theta)$}{\ABCalg{alg:batch}}
\ABCrow{5}{1}{$\mathcal B\gets\ABCfn{NewBatch}(t,N_t,\mathcal P_t)$}{}
\ABCrow{6}{0}{\textbf{while} $|\mathcal B.X|<\mathcal B.N$ and $\neg P()$}{}
\ABCrow{7}{1}{$s\gets\ABCfn{NextUnfilledSlot}(\mathcal B)$}{}
\ABCrow{8}{1}{\textbf{if} $s$ is guided and a local attempt limit is reached}{\ABCEquation{eq:local-limits}}
\ABCrow{9}{2}{$\ABCfn{ReleaseAndFallBack}(\mathcal B,s,\mathcal S)$,\quad \textbf{continue}}{\(\omega_s\gets-1\)}
\ABCrow{10}{1}{\textbf{if} $s$ is guided}{}
\ABCrow{11}{2}{$x\gets\ABCfn{TryLocal}(\mathcal B,s,\mathcal Q)$}{count attempt}
\ABCrow{12}{1}{\textbf{else}}{}
\ABCrow{13}{2}{$x\gets\ABCfn{SampleBase}(\mathcal Q,\sigma_{\mathrm{best}})$}{base random draw}
\ABCrow{14}{1}{\textbf{if} $\ABCfn{Admit}(x,\mathcal G,\mathcal B.X,\sigma_{\mathrm{best}},\mathcal Q)$}{\ABCEquation{eq:allow}}
\ABCrow{15}{2}{$\ABCfn{AcceptWithOrigin}(\mathcal B,x,s)$}{actual origin}
\ABCrow{16}{1}{\textbf{else if} $s$ is guided}{}
\ABCrow{17}{2}{$\ABCfn{RecordLocalRejection}(\mathcal S,s)$}{}
\ABCrow{18}{0}{$\mathcal S.\mathrm{pendingBatch}\gets\mathcal B$}{retain slot counters}
\ABCrow{19}{0}{\textbf{return} $\mathcal B$}{\ABCalg{alg:planner}, ll.~19--21}
\end{tabularx}
\end{algorithm}
\end{nolinenumbers}
\endgroup

\subsubsection{Sampling Distribution and Exploration Properties}

The recruitment probabilities in Eq.~\eqref{eq:recruit} apply to individual slot assignments. To describe the resulting batch, let $n_{0,t}$ count states actually accepted from base sampling and $n_{i,z,t}$ those accepted from center $z$ of region $i$. Let $\widehat P_t$ be the empirical probability measure of the batch, with $\widehat P_{0,t}$ and $\widehat P_{i,z,t}$ the corresponding measures for each nonempty group. Partitioning the batch by origin gives

\begin{equation}
\widehat P_t=\frac{n_{0,t}}{N_t}\widehat P_{0,t}
+\sum_{(i,z)\in\mathcal Z_t:\,n_{i,z,t}>0}
\frac{n_{i,z,t}}{N_t}\widehat P_{i,z,t},
\qquad n_{0,t}\ge B_t .
\label{eq:empirical-batch}
\end{equation}

Each local term is supported on $X_{i,t}(z)$ in Eq.~\eqref{eq:guided-set}. Overlap does not double-count a sample because its recorded origin is unique. This accounting includes center trials, capacity limits and fallback without assuming independent draws.

For any $M$ completed batches, Eqs.~\eqref{eq:slot-limit} and \eqref{eq:empirical-batch} give $\sum_{t=1}^{M}n_{0,t}\ge\epsilon_{\min}\sum_{t=1}^{M}N_t$. Thus, if the total number of accepted samples grows without bound, so does the number from base sampling.

\begin{figure}[H]
\centering
\includegraphics[width=\linewidth]{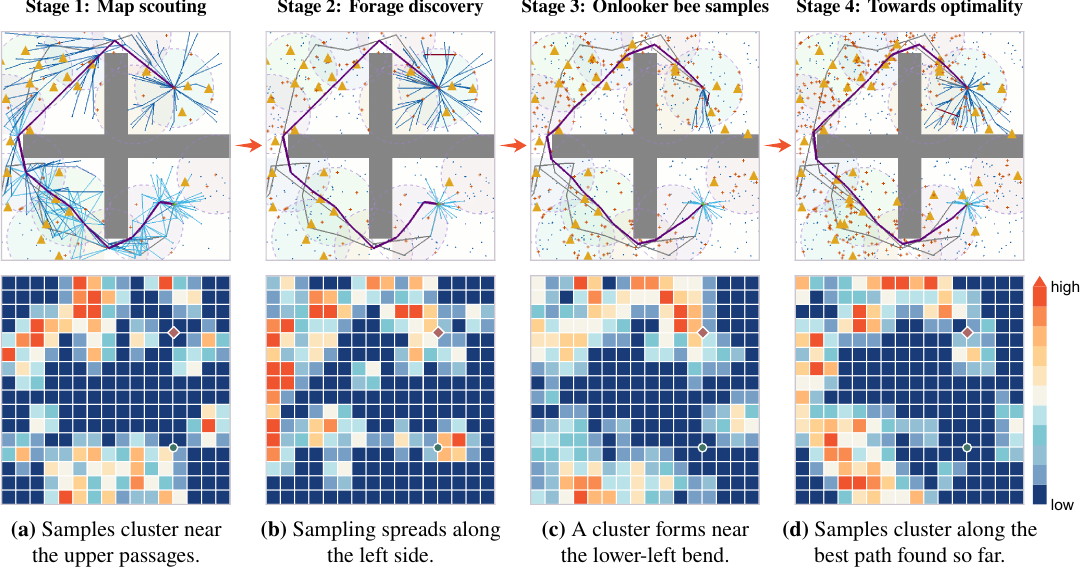}
\caption{Four stages of a single Four Rooms planning query, shown from left to right in chronological order. In the top row, purple lines trace the best feasible path found so far, and gray areas denote obstacles. Blue dots indicate base samples, gold triangles indicate samples from employed bee center trials, and orange crosses indicate onlooker samples. The bottom row shows the relative density of newly visible onlooker markers in each stage, from dark blue (low) to orange (high). Green circles and red diamonds mark the start and goal, respectively.}
\label{fig:four-rooms-stage-contour}
\end{figure}

\FloatBarrier
Fig.~\ref{fig:four-rooms-stage-contour} illustrates four stages of a single planning query in the two-dimensional Four Rooms environment. To track where new samples appeared, we counted each visible onlooker marker only once, in the stage in which it first appeared in the replay. For each stage, we smoothed and normalized marker counts on a fine grid and averaged them over blocks to produce a coarser heatmap.

In the first stage, onlooker samples cluster near passages along the path through the upper rooms. As the path improves, a second cluster appears near the lower-left bend. This shift is consistent with the recruitment rule in Eq.~\eqref{eq:recruit}. Each heatmap shows relative density within a stage, so color intensity cannot be used to compare absolute sample counts across stages.

\FloatBarrier
% !TeX root = ../main.tex
\section{RESULTS}

We conducted simulations and real-world manipulation experiments to evaluate the performance of \planner{}. Tools for benchmarking motion planners include Planner Arena \cite{moll}, MotionBenchMaker \cite{motionbenchmaker}, and Planner Developer Tools (PDT) \cite{pdt}. We used PDT and MoveIt \cite{moveit} to compare \planner{} with state-of-the-art (SOTA) algorithms in both simulated planning scenarios (Fig.~\ref{fig:simulation-scenes}, collision-checking resolution $5\times10^{-6}$) and real-world manipulation problems (Fig.~\ref{fig:real-world-planning}, collision-checking resolution $5\times10^{-3}$). The simulation comparison involved RRT-Connect~\cite{rrtconnect}, Informed RRT*~\cite{irrt}, Lower Bound Tree-RRT (LBTRRT)~\cite{lbtrrt}, ABIT*~\cite{abit}, AIT*~\cite{aiticra}, EIT*~\cite{ait}, and FIT*~\cite{fit} sourced from the Open Motion Planning Library (OMPL) \cite{ompl}. These comparisons were carried out in simulated environments ranging from $\mathbb{R}^{4}$ to $\mathbb{R}^{32}$. The primary objective for the planners was to minimize path cost.

\subsection{Experimental settings}
The rewire factor or radius factor was set to 1.001 for the applicable planners. For Informed RRT* and LBTRRT, a 5\% goal bias was used. The maximum edge lengths for RRT-Connect, Informed RRT*, and LBTRRT were set to 0.5, 1.25, 3.0, and 7.0 in $\mathbb{R}^{4}$, $\mathbb{R}^{8}$, $\mathbb{R}^{16}$, and $\mathbb{R}^{32}$, respectively. ABIT*, AIT*, and EIT* sampled 100 states per batch, whereas FIT* and \planner{} employed adaptive batch sizes. Informed planners defined the informed set using the current best solution cost.

\planner{} employed an adaptive bidirectional search mechanism to accelerate initial path discovery and leveraged a honeybee-inspired adaptive sampling strategy to target promising regions in confined spaces. Delayed credit assignment enabled \planner{} to refine regional quality estimates across successive batches. Tab.~\ref{tab:reference-settings} lists the feedback weights and reference parameters used by \planner{}.

For real-world manipulation problems, \planner{} was tested against AIT*, EIT*, and FIT* on three robotic platforms, including AgileX Dual-Arm~($\mathbb{R}^{12}$), Unitree G1~($\mathbb{R}^{14}$), and Galaxea R1 Pro~($\mathbb{R}^{18}$). The planning time limits were set to 2.0, 2.0, and 3.0~s, respectively. \planner{} adopted a feasibility-first strategy with a maximum batch size of $N_{\mathrm{cfg}}=199$ and an initial connection time limit of $T_C=1.0$~s within the total planning time. We ran each planner 100 times per simulated problem and 50 times per real-world task.

The source code for \planner{} is available at: \url{https://github.com/RobotzLd-lab/HoneyBee_Tree}

For the Four Rooms visualization (Fig.~\ref{fig:four-rooms-stage-contour}), the per-stage marker counts were smoothed on a $64\times64$ grid and aggregated into a $16\times16$ heatmap.

\subsection{Simulated Path-Planning Benchmarks}
The planners were tested across three distinct benchmarks in four domains: $\mathbb{R}^{4}$, $\mathbb{R}^{8}$, $\mathbb{R}^{16}$, and $\mathbb{R}^{32}$. Each planner ran 100 times per test case. The labels in Fig.~\ref{fig:simulation-benchmarks} indicate the maximum computation time considered in each comparison.

\begin{nolinenumbers}
\begin{figure}[H]
  \centering
  \input{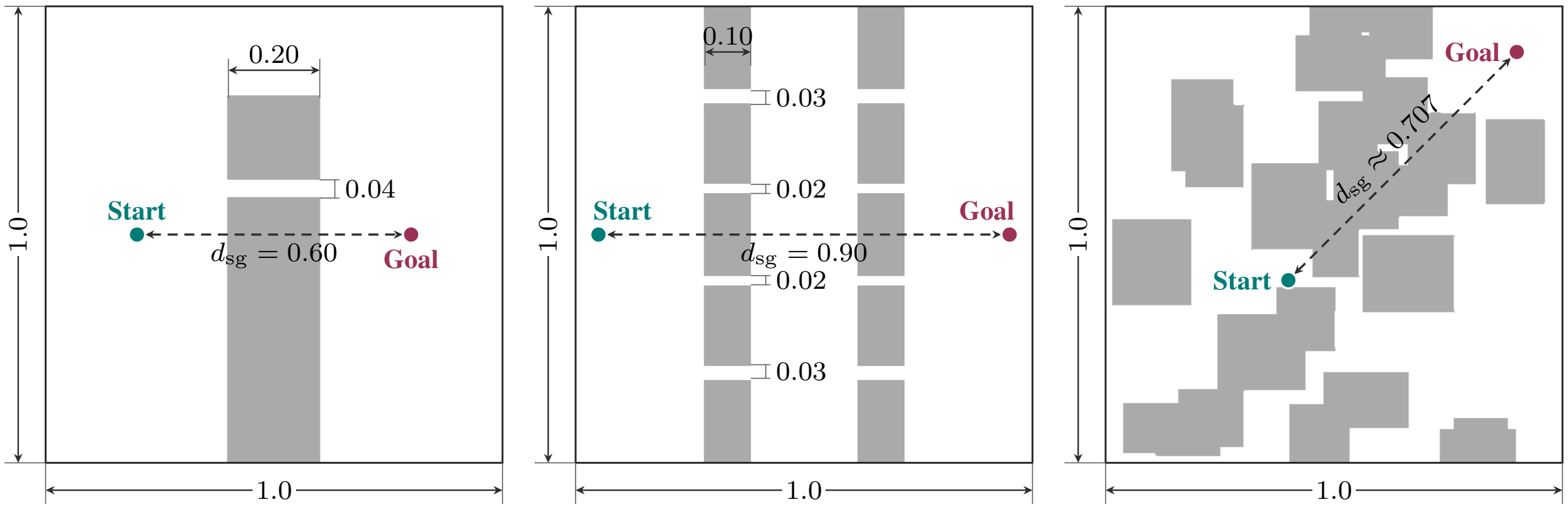}
  \captionsetup{font=paperTableCaption,skip=3pt}
  \caption{Two-dimensional examples of the simulated planning problems. Gray regions denote obstacles in the unit square. The dashed arrows indicate the Euclidean distance $d_{\mathrm{sg}}=\lVert x_g-x_s\rVert_2$ between the start and goal. (a) Wall Gap. The wall spans $0.80$ and is $0.20$ thick. The gap is $0.04$ wide and centered $0.10$ above the horizontal midline. (b) Dividing Walls. Each wall is $0.10$ thick, with gap widths of $0.03$, $0.02$, $0.02$, and $0.03$ from top to bottom. (c) Random Rectangles. This example contains 25 axis-aligned rectangles with side lengths ranging from $0.10$ to $0.20$.}
  \label{fig:simulation-scenes}
\end{figure}
\end{nolinenumbers}

\begin{nolinenumbers}
\begin{paperTable}
  \centering
  % Upper medians of 100 runs at each case's evaluation cutoff.
% Reductions are computed from the unrounded median initial times.
\begingroup
% Benchmark palette with a 15% black mix for the table's small text.
\definecolor{benchAIT}{RGB}{255,211,30}
\definecolor{benchEIT}{RGB}{125,170,115}
\definecolor{benchFIT}{RGB}{251,132,2}
\definecolor{benchABCIT}{RGB}{206,62,21}
\newcommand{\AITMed}[1]{\textcolor{benchAIT!85!black}{#1}}
\newcommand{\EITMed}[1]{\textcolor{benchEIT!85!black}{#1}}
\newcommand{\FITMed}[1]{\textcolor{benchFIT!85!black}{#1}}
\newcommand{\ABCITMed}[1]{\textcolor{benchABCIT!85!black}{#1}}
\newcommand{\BenchArrows}{\AITMed{\(\Uparrow\)}\,/\,\EITMed{\(\Uparrow\)}\,/\,\FITMed{\(\Uparrow\)}}
\captionsetup{type=table,font=paperTableCaption,skip=6pt}

\caption[Simulation results and reductions in initial solution time for \planner]{Upper medians over 100 runs. We report initial solution time $t_{\mathrm{init}}^{\mathrm{med}}$ (s), initial cost $c_{\mathrm{init}}^{\mathrm{med}}$, and final cost $c_{\mathrm{final}}^{\mathrm{med}}$ at the time limit. Unsolved runs count as $\infty$. \BenchArrows\ show the reduction in median initial solution time for \planner{} relative to AIT*, EIT*, and FIT*, respectively. The reduction is $100(1-t_{\mathrm{HBT}^*}^{\mathrm{med}}/t_b^{\mathrm{med}})$ for baseline $b$, using unrounded medians. A dash marks an infinite baseline median.}

\label{tab:simulation-benchmark-summary}

\PaperTableText
\setlength{\tabcolsep}{1.4pt}
\newlength{\BenchGainWidth}
\settowidth{\BenchGainWidth}{00.00}
\newcommand{\BenchGains}[3]{%
  \makebox[\BenchGainWidth]{\AITMed{#1}}\,/\,%
  \makebox[\BenchGainWidth]{\EITMed{#2}}\,/\,%
  \makebox[\BenchGainWidth]{\FITMed{#3}}%
}
\newcommand{\MedHead}[2]{\multicolumn{1}{c}{$#1_{\mathrm{#2}}^{\mathrm{med}}$}}
\begin{tabular*}{\linewidth}{@{\extracolsep{\fill}}l*{4}{rrr}c@{}}
\toprule
& \multicolumn{3}{c}{AIT*\,\cite{aiticra}}
& \multicolumn{3}{c}{EIT*\,\cite{ait}}
& \multicolumn{3}{c}{FIT*\,\cite{fit}}
& \multicolumn{3}{c}{\planner{} (\textbf{ours})}
& \multirow{2}{*}[-2pt]{\PaperTableText \(t_{\mathrm{init}}^{\mathrm{med}}\) \BenchArrows\ (\%)} \\
\cmidrule(lr){2-4}\cmidrule(lr){5-7}\cmidrule(lr){8-10}\cmidrule(lr){11-13}
Case
& \MedHead{t}{init} & \MedHead{c}{init} & \MedHead{c}{final}
& \MedHead{t}{init} & \MedHead{c}{init} & \MedHead{c}{final}
& \MedHead{t}{init} & \MedHead{c}{init} & \MedHead{c}{final}
& \MedHead{t}{init} & \MedHead{c}{init} & \MedHead{c}{final}
& \\
\midrule
WG\,--\,$\mathbb{R}^{4}$ & \AITMed{0.0339} & 1.6720 & 1.3793 & \EITMed{0.0165} & 1.7476 & 0.9535 & \FITMed{0.0160} & 1.5994 & 0.9091 & \ABCITMed{0.0141} & 1.5350 & 0.9758 & \BenchGains{58.48}{14.53}{12.09} \\
WG\,--\,$\mathbb{R}^{8}$ & \AITMed{0.0660} & 2.4791 & 2.3172 & \EITMed{0.0207} & 2.5431 & 1.8064 & \FITMed{0.0196} & 2.3033 & 1.8504 & \ABCITMed{0.0173} & 2.2683 & 1.5747 & \BenchGains{73.75}{16.46}{11.80} \\
WG\,--\,$\mathbb{R}^{16}$ & \AITMed{0.1291} & 4.3911 & 4.3561 & \EITMed{0.0305} & 4.4377 & 3.2356 & \FITMed{0.0362} & 4.1289 & 3.5707 & \ABCITMed{0.0214} & 3.9327 & 2.0513 & \BenchGains{83.38}{29.73}{40.70} \\
WG\,--\,$\mathbb{R}^{32}$ & \AITMed{0.0858} & 4.7321 & 4.3363 & \EITMed{0.0355} & 4.7951 & 4.1223 & \FITMed{0.0344} & 4.7271 & 4.1140 & \ABCITMed{0.0278} & 4.7394 & 4.6334 & \BenchGains{67.64}{21.68}{19.29} \\
\midrule
DW\,--\,$\mathbb{R}^{4}$ & \AITMed{0.3216} & 2.2130 & 2.2036 & \EITMed{0.0702} & 2.3187 & 1.5354 & \FITMed{0.0623} & 2.1311 & 1.5121 & \ABCITMed{0.0485} & 1.9741 & 1.4791 & \BenchGains{84.92}{30.92}{22.16} \\
DW\,--\,$\mathbb{R}^{8}$ & \AITMed{0.4372} & 3.6873 & 3.5358 & \EITMed{0.0928} & 3.6729 & 2.3646 & \FITMed{0.0821} & 3.3698 & 2.4848 & \ABCITMed{0.0604} & 3.1223 & 2.3244 & \BenchGains{86.19}{34.94}{26.40} \\
DW\,--\,$\mathbb{R}^{16}$ & \AITMed{0.6427} & 8.9721 & 8.6872 & \EITMed{0.1772} & 6.5736 & 3.9647 & \FITMed{0.1483} & 6.1798 & 4.1130 & \ABCITMed{0.0903} & 5.4582 & 4.1334 & \BenchGains{85.94}{49.02}{39.09} \\
DW\,--\,$\mathbb{R}^{32}$ & \AITMed{0.9864} & 19.1509 & 19.1509 & \EITMed{0.3075} & 10.6410 & 6.1988 & \FITMed{0.2611} & 9.8298 & 6.3402 & \ABCITMed{0.1372} & 8.2229 & 6.8526 & \BenchGains{86.09}{55.38}{47.45} \\
\midrule
RR\,--\,$\mathbb{R}^{4}$ & \AITMed{0.4667} & 2.3410 & 1.6743 & \EITMed{0.2013} & 2.1156 & 1.4255 & \FITMed{0.1628} & 1.7474 & 1.4003 & \ABCITMed{0.1454} & 1.7606 & 1.4116 & \BenchGains{68.84}{27.76}{10.67} \\
RR\,--\,$\mathbb{R}^{8}$ & \AITMed{\(\infty\)} & \(\infty\) & \(\infty\) & \EITMed{0.3695} & 3.5231 & 2.8549 & \FITMed{0.3435} & 3.4049 & 2.7871 & \ABCITMed{0.2662} & 3.1794 & 2.5463 & \BenchGains{\textemdash}{27.97}{22.52} \\
RR\,--\,$\mathbb{R}^{16}$ & \AITMed{1.5173} & 7.4461 & 6.8549 & \EITMed{0.5654} & 5.4923 & 4.1437 & \FITMed{0.5300} & 5.3807 & 4.1408 & \ABCITMed{0.4547} & 4.6746 & 4.5078 & \BenchGains{70.04}{19.58}{14.21} \\
RR\,--\,$\mathbb{R}^{32}$ & \AITMed{\(\infty\)} & \(\infty\) & \(\infty\) & \EITMed{1.4419} & 9.7719 & 8.3352 & \FITMed{1.4189} & 9.2486 & 8.2189 & \ABCITMed{1.0064} & 8.1402 & 7.1157 & \BenchGains{\textemdash}{30.20}{29.07} \\
\bottomrule
\end{tabular*}\par
\endgroup

\end{paperTable}
\end{nolinenumbers}

In the first scenario, a constrained Wall Gap (WG) environment with a single narrow gap was simulated (Fig.~\ref{fig:simulation-scenes}a). All feasible paths must pass through the same gap, making sufficient sampling in its vicinity crucial for efficient path discovery. Fig.~\ref{fig:simulation-benchmarks}[a]--[d] shows that \planner{} achieved the shortest median initial solution time among the SOTA planners across all four dimensions.

The second test simulated a Dividing Walls (DW) environment with multiple narrow gaps (Fig.~\ref{fig:simulation-scenes}b). Feasible paths must cross two successive walls, and different combinations of gaps offer alternative routes to the goal. As shown in Fig.~\ref{fig:simulation-benchmarks}[e]--[h], \planner{} achieved both the shortest median initial solution time and the lowest median initial solution cost across all four dimensions.

In the third scenario, randomly distributed axis-aligned hyperrectangles of varying widths created a nonconvex free space (Fig.~\ref{fig:simulation-scenes}c). As shown in Fig.~\ref{fig:simulation-benchmarks}[i]--[l], \planner{} consistently achieved the shortest median initial solution time in the Random Rectangles (RR) benchmark while maintaining competitive initial solution costs.

\begin{nolinenumbers}
\begin{figure}[H]
  \centering
  % Panel layout for simulation results.
% Rows: wall gap (09--12), dividing walls (01--04), random rectangles (05--08).
\begin{minipage}{\linewidth}
\centering
\newcommand{\benchmarkPanel}[1]{%
  \shortstack[c]{%
    #1\\
    \hspace{.007\linewidth}{\scriptsize Computation time [s]}}}
\newcommand{\benchmarkAxes}{%
  \raisebox{.055\linewidth}{%
    \includegraphics[width=.021\linewidth,pagebox=cropbox]{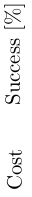}}}
% MaxTime values follow the final time of the plotted success curves.
\newcommand{\benchmarkLabel}[4]{{\scriptsize [#1] #2 in $\mathbb{R}^{#3}$ - MaxTime: #4s}}
\resizebox{\linewidth}{!}{%
\begin{tabular}[b]{@{}l*{4}{@{\hspace{.009\linewidth}}c}@{}}
  \benchmarkAxes & \benchmarkPanel{%
      \includegraphics[width=.232\linewidth,pagebox=cropbox,trim=0bp 14bp 0bp 0bp,clip]{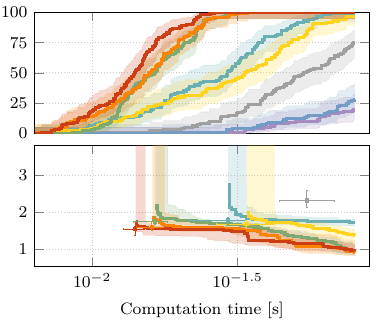}}
    & \benchmarkPanel{%
      \includegraphics[width=.232\linewidth,pagebox=cropbox,trim=0bp 14bp 0bp 0bp,clip]{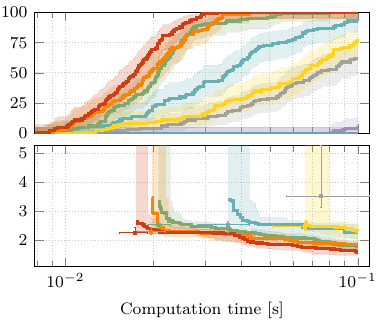}}
    & \benchmarkPanel{%
      \includegraphics[width=.232\linewidth,pagebox=cropbox,trim=0bp 14bp 0bp 0bp,clip]{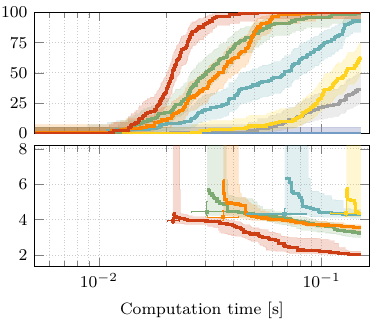}}
    & \benchmarkPanel{%
      \includegraphics[width=.232\linewidth,pagebox=cropbox,trim=0bp 14bp 0bp 0bp,clip]{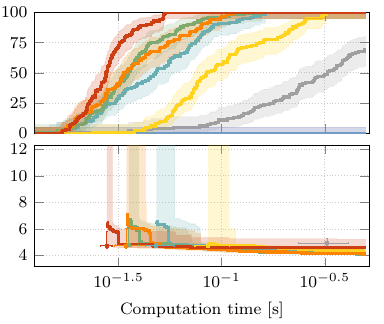}} \\[-4pt]
  & \benchmarkLabel{a}{WG}{4}{0.08} & \benchmarkLabel{b}{WG}{8}{0.10}
  & \benchmarkLabel{c}{WG}{16}{0.15} & \benchmarkLabel{d}{WG}{32}{0.50} \\[1pt]
  \benchmarkAxes & \benchmarkPanel{%
      \includegraphics[width=.232\linewidth,pagebox=cropbox,trim=0bp 14bp 0bp 0bp,clip]{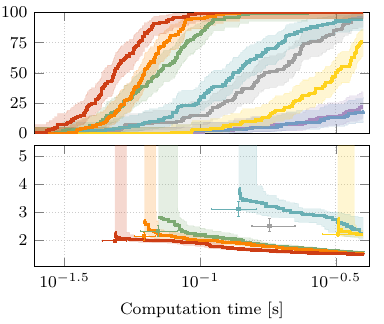}}
    & \benchmarkPanel{%
      \includegraphics[width=.232\linewidth,pagebox=cropbox,trim=0bp 14bp 0bp 0bp,clip]{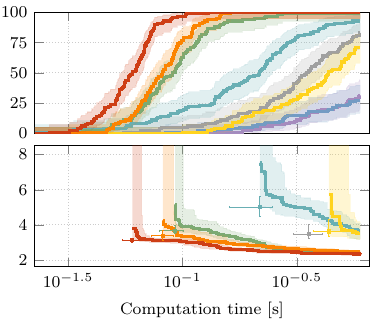}}
    & \benchmarkPanel{%
      \includegraphics[width=.232\linewidth,pagebox=cropbox,trim=0bp 14bp 0bp 0bp,clip]{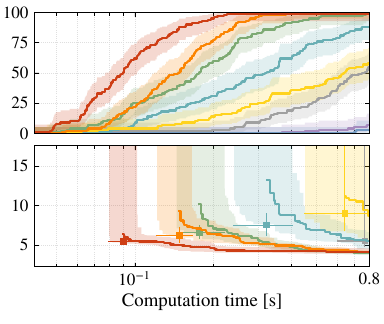}}
    & \benchmarkPanel{%
      \includegraphics[width=.232\linewidth,pagebox=cropbox,trim=0bp 14bp 0bp 0bp,clip]{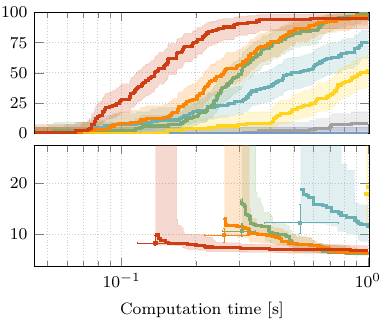}} \\[-4pt]
  & \benchmarkLabel{e}{DW}{4}{0.40} & \benchmarkLabel{f}{DW}{8}{0.60}
  & \benchmarkLabel{g}{DW}{16}{0.80} & \benchmarkLabel{h}{DW}{32}{1.00} \\[1pt]
  \benchmarkAxes & \benchmarkPanel{%
      \includegraphics[width=.232\linewidth,pagebox=cropbox,trim=0bp 14bp 0bp 0bp,clip]{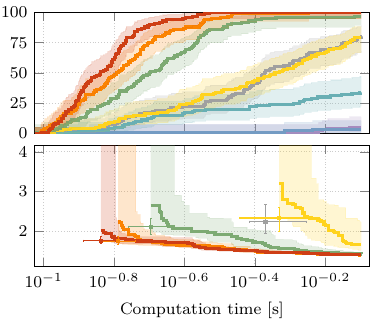}}
    & \benchmarkPanel{%
      \includegraphics[width=.232\linewidth,pagebox=cropbox,trim=0bp 14bp 0bp 0bp,clip]{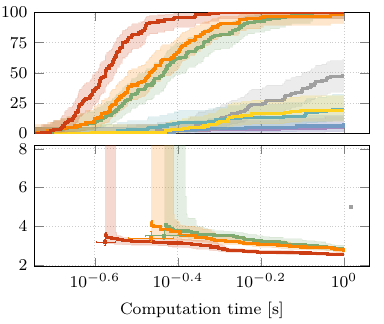}}
    & \benchmarkPanel{%
      \includegraphics[width=.232\linewidth,pagebox=cropbox,trim=0bp 14bp 0bp 0bp,clip]{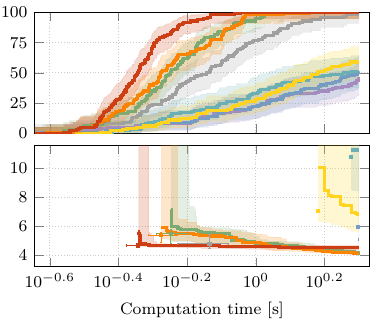}}
    & \benchmarkPanel{%
      \includegraphics[width=.232\linewidth,pagebox=cropbox,trim=0bp 14bp 0bp 0bp,clip]{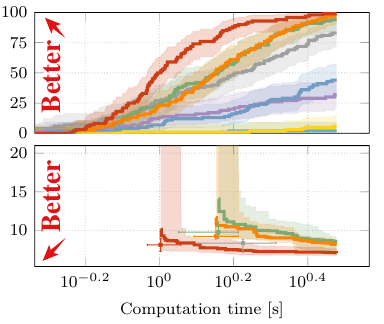}} \\[-4pt]
  & \benchmarkLabel{i}{RR}{4}{0.80} & \benchmarkLabel{j}{RR}{8}{1.00}
  & \benchmarkLabel{k}{RR}{16}{2.00} & \benchmarkLabel{l}{RR}{32}{3.00}
\end{tabular}}\par
% Match the colors and square markers of the PDT curves.
\begingroup
\scriptsize
\definecolor{legendRRT}{RGB}{160,160,160}
\definecolor{legendIRRT}{RGB}{166,139,190}
\definecolor{legendLBT}{RGB}{115,155,195}
\definecolor{legendABIT}{RGB}{105,175,180}
\definecolor{legendAIT}{RGB}{255,211,30}
\definecolor{legendEIT}{RGB}{125,170,115}
\definecolor{legendFIT}{RGB}{251,132,2}
\definecolor{legendHBDC}{RGB}{206,62,21}
\newcommand{\benchmarkKey}[2]{%
  \tikz[baseline=-.5ex]{\draw[#1,line width=.7pt] (0,0)--(.24,0);
    \fill[#1] (.10,-.02) rectangle (.14,.02);}\,#2}
\setlength{\fboxsep}{3pt}
\resizebox{\linewidth}{!}{\fbox{%
  \benchmarkKey{legendRRT}{RRT-Connect}\enspace
  \benchmarkKey{legendIRRT}{Informed RRT*}\enspace
  \benchmarkKey{legendLBT}{LBTRRT}\enspace
  \benchmarkKey{legendABIT}{ABIT*}\enspace
  \benchmarkKey{legendAIT}{AIT*}\enspace
  \benchmarkKey{legendEIT}{EIT*}\enspace
  \benchmarkKey{legendFIT}{FIT*}\enspace
  \benchmarkKey{legendHBDC}{\planner{}}}}\par
\endgroup
\par
\end{minipage}

  \captionsetup{font=paperTableCaption,skip=3pt}
  \caption{Simulation results for Wall Gap [a]--[d], Dividing Walls [e]--[h], and Random Rectangles [i]--[l]. Columns correspond to 4, 8, 16, and 32 dimensions. Upper plots show cumulative success rates. Lower plots show initial solution time and initial cost (markers with error bars) and the best solution cost over time (lines).}
  \label{fig:simulation-benchmarks}
\end{figure}
\end{nolinenumbers}

As shown in Tab.~\ref{tab:simulation-benchmark-summary}, \planner{} consistently outperformed the SOTA planners in median initial solution time ($t_{\mathrm{init}}^{\mathrm{med}}$). For instance, in WG-$\mathbb{R}^{16}$, \planner{} achieved a $t_{\mathrm{init}}^{\mathrm{med}}$ of 0.0214~s, which was 29.73\% shorter than that of EIT*. Similarly, in RR-$\mathbb{R}^{32}$, \planner{} reduced $t_{\mathrm{init}}^{\mathrm{med}}$ by 29.07\% and median initial solution cost ($c_{\mathrm{init}}^{\mathrm{med}}$) by 11.98\% compared with FIT*. The time reductions were even greater in DW-$\mathbb{R}^{16}$ and DW-$\mathbb{R}^{32}$, where \planner{} reduced $t_{\mathrm{init}}^{\mathrm{med}}$ by 39.09\% and 47.45\%, respectively, compared with FIT*. The corresponding reductions in $c_{\mathrm{init}}^{\mathrm{med}}$ were 11.68\% and 16.35\%.

Overall, \planner{} achieved the shortest median initial solution time in all 12 test cases and the lowest median initial solution cost in 10 of them. These results highlight the efficiency of \planner{} in finding high-quality initial paths in confined spaces.

\FloatBarrier
\subsection{Real-world Manipulation Tasks}
We compared \planner{} with the SOTA planners AIT*, EIT*, and FIT* on three robotic platforms, namely AgileX Dual-Arm, Unitree G1, and Galaxea R1 Pro (Fig.~\ref{fig:real-world-planning}). Each planner ran 50 trials per task. We measured planning success as the fraction of trials in which the planner found a collision-free path from the start configuration to the goal region within the time limit. For each planner and task, we report the median of the retained cost records, using the first native cost OMPL logged per trial.

\subsubsection{Partially open box loading task}
Fig.~\ref{fig:real-world-planning}a illustrates the manipulation sequence for the box loading task using the AgileX Dual-Arm robot in $\mathbb{R}^{12}$. The two arms grasped two objects from a table and placed them inside a partially open box. The lid was inclined at $40^\circ$ to the plane of the opening, restricting the space available for manipulation. The grippers and objects had to clear both the rim and lid. All planners were given 2.0~s per trial.

As shown in Fig.~\ref{fig:real-world-planning}d, \planner{} achieved a planning success rate of 90\% over 50 trials with a median solution cost of 16.76. FIT* achieved a success rate of 72\% with a median cost of 23.55. EIT* had a success rate of 58\% with a median cost of 24.91, whereas AIT* recorded a success rate of 36\% with a median cost of 26.09.

\subsubsection{Object retrieval through a narrow display gap}
The manipulation sequence for the second task is shown in Fig.~\ref{fig:real-world-planning}b. The Unitree G1 humanoid robot, equipped with Dex1-1 two-finger grippers, retrieved two objects from behind a pair of displays. The challenge was to maneuver the grippers through the narrow gap between the displays and withdraw the grasped objects through the same gap without colliding with either display. Each planner was allocated 2.0~s to solve this constrained manipulation problem in $\mathbb{R}^{14}$.

As shown in Fig.~\ref{fig:real-world-planning}e, \planner{} achieved a planning success rate of 100\% over 50 trials with a median solution cost of 24.92. FIT* had a success rate of 90\% with a median cost of 49.65. AIT* achieved a success rate of 82\% with a median cost of 49.95, while EIT* recorded a success rate of 76\% with a median cost of 52.18.

\subsubsection{Cabinet shelf object transfer task}
In the third task, the Galaxea R1 Pro retrieved one object from each of two cabinet compartments at different heights and transferred both objects to the top compartment (Fig.~\ref{fig:real-world-planning}c). The grippers and objects had to clear the shelf partitions during both retrieval and insertion. Each planner was given 3.0~s to solve the cabinet transfer problem in $\mathbb{R}^{18}$.

As shown in Fig.~\ref{fig:real-world-planning}f, \planner{} achieved a planning success rate of 92\% over 50 trials with a median solution cost of 31.50. FIT* had a success rate of 54\% with a median cost of 50.43. EIT* achieved a success rate of 44\% with a median cost of 53.80, whereas AIT* recorded a success rate of 18\% with a median cost of 54.32.

Overall, \planner{} achieved the highest planning success rate and the lowest median solution cost among the four planners across all three real-world manipulation tasks. These results demonstrate the effectiveness of \planner{} for high-DOF robotic manipulation in confined spaces.

\clearpage
\begingroup
  \providecommand{\FigVideoText}[1]{#1}
  \enlargethispage{7pt}
  \captionsetup{type=figure,font={small,stretch=0.86},skip=10pt}
  \centering
  \begingroup
  \nolinenumbers
  % The scene labels match the ordering in real-planning-results.tex.
\begingroup
\newlength{\sceneFrameWidth}
\setlength{\sceneFrameWidth}{\dimexpr(\linewidth-8pt)/5\relax}
\setlength{\parskip}{0pt}
\definecolor{featureGold}{HTML}{FFDA57}
\definecolor{featureInk}{HTML}{152E40}
\newcommand{\featureLabel}[3]{%
  \draw[featureGold,line width=.85pt,preaction={draw=featureInk,opacity=.55,line width=1.35pt}] (#1)--(#2);
  \filldraw[fill=featureGold,draw=featureInk,line width=.35pt] (#2) circle[radius=1.45pt];
  \node[fill=featureGold,text=featureInk,rounded corners=.7pt,font=\scriptsize\bfseries,inner xsep=2pt,inner ysep=1.2pt] at (#1){#3};}
\definecolor{startGreen}{HTML}{23825F}
\definecolor{goalRed}{HTML}{BC5050}
\newcommand{\stateTag}[2]{%
  \node[anchor=north west,rounded corners=.8pt,inner xsep=3pt,inner ysep=1.5pt,
    fill=#1,text=white,font=\scriptsize\bfseries] at (.035,.97) {#2};}
\newcommand{\featurea}{%
  \featureLabel{.207,.923}{.425,.856}{Box lid}
  \begin{scope}[shift={(.253,.7615)},x=1pt,y=1pt]
  \tikzset{angleGuide/.style={draw=featureGold,line width=.68pt,line cap=round,preaction={draw=featureInk,line width=1.18pt,opacity=.82}}}
  \draw[angleGuide] (17.1,9.25)--(0,0)--(17.1,-2.65);
  \draw[angleGuide] (-8.8:6.4pt) arc[start angle=-8.8,end angle=28.4,radius=6.4pt];
  \node[fill=featureGold,text=featureInk,font=\fontsize{6.8}{7}\selectfont\bfseries,inner xsep=.7pt,inner ysep=.55pt,rounded corners=.5pt] at (13.4,2.2){40\textdegree};
  \end{scope}}
\newcommand{\featureb}{%
  \begin{scope}[guide/.style={draw=featureGold,line cap=round,line width=.65pt,preaction={draw=featureInk,opacity=.8,line width=1.1pt}},
  measure/.style={guide,line width=.85pt},gapLabel/.style={fill=featureGold,text=featureInk,rounded corners=.6pt,inner xsep=1pt,inner ysep=.75pt,font=\fontsize{6.2}{6.5}\selectfont\bfseries}]
  \draw[guide] (.208,.86)--(.159,.323);
  \draw[guide] (.378,.86)--(.569,.595);
  \foreach \x/\y in {.159/.323,.569/.595}{\filldraw[fill=featureGold,draw=featureInk,line width=.35pt] (\x,\y) circle[radius=1.4pt];}
  \node[fill=featureGold,text=featureInk,rounded corners=.7pt,font=\scriptsize\bfseries,inner xsep=2pt,inner ysep=1.2pt] at (.28,.878){Narrow gap};
  \draw[measure] (.558,.509)--(.586,.536);
  \draw[guide] (.551,.515)--(.565,.503);
  \draw[guide] (.579,.542)--(.593,.530);
  \draw[guide] (.592,.542)--(.702,.648);
  \node[gapLabel,rotate=47.8] at (.689,.635){12\,cm};
  \draw[measure] (.156,.143)--(.277,.263);
  \draw[guide] (.143,.153)--(.169,.133);
  \draw[guide] (.264,.273)--(.290,.253);
  \node[gapLabel,rotate=48.6,inner xsep=.45pt,font=\fontsize{5.6}{6}\selectfont\bfseries] at (.2165,.203){12\,cm};
  \end{scope}}
\newcommand{\featurec}{\featureLabel{.426,.929}{.774,.744}{Shelf edge}}
\newcommand{\annotatedFrame}[2]{%
  \begin{tikzpicture}
    \node[anchor=south west,inner sep=0pt] (frame) at (0,0) {#1};
    \begin{scope}[x={(frame.south east)},y={(frame.north west)}]
      #2
    \end{scope}
  \end{tikzpicture}}
\newcommand{\sceneCaption}[6]{%
  \par\nobreak\vskip2pt
  {\scriptsize\mdseries\unboldmath\makebox[\linewidth][c]{(#1) #2 in $\mathbb{R}^{#4}$-#3-MaxTime:#6\,s-$\Delta T$:#5\,s}\par}\nobreak
  \vskip4pt}

\noindent\hbox to \linewidth{%
  \annotatedFrame{%
    \includegraphics[width=\sceneFrameWidth]{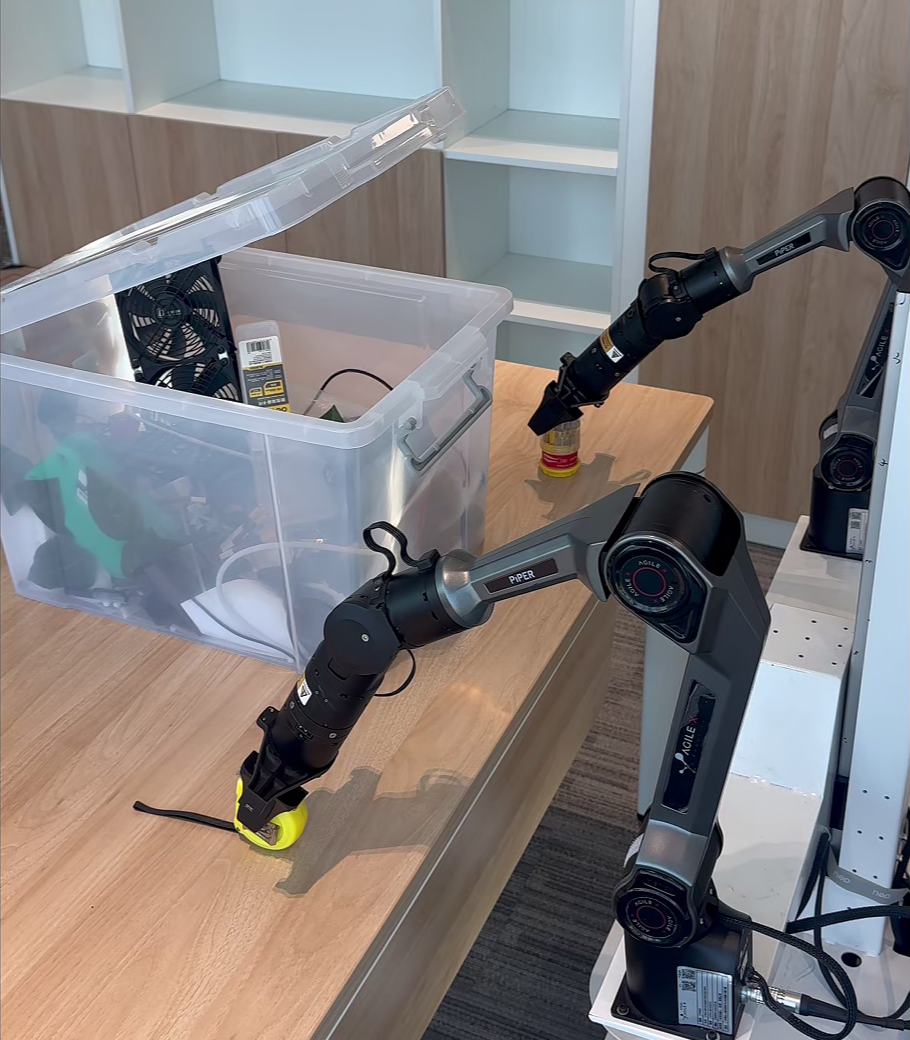}%
  }{\stateTag{startGreen}{Start config.}}\hfil%
  \includegraphics[width=\sceneFrameWidth]{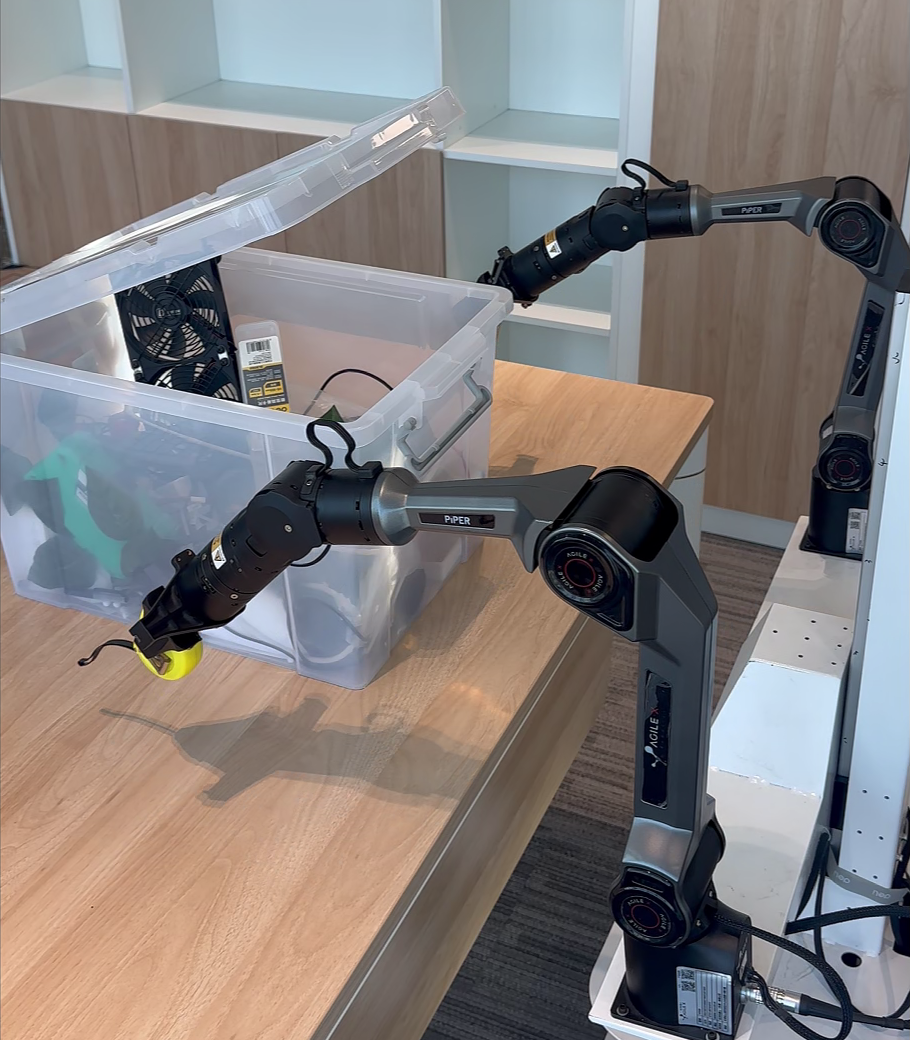}\hfil%
  \annotatedFrame{%
    \includegraphics[width=\sceneFrameWidth]{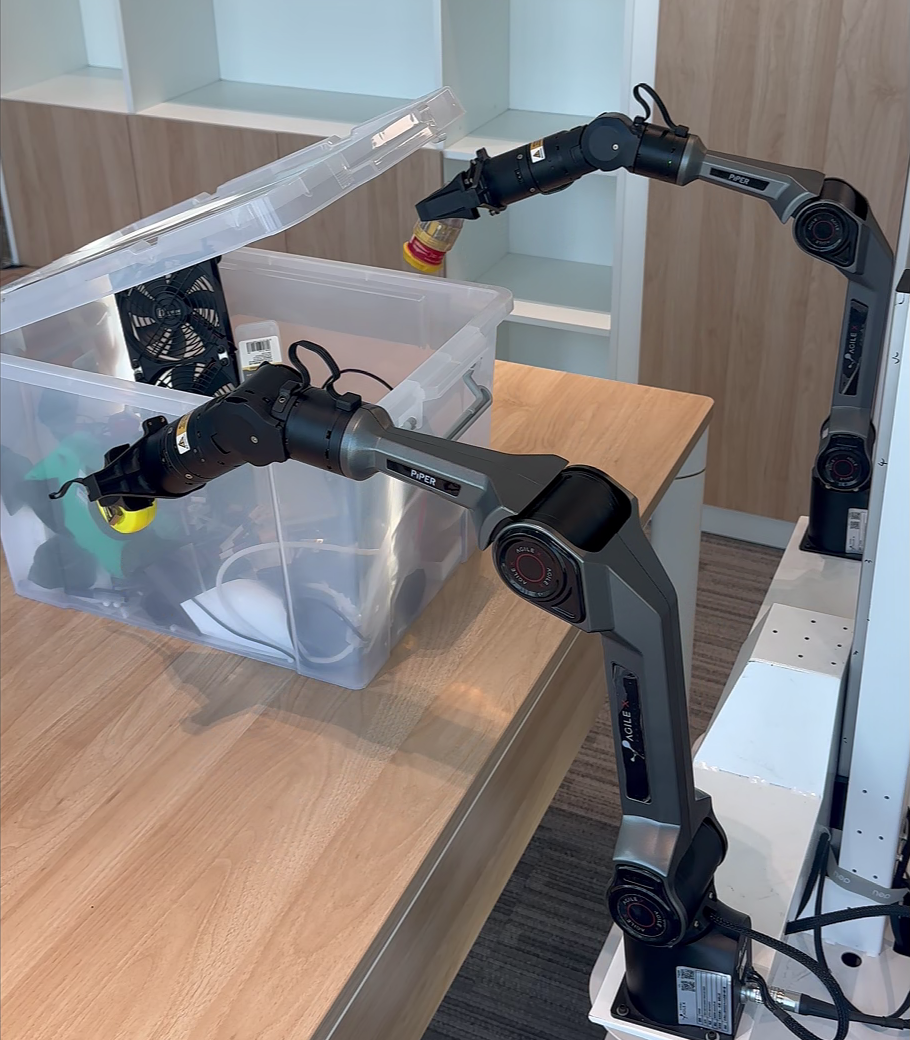}%
  }{\featurea}\hfil%
  \includegraphics[width=\sceneFrameWidth]{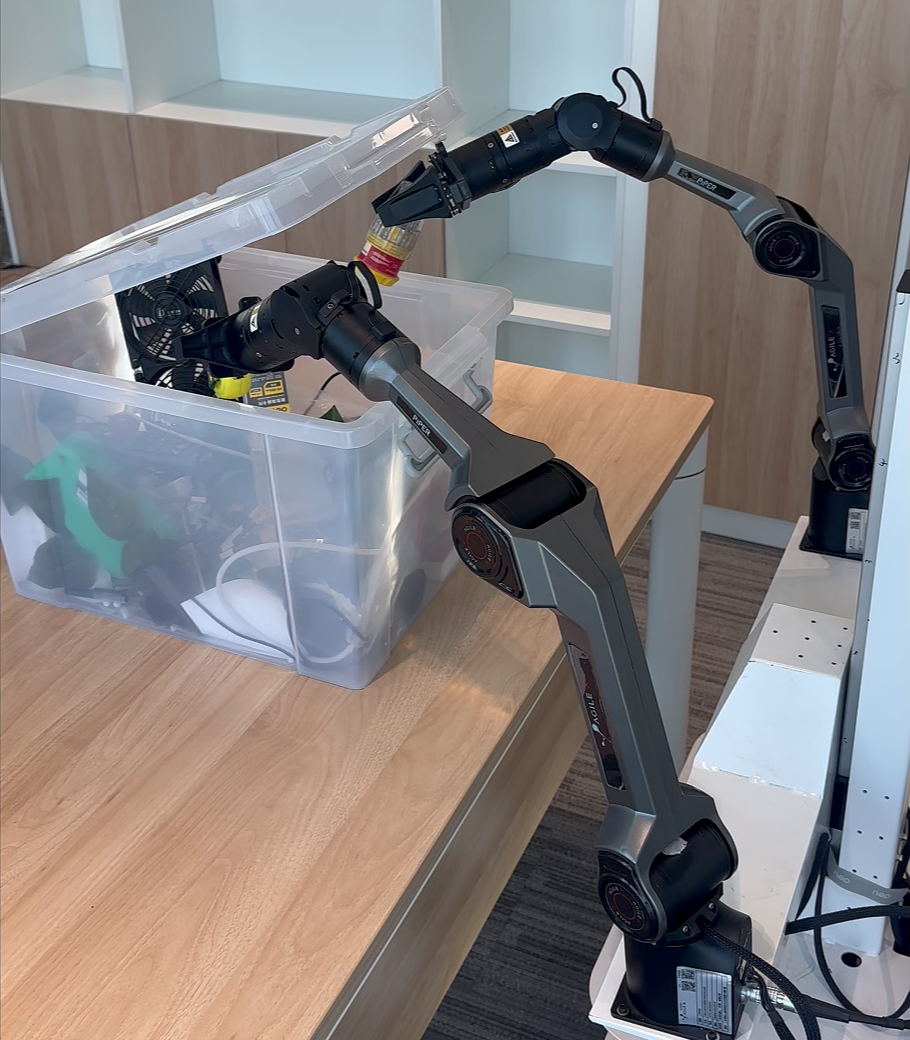}\hfil%
  \annotatedFrame{%
    \includegraphics[width=\sceneFrameWidth]{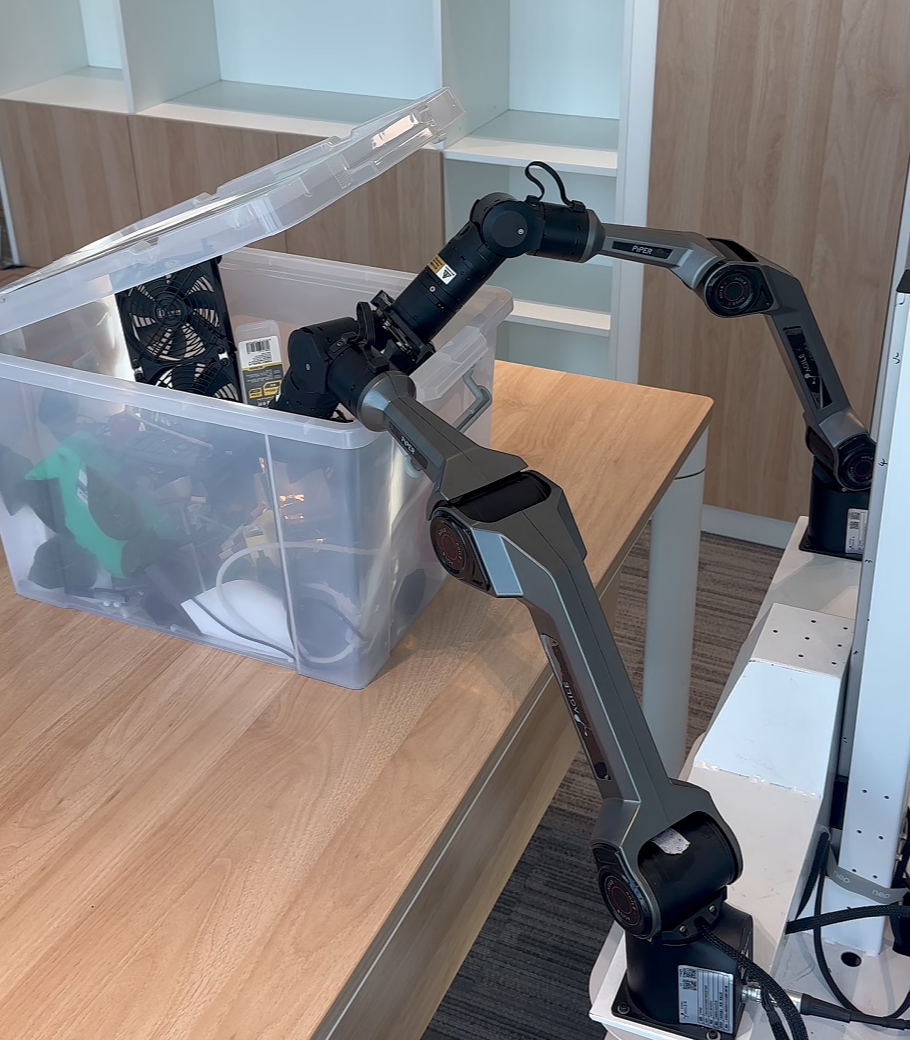}%
  }{\stateTag{goalRed}{Goal config.}}}%
\sceneCaption{a}{Loading Box}{AgileX Dual-Arm}{12}{1.75}{2.00}

\noindent\hbox to \linewidth{%
  \annotatedFrame{%
    \includegraphics[width=\sceneFrameWidth]{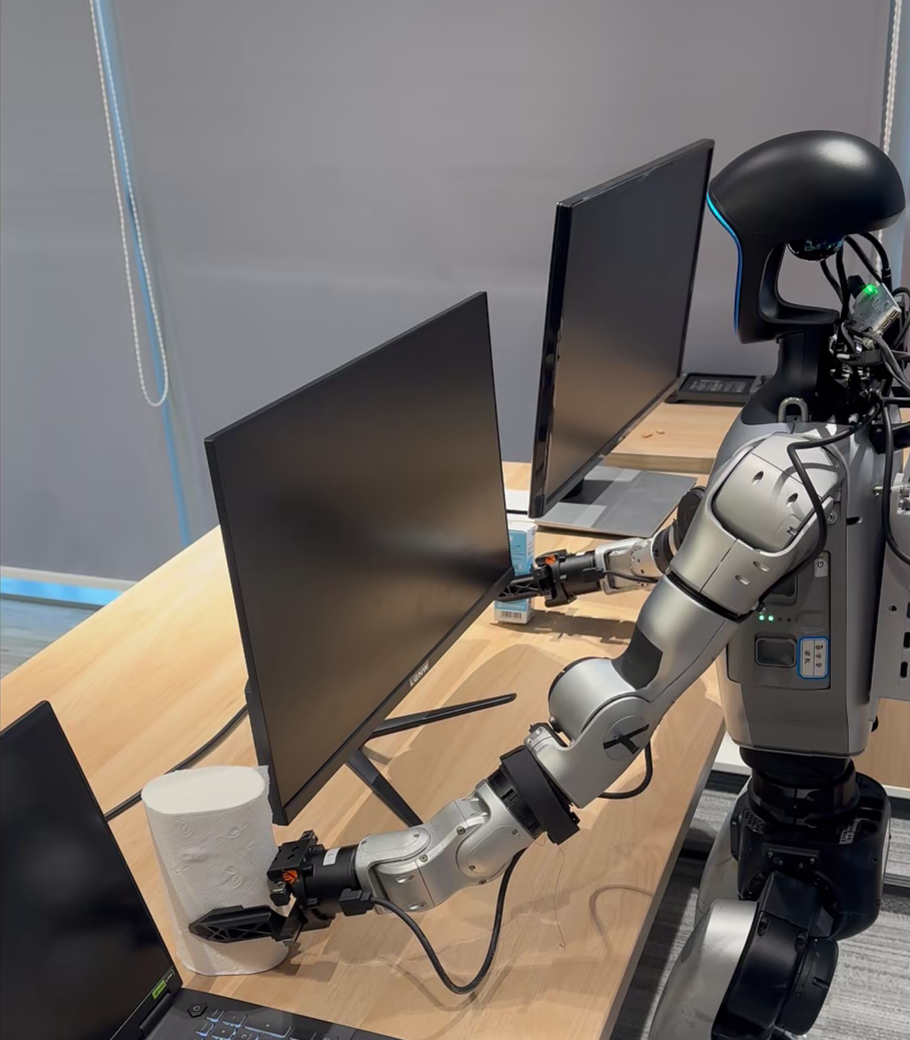}%
  }{\stateTag{startGreen}{Start config.}}\hfil%
  \includegraphics[width=\sceneFrameWidth]{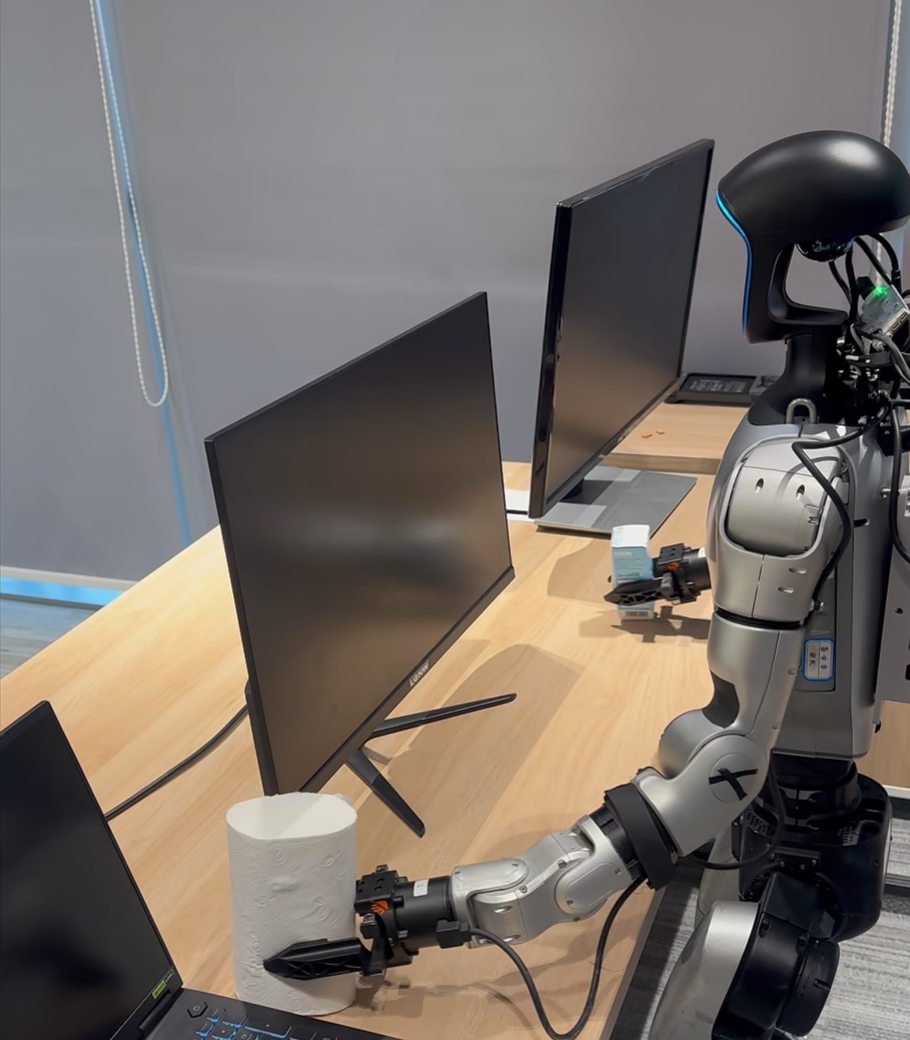}\hfil%
  \annotatedFrame{%
    \includegraphics[width=\sceneFrameWidth]{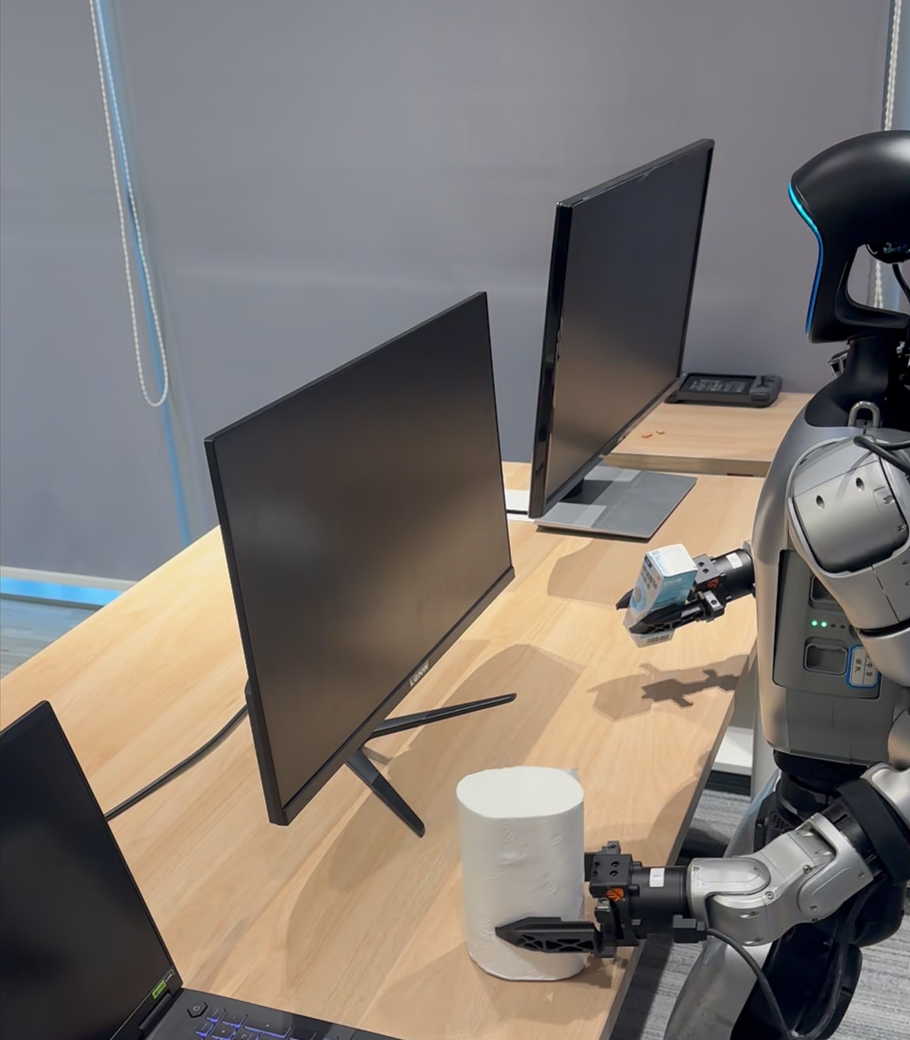}%
  }{\featureb}\hfil%
  \includegraphics[width=\sceneFrameWidth]{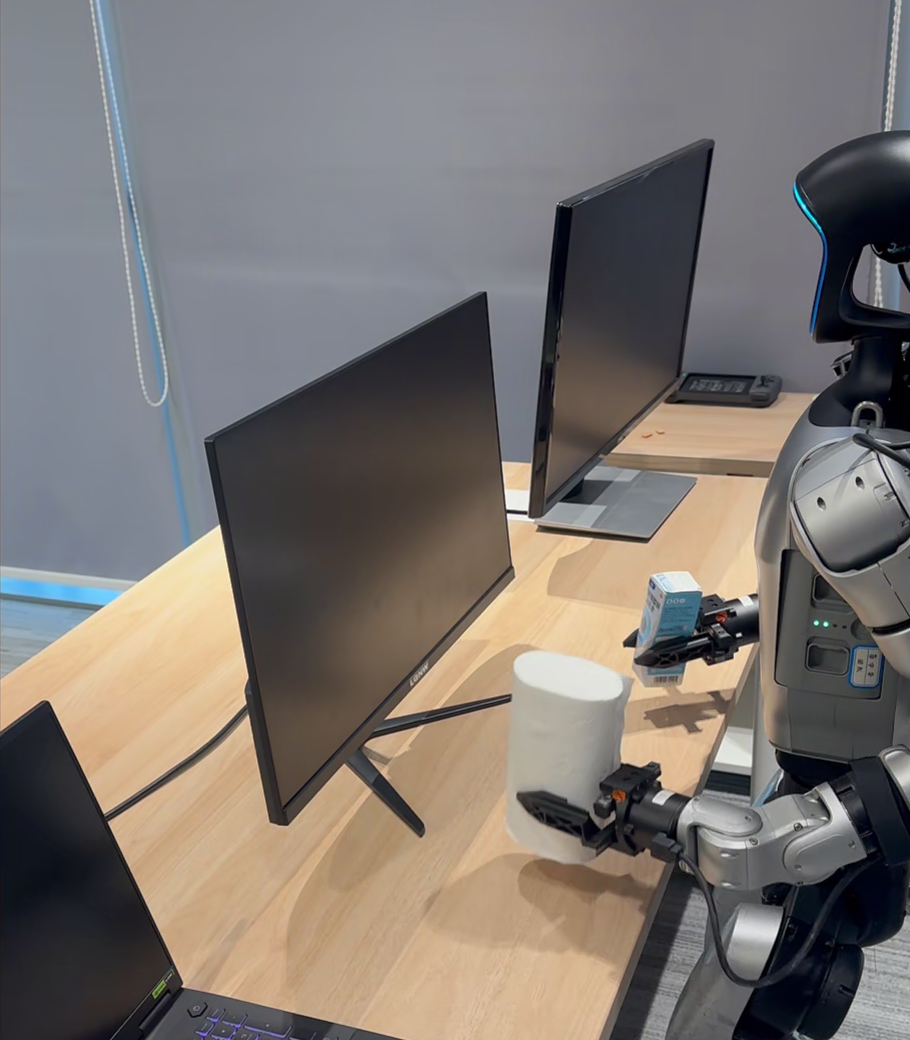}\hfil%
  \annotatedFrame{%
    \includegraphics[width=\sceneFrameWidth]{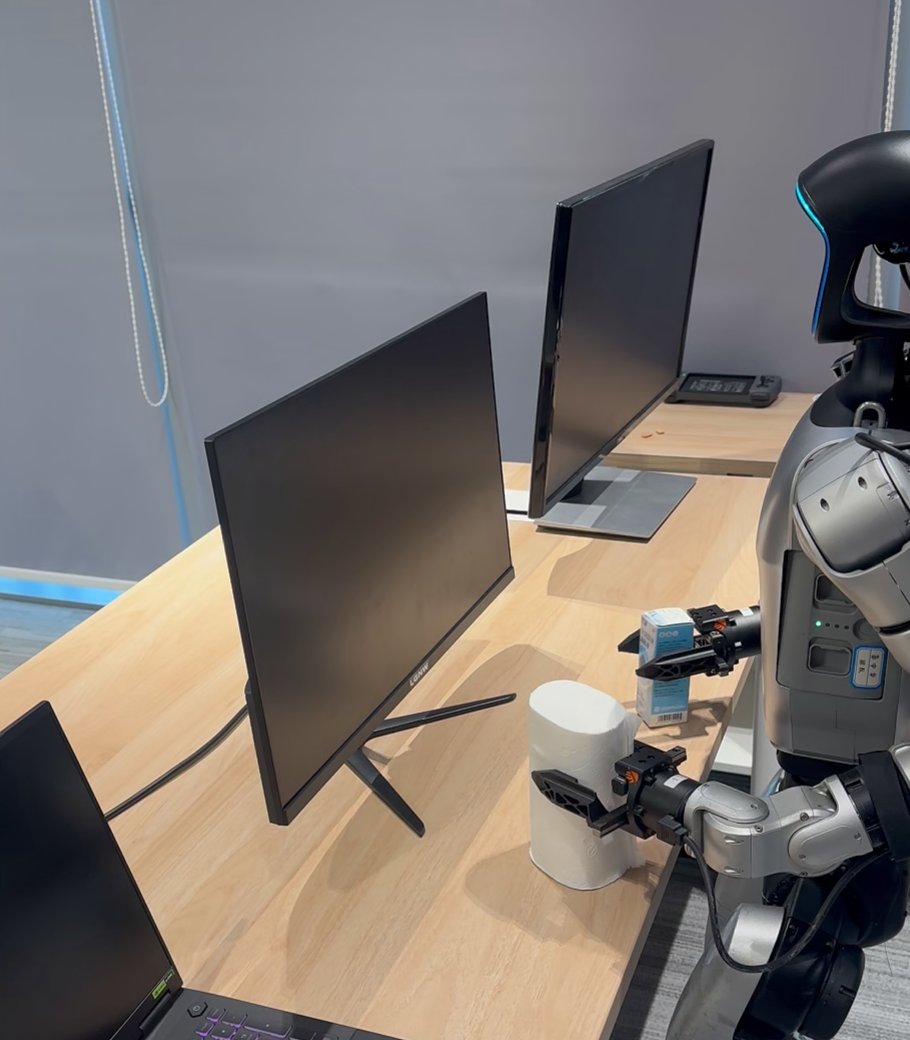}%
  }{\stateTag{goalRed}{Goal config.}}}%
\sceneCaption{b}{Display Gap}{Unitree G1}{14}{1.00}{2.00}

\noindent\hbox to \linewidth{%
  \annotatedFrame{%
    \includegraphics[width=\sceneFrameWidth]{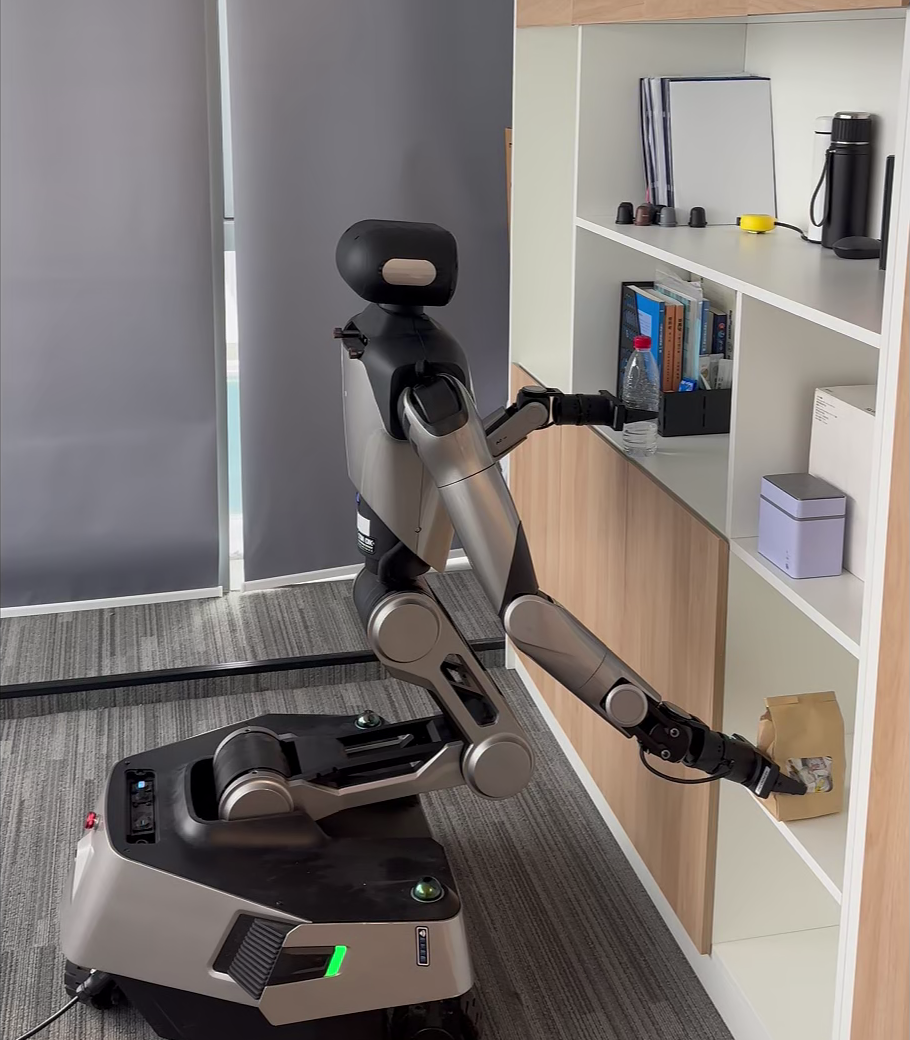}%
  }{\stateTag{startGreen}{Start config.}}\hfil%
  \includegraphics[width=\sceneFrameWidth]{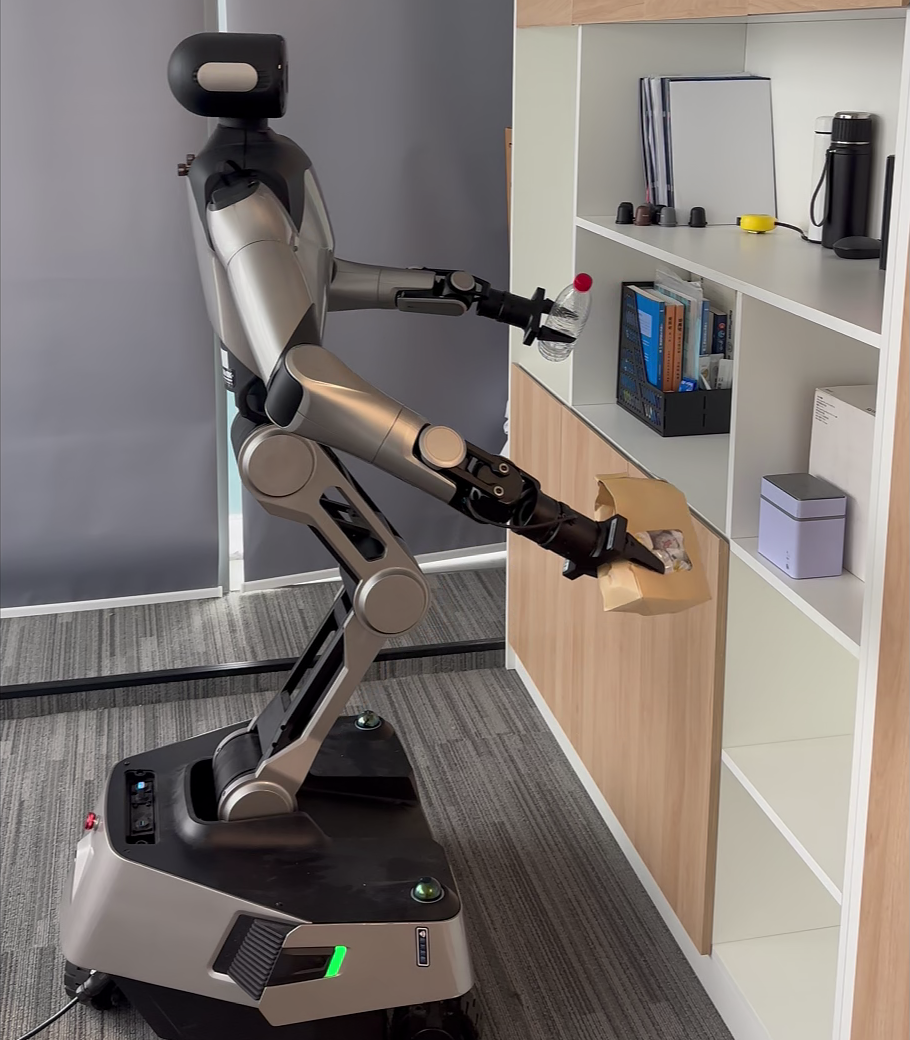}\hfil%
  \annotatedFrame{%
    \includegraphics[width=\sceneFrameWidth]{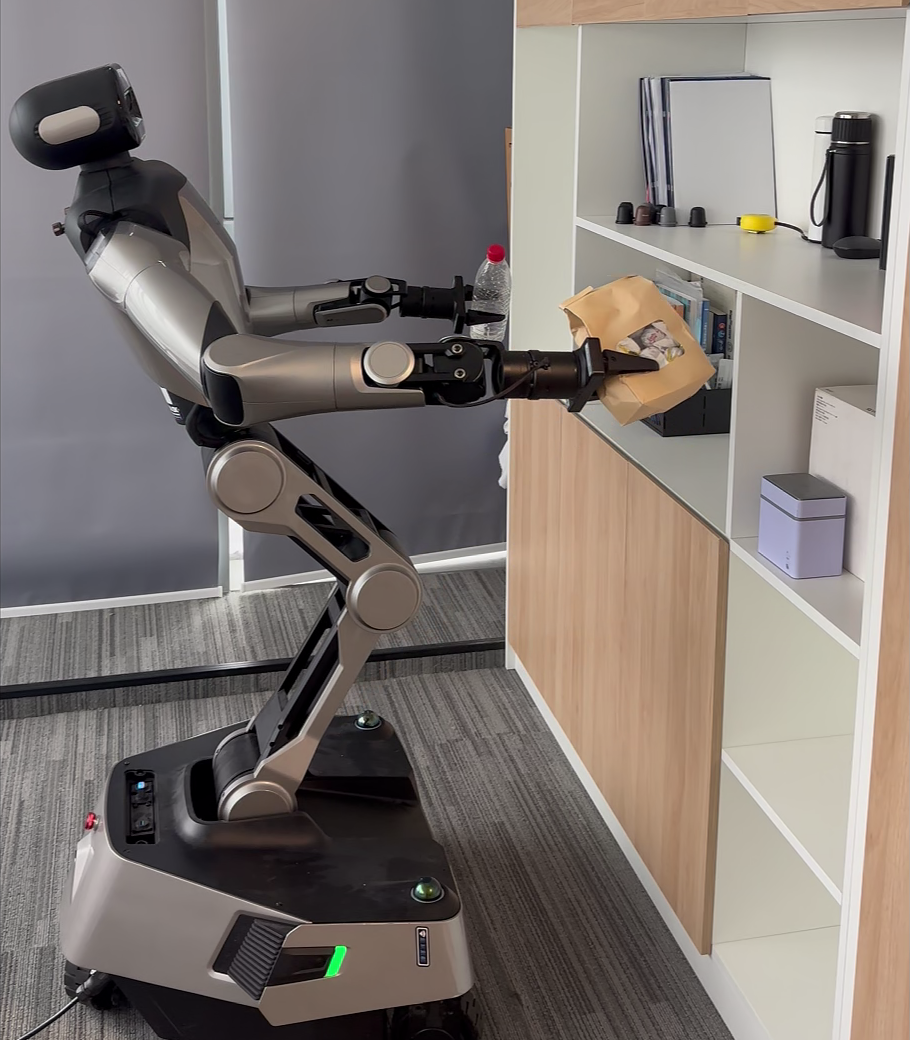}%
  }{\featurec}\hfil%
  \includegraphics[width=\sceneFrameWidth]{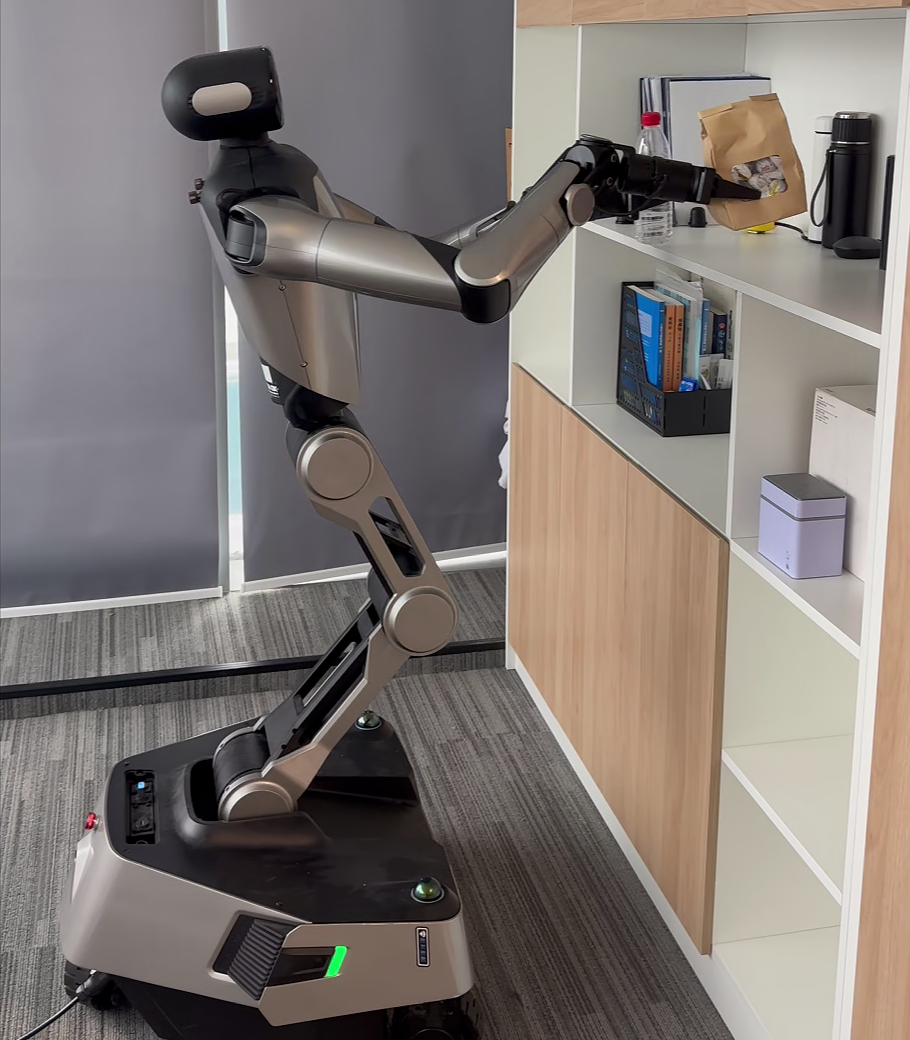}\hfil%
  \annotatedFrame{%
    \includegraphics[width=\sceneFrameWidth]{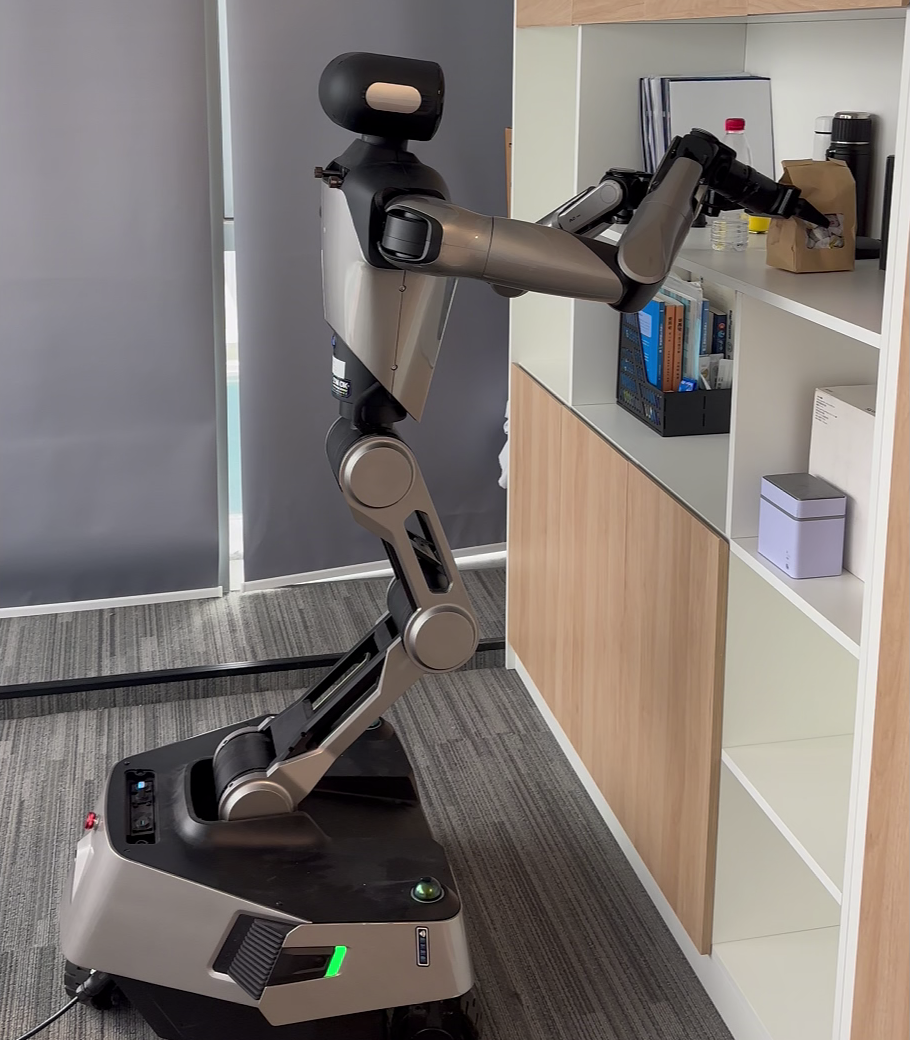}%
  }{\stateTag{goalRed}{Goal config.}}}%
\sceneCaption{c}{Cabinet Shelf}{Galaxea R1 Pro}{18}{2.25}{3.00}
\endgroup

  \vspace{1pt}
  % Fig. 6 (d)--(f): one column per manipulation task.
\begingroup
\definecolor{planningAIT}{HTML}{A9D6E5}
\definecolor{planningEIT}{HTML}{8ECFC9}
\definecolor{planningFIT}{HTML}{F6C89F}
\definecolor{planningABCITC}{HTML}{E76254}
% Stretch each half-violin about its own vertical axis in normalized panel coordinates.
\def\planningAITCenter{.14286}
\def\planningEITCenter{.38095}
\def\planningFITCenter{.61905}
\def\planningABCITCCenter{.85714}
\newcommand{\planningViolin}[2]{%
  \edef\violinCenter{\csname #1Center\endcsname}%
  \begin{scope}[shift={(\violinCenter,0)},xscale=1.65,shift={(-\violinCenter,0)}]
    \fill[#1,opacity=.30] #2 -- cycle;
  \end{scope}}
\newcommand{\planningPoints}[2]{%
  \foreach \point in {#2}{\fill[#1,opacity=.7] \point circle[radius=.78pt];}}
\newcommand{\planningWhisker}[2]{\draw[#1,line width=.6pt] #2;}
\newcommand{\planningBox}[2]{\filldraw[#1,line width=.45pt] #2 -- cycle;}
\newcommand{\planningMedian}[1]{\draw[line width=.8pt] #1;}
\newcommand{\planningMean}[1]{}% Only medians are displayed.

% Geometry transcribed from the six Matplotlib SVGs under statistical chart/.
% Coordinates are normalized to each panel, with its lower-left axis origin at (0,0).
% Cost data retain the original violins, points, notched boxes, whiskers, and medians.

% g1
\newcommand{\planningCostGOne}{%
  \planningPanel{\planningCostWidth}{\planningCostTitle}{0.04099/10,0.26622/30,0.49145/50,0.71668/70,0.94191/90}{%
    \planningViolin{planningAIT}{%
      (0.14286,0.2288)--(0.14286,0.2288)--(0.14286,0.2317)--(0.14286,0.2346)--(0.14286,0.2375)--(0.14286,0.2404)--(0.14286,0.24331)--(0.14286,0.24621)--%
      (0.14286,0.24911)--(0.14286,0.25201)--(0.14286,0.25491)--(0.14286,0.25782)--(0.14286,0.26072)--(0.14286,0.26362)--(0.14286,0.26652)--(0.14286,0.26942)--%
      (0.14286,0.27233)--(0.14286,0.27523)--(0.14286,0.27813)--(0.14286,0.28103)--(0.14286,0.28393)--(0.14286,0.28684)--(0.14286,0.28974)--(0.14286,0.29264)--%
      (0.14286,0.29554)--(0.14286,0.29844)--(0.14286,0.30135)--(0.14286,0.30425)--(0.14286,0.30715)--(0.14286,0.31005)--(0.14286,0.31295)--(0.14286,0.31586)--%
      (0.14286,0.31876)--(0.14286,0.32166)--(0.14286,0.32456)--(0.14286,0.32746)--(0.14286,0.33037)--(0.14286,0.33327)--(0.14286,0.33617)--(0.14286,0.33907)--%
      (0.14286,0.34197)--(0.14286,0.34488)--(0.14286,0.34778)--(0.14286,0.35068)--(0.14286,0.35358)--(0.14286,0.35648)--(0.14286,0.35939)--(0.14286,0.36229)--%
      (0.14286,0.36519)--(0.14286,0.36809)--(0.14286,0.37099)--(0.14286,0.3739)--(0.14286,0.3768)--(0.14286,0.3797)--(0.14286,0.3826)--(0.14286,0.3855)--%
      (0.14286,0.38841)--(0.14286,0.39131)--(0.14286,0.39421)--(0.14286,0.39711)--(0.14286,0.40001)--(0.14286,0.40292)--(0.14286,0.40582)--(0.14286,0.40872)--%
      (0.14286,0.41162)--(0.14286,0.41452)--(0.14286,0.41743)--(0.14286,0.42033)--(0.14286,0.42323)--(0.14286,0.42613)--(0.14286,0.42903)--(0.14286,0.43194)--%
      (0.14286,0.43484)--(0.14286,0.43774)--(0.14286,0.44064)--(0.14286,0.44354)--(0.14286,0.44645)--(0.14286,0.44935)--(0.14286,0.45225)--(0.14286,0.45515)--%
      (0.14286,0.45805)--(0.14286,0.46096)--(0.14286,0.46386)--(0.14286,0.46676)--(0.14286,0.46966)--(0.14286,0.47256)--(0.14286,0.47547)--(0.14286,0.47837)--%
      (0.14286,0.48127)--(0.14286,0.48417)--(0.14286,0.48707)--(0.14286,0.48998)--(0.14286,0.49288)--(0.14286,0.49578)--(0.14286,0.49868)--(0.14286,0.50158)--%
      (0.14286,0.50449)--(0.14286,0.50739)--(0.14286,0.51029)--(0.14286,0.51319)--(0.14286,0.51609)--(0.14286,0.519)--(0.14286,0.5219)--(0.14286,0.5248)--%
      (0.14286,0.5277)--(0.14286,0.5306)--(0.14286,0.53351)--(0.14286,0.53641)--(0.14286,0.53931)--(0.14286,0.54221)--(0.14286,0.54511)--(0.14286,0.54802)--%
      (0.14286,0.55092)--(0.14286,0.55382)--(0.14286,0.55672)--(0.14286,0.55962)--(0.14286,0.56253)--(0.14286,0.56543)--(0.14286,0.56833)--(0.14286,0.57123)--%
      (0.14286,0.57413)--(0.14286,0.57704)--(0.14286,0.57994)--(0.14286,0.58284)--(0.14286,0.58574)--(0.14286,0.58864)--(0.14286,0.59155)--(0.14286,0.59445)--%
      (0.14286,0.59735)--(0.14286,0.60025)--(0.14286,0.60315)--(0.14286,0.60606)--(0.14286,0.60896)--(0.14286,0.61186)--(0.14286,0.61476)--(0.14286,0.61766)--%
      (0.14286,0.62057)--(0.14286,0.62347)--(0.14286,0.62637)--(0.14286,0.62927)--(0.14286,0.63217)--(0.14286,0.63508)--(0.14286,0.63798)--(0.14286,0.64088)--%
      (0.14286,0.64378)--(0.14286,0.64668)--(0.14286,0.64959)--(0.14286,0.65249)--(0.14286,0.65539)--(0.14286,0.65829)--(0.14286,0.66119)--(0.14286,0.6641)--%
      (0.14286,0.667)--(0.14286,0.6699)--(0.14286,0.6728)--(0.14286,0.6757)--(0.14286,0.67861)--(0.14286,0.68151)--(0.14286,0.68441)--(0.14286,0.68731)--%
      (0.14286,0.69021)--(0.14286,0.69312)--(0.14286,0.69602)--(0.14286,0.69892)--(0.14286,0.70182)--(0.14286,0.70472)--(0.14286,0.70763)--(0.14286,0.71053)--%
      (0.14286,0.71343)--(0.14286,0.71633)--(0.14286,0.71923)--(0.14286,0.72214)--(0.14286,0.72504)--(0.14286,0.72794)--(0.14286,0.73084)--(0.14286,0.73374)--%
      (0.14286,0.73665)--(0.14286,0.73955)--(0.14286,0.74245)--(0.14286,0.74535)--(0.14286,0.74825)--(0.14286,0.75116)--(0.14286,0.75406)--(0.14286,0.75696)--%
      (0.14286,0.75986)--(0.14286,0.76276)--(0.14286,0.76567)--(0.14286,0.76857)--(0.14286,0.77147)--(0.14286,0.77437)--(0.14286,0.77727)--(0.14286,0.78018)--%
      (0.14286,0.78308)--(0.14286,0.78598)--(0.14286,0.78888)--(0.14286,0.79178)--(0.14286,0.79469)--(0.14286,0.79759)--(0.14286,0.80049)--(0.14286,0.80339)--%
      (0.14286,0.80629)--(0.14286,0.80629)--(0.14286,0.80629)--(0.14388,0.80339)--(0.14402,0.80049)--(0.14417,0.79759)--(0.14435,0.79469)--(0.14453,0.79178)--%
      (0.14474,0.78888)--(0.14496,0.78598)--(0.1452,0.78308)--(0.14545,0.78018)--(0.14573,0.77727)--(0.14602,0.77437)--(0.14634,0.77147)--(0.14666,0.76857)--%
      (0.14701,0.76567)--(0.14737,0.76276)--(0.14775,0.75986)--(0.14815,0.75696)--(0.14855,0.75406)--(0.14897,0.75116)--(0.1494,0.74825)--(0.14984,0.74535)--%
      (0.15029,0.74245)--(0.15074,0.73955)--(0.15119,0.73665)--(0.15165,0.73374)--(0.1521,0.73084)--(0.15256,0.72794)--(0.15301,0.72504)--(0.15345,0.72214)--%
      (0.15389,0.71923)--(0.15433,0.71633)--(0.15475,0.71343)--(0.15517,0.71053)--(0.15559,0.70763)--(0.15599,0.70472)--(0.15639,0.70182)--(0.15677,0.69892)--%
      (0.15716,0.69602)--(0.15754,0.69312)--(0.15792,0.69021)--(0.1583,0.68731)--(0.15868,0.68441)--(0.15906,0.68151)--(0.15945,0.67861)--(0.15985,0.6757)--%
      (0.16026,0.6728)--(0.16069,0.6699)--(0.16113,0.667)--(0.16159,0.6641)--(0.16208,0.66119)--(0.16258,0.65829)--(0.16312,0.65539)--(0.16368,0.65249)--%
      (0.16427,0.64959)--(0.1649,0.64668)--(0.16555,0.64378)--(0.16623,0.64088)--(0.16695,0.63798)--(0.16769,0.63508)--(0.16847,0.63217)--(0.16928,0.62927)--%
      (0.17011,0.62637)--(0.17097,0.62347)--(0.17185,0.62057)--(0.17276,0.61766)--(0.17368,0.61476)--(0.17462,0.61186)--(0.17558,0.60896)--(0.17655,0.60606)--%
      (0.17753,0.60315)--(0.17852,0.60025)--(0.17951,0.59735)--(0.18051,0.59445)--(0.18151,0.59155)--(0.18251,0.58864)--(0.18351,0.58574)--(0.18451,0.58284)--%
      (0.18551,0.57994)--(0.1865,0.57704)--(0.1875,0.57413)--(0.18849,0.57123)--(0.18948,0.56833)--(0.19046,0.56543)--(0.19145,0.56253)--(0.19243,0.55962)--%
      (0.19341,0.55672)--(0.19439,0.55382)--(0.19536,0.55092)--(0.19634,0.54802)--(0.19731,0.54511)--(0.19827,0.54221)--(0.19923,0.53931)--(0.20017,0.53641)--%
      (0.2011,0.53351)--(0.20202,0.5306)--(0.20291,0.5277)--(0.20378,0.5248)--(0.20462,0.5219)--(0.20543,0.519)--(0.20619,0.51609)--(0.20691,0.51319)--%
      (0.20758,0.51029)--(0.20818,0.50739)--(0.20872,0.50449)--(0.2092,0.50158)--(0.20959,0.49868)--(0.20991,0.49578)--(0.21014,0.49288)--(0.21027,0.48998)--%
      (0.21032,0.48707)--(0.21026,0.48417)--(0.21011,0.48127)--(0.20986,0.47837)--(0.2095,0.47547)--(0.20904,0.47256)--(0.20849,0.46966)--(0.20783,0.46676)--%
      (0.20708,0.46386)--(0.20624,0.46096)--(0.20532,0.45805)--(0.20431,0.45515)--(0.20323,0.45225)--(0.20208,0.44935)--(0.20087,0.44645)--(0.19961,0.44354)--%
      (0.1983,0.44064)--(0.19696,0.43774)--(0.1956,0.43484)--(0.19421,0.43194)--(0.19282,0.42903)--(0.19142,0.42613)--(0.19003,0.42323)--(0.18866,0.42033)--%
      (0.1873,0.41743)--(0.18598,0.41452)--(0.18468,0.41162)--(0.18343,0.40872)--(0.18222,0.40582)--(0.18105,0.40292)--(0.17994,0.40001)--(0.17887,0.39711)--%
      (0.17785,0.39421)--(0.17689,0.39131)--(0.17597,0.38841)--(0.17511,0.3855)--(0.17429,0.3826)--(0.17351,0.3797)--(0.17277,0.3768)--(0.17207,0.3739)--%
      (0.1714,0.37099)--(0.17076,0.36809)--(0.17014,0.36519)--(0.16954,0.36229)--(0.16895,0.35939)--(0.16836,0.35648)--(0.16779,0.35358)--(0.16721,0.35068)--%
      (0.16663,0.34778)--(0.16604,0.34488)--(0.16545,0.34197)--(0.16484,0.33907)--(0.16422,0.33617)--(0.16358,0.33327)--(0.16293,0.33037)--(0.16227,0.32746)--%
      (0.16159,0.32456)--(0.16089,0.32166)--(0.16019,0.31876)--(0.15947,0.31586)--(0.15874,0.31295)--(0.15801,0.31005)--(0.15728,0.30715)--(0.15654,0.30425)--%
      (0.15581,0.30135)--(0.15508,0.29844)--(0.15436,0.29554)--(0.15365,0.29264)--(0.15296,0.28974)--(0.15228,0.28684)--(0.15162,0.28393)--(0.15098,0.28103)--%
      (0.15037,0.27813)--(0.14978,0.27523)--(0.14921,0.27233)--(0.14867,0.26942)--(0.14817,0.26652)--(0.14769,0.26362)--(0.14723,0.26072)--(0.14681,0.25782)--%
      (0.14642,0.25491)--(0.14605,0.25201)--(0.14572,0.24911)--(0.14541,0.24621)--(0.14512,0.24331)--(0.14486,0.2404)--(0.14463,0.2375)--(0.14441,0.2346)--%
      (0.14422,0.2317)--(0.14286,0.2288)}%
    \planningViolin{planningEIT}{%
      (0.38095,0.18063)--(0.38095,0.18063)--(0.38095,0.18452)--(0.38095,0.18841)--(0.38095,0.1923)--(0.38095,0.19619)--(0.38095,0.20008)--(0.38095,0.20397)--%
      (0.38095,0.20785)--(0.38095,0.21174)--(0.38095,0.21563)--(0.38095,0.21952)--(0.38095,0.22341)--(0.38095,0.2273)--(0.38095,0.23119)--(0.38095,0.23508)--%
      (0.38095,0.23897)--(0.38095,0.24286)--(0.38095,0.24674)--(0.38095,0.25063)--(0.38095,0.25452)--(0.38095,0.25841)--(0.38095,0.2623)--(0.38095,0.26619)--%
      (0.38095,0.27008)--(0.38095,0.27397)--(0.38095,0.27786)--(0.38095,0.28175)--(0.38095,0.28564)--(0.38095,0.28952)--(0.38095,0.29341)--(0.38095,0.2973)--%
      (0.38095,0.30119)--(0.38095,0.30508)--(0.38095,0.30897)--(0.38095,0.31286)--(0.38095,0.31675)--(0.38095,0.32064)--(0.38095,0.32453)--(0.38095,0.32841)--%
      (0.38095,0.3323)--(0.38095,0.33619)--(0.38095,0.34008)--(0.38095,0.34397)--(0.38095,0.34786)--(0.38095,0.35175)--(0.38095,0.35564)--(0.38095,0.35953)--%
      (0.38095,0.36342)--(0.38095,0.3673)--(0.38095,0.37119)--(0.38095,0.37508)--(0.38095,0.37897)--(0.38095,0.38286)--(0.38095,0.38675)--(0.38095,0.39064)--%
      (0.38095,0.39453)--(0.38095,0.39842)--(0.38095,0.40231)--(0.38095,0.40619)--(0.38095,0.41008)--(0.38095,0.41397)--(0.38095,0.41786)--(0.38095,0.42175)--%
      (0.38095,0.42564)--(0.38095,0.42953)--(0.38095,0.43342)--(0.38095,0.43731)--(0.38095,0.4412)--(0.38095,0.44508)--(0.38095,0.44897)--(0.38095,0.45286)--%
      (0.38095,0.45675)--(0.38095,0.46064)--(0.38095,0.46453)--(0.38095,0.46842)--(0.38095,0.47231)--(0.38095,0.4762)--(0.38095,0.48009)--(0.38095,0.48397)--%
      (0.38095,0.48786)--(0.38095,0.49175)--(0.38095,0.49564)--(0.38095,0.49953)--(0.38095,0.50342)--(0.38095,0.50731)--(0.38095,0.5112)--(0.38095,0.51509)--%
      (0.38095,0.51898)--(0.38095,0.52286)--(0.38095,0.52675)--(0.38095,0.53064)--(0.38095,0.53453)--(0.38095,0.53842)--(0.38095,0.54231)--(0.38095,0.5462)--%
      (0.38095,0.55009)--(0.38095,0.55398)--(0.38095,0.55787)--(0.38095,0.56176)--(0.38095,0.56564)--(0.38095,0.56953)--(0.38095,0.57342)--(0.38095,0.57731)--%
      (0.38095,0.5812)--(0.38095,0.58509)--(0.38095,0.58898)--(0.38095,0.59287)--(0.38095,0.59676)--(0.38095,0.60065)--(0.38095,0.60453)--(0.38095,0.60842)--%
      (0.38095,0.61231)--(0.38095,0.6162)--(0.38095,0.62009)--(0.38095,0.62398)--(0.38095,0.62787)--(0.38095,0.63176)--(0.38095,0.63565)--(0.38095,0.63954)--%
      (0.38095,0.64342)--(0.38095,0.64731)--(0.38095,0.6512)--(0.38095,0.65509)--(0.38095,0.65898)--(0.38095,0.66287)--(0.38095,0.66676)--(0.38095,0.67065)--%
      (0.38095,0.67454)--(0.38095,0.67843)--(0.38095,0.68231)--(0.38095,0.6862)--(0.38095,0.69009)--(0.38095,0.69398)--(0.38095,0.69787)--(0.38095,0.70176)--%
      (0.38095,0.70565)--(0.38095,0.70954)--(0.38095,0.71343)--(0.38095,0.71732)--(0.38095,0.7212)--(0.38095,0.72509)--(0.38095,0.72898)--(0.38095,0.73287)--%
      (0.38095,0.73676)--(0.38095,0.74065)--(0.38095,0.74454)--(0.38095,0.74843)--(0.38095,0.75232)--(0.38095,0.75621)--(0.38095,0.76009)--(0.38095,0.76398)--%
      (0.38095,0.76787)--(0.38095,0.77176)--(0.38095,0.77565)--(0.38095,0.77954)--(0.38095,0.78343)--(0.38095,0.78732)--(0.38095,0.79121)--(0.38095,0.7951)--%
      (0.38095,0.79898)--(0.38095,0.80287)--(0.38095,0.80676)--(0.38095,0.81065)--(0.38095,0.81454)--(0.38095,0.81843)--(0.38095,0.82232)--(0.38095,0.82621)--%
      (0.38095,0.8301)--(0.38095,0.83399)--(0.38095,0.83788)--(0.38095,0.84176)--(0.38095,0.84565)--(0.38095,0.84954)--(0.38095,0.85343)--(0.38095,0.85732)--%
      (0.38095,0.86121)--(0.38095,0.8651)--(0.38095,0.86899)--(0.38095,0.87288)--(0.38095,0.87677)--(0.38095,0.88065)--(0.38095,0.88454)--(0.38095,0.88843)--%
      (0.38095,0.89232)--(0.38095,0.89621)--(0.38095,0.9001)--(0.38095,0.90399)--(0.38095,0.90788)--(0.38095,0.91177)--(0.38095,0.91566)--(0.38095,0.91954)--%
      (0.38095,0.92343)--(0.38095,0.92732)--(0.38095,0.93121)--(0.38095,0.9351)--(0.38095,0.93899)--(0.38095,0.94288)--(0.38095,0.94677)--(0.38095,0.95066)--%
      (0.38095,0.95455)--(0.38095,0.95455)--(0.38095,0.95455)--(0.38215,0.95066)--(0.38231,0.94677)--(0.38249,0.94288)--(0.38268,0.93899)--(0.3829,0.9351)--%
      (0.38313,0.93121)--(0.38338,0.92732)--(0.38366,0.92343)--(0.38395,0.91954)--(0.38427,0.91566)--(0.38461,0.91177)--(0.38497,0.90788)--(0.38535,0.90399)--%
      (0.38576,0.9001)--(0.38618,0.89621)--(0.38663,0.89232)--(0.3871,0.88843)--(0.38759,0.88454)--(0.3881,0.88065)--(0.38862,0.87677)--(0.38915,0.87288)--%
      (0.3897,0.86899)--(0.39026,0.8651)--(0.39082,0.86121)--(0.39139,0.85732)--(0.39196,0.85343)--(0.39254,0.84954)--(0.3931,0.84565)--(0.39367,0.84176)--%
      (0.39422,0.83788)--(0.39476,0.83399)--(0.39528,0.8301)--(0.39579,0.82621)--(0.39628,0.82232)--(0.39674,0.81843)--(0.39718,0.81454)--(0.3976,0.81065)--%
      (0.39798,0.80676)--(0.39834,0.80287)--(0.39867,0.79898)--(0.39897,0.7951)--(0.39924,0.79121)--(0.39948,0.78732)--(0.3997,0.78343)--(0.39988,0.77954)--%
      (0.40005,0.77565)--(0.40019,0.77176)--(0.40031,0.76787)--(0.40041,0.76398)--(0.4005,0.76009)--(0.40058,0.75621)--(0.40066,0.75232)--(0.40073,0.74843)--%
      (0.4008,0.74454)--(0.40088,0.74065)--(0.40096,0.73676)--(0.40106,0.73287)--(0.40118,0.72898)--(0.40132,0.72509)--(0.40149,0.7212)--(0.40168,0.71732)--%
      (0.40191,0.71343)--(0.40217,0.70954)--(0.40248,0.70565)--(0.40282,0.70176)--(0.40321,0.69787)--(0.40365,0.69398)--(0.40413,0.69009)--(0.40467,0.6862)--%
      (0.40525,0.68231)--(0.40589,0.67843)--(0.40658,0.67454)--(0.40732,0.67065)--(0.40811,0.66676)--(0.40896,0.66287)--(0.40985,0.65898)--(0.4108,0.65509)--%
      (0.41179,0.6512)--(0.41283,0.64731)--(0.41392,0.64342)--(0.41505,0.63954)--(0.41622,0.63565)--(0.41742,0.63176)--(0.41866,0.62787)--(0.41993,0.62398)--%
      (0.42123,0.62009)--(0.42255,0.6162)--(0.42389,0.61231)--(0.42524,0.60842)--(0.4266,0.60453)--(0.42797,0.60065)--(0.42933,0.59676)--(0.43069,0.59287)--%
      (0.43204,0.58898)--(0.43337,0.58509)--(0.43468,0.5812)--(0.43596,0.57731)--(0.4372,0.57342)--(0.43841,0.56953)--(0.43956,0.56564)--(0.44067,0.56176)--%
      (0.44172,0.55787)--(0.4427,0.55398)--(0.44362,0.55009)--(0.44446,0.5462)--(0.44523,0.54231)--(0.44593,0.53842)--(0.44654,0.53453)--(0.44706,0.53064)--%
      (0.4475,0.52675)--(0.44786,0.52286)--(0.44813,0.51898)--(0.44831,0.51509)--(0.4484,0.5112)--(0.44841,0.50731)--(0.44834,0.50342)--(0.44819,0.49953)--%
      (0.44797,0.49564)--(0.44767,0.49175)--(0.44731,0.48786)--(0.44689,0.48397)--(0.4464,0.48009)--(0.44587,0.4762)--(0.44529,0.47231)--(0.44467,0.46842)--%
      (0.44401,0.46453)--(0.44332,0.46064)--(0.44261,0.45675)--(0.44188,0.45286)--(0.44114,0.44897)--(0.44038,0.44508)--(0.43961,0.4412)--(0.43885,0.43731)--%
      (0.43808,0.43342)--(0.43731,0.42953)--(0.43654,0.42564)--(0.43578,0.42175)--(0.43503,0.41786)--(0.43428,0.41397)--(0.43353,0.41008)--(0.43279,0.40619)--%
      (0.43204,0.40231)--(0.4313,0.39842)--(0.43056,0.39453)--(0.4298,0.39064)--(0.42904,0.38675)--(0.42827,0.38286)--(0.42749,0.37897)--(0.42669,0.37508)--%
      (0.42586,0.37119)--(0.42502,0.3673)--(0.42415,0.36342)--(0.42325,0.35953)--(0.42233,0.35564)--(0.42137,0.35175)--(0.42038,0.34786)--(0.41937,0.34397)--%
      (0.41832,0.34008)--(0.41724,0.33619)--(0.41613,0.3323)--(0.41499,0.32841)--(0.41383,0.32453)--(0.41265,0.32064)--(0.41144,0.31675)--(0.41022,0.31286)--%
      (0.40899,0.30897)--(0.40775,0.30508)--(0.40651,0.30119)--(0.40526,0.2973)--(0.40403,0.29341)--(0.4028,0.28952)--(0.40158,0.28564)--(0.40039,0.28175)--%
      (0.39921,0.27786)--(0.39806,0.27397)--(0.39694,0.27008)--(0.39586,0.26619)--(0.39481,0.2623)--(0.3938,0.25841)--(0.39283,0.25452)--(0.3919,0.25063)--%
      (0.39102,0.24674)--(0.39018,0.24286)--(0.38938,0.23897)--(0.38864,0.23508)--(0.38793,0.23119)--(0.38728,0.2273)--(0.38667,0.22341)--(0.3861,0.21952)--%
      (0.38558,0.21563)--(0.38509,0.21174)--(0.38465,0.20785)--(0.38424,0.20397)--(0.38387,0.20008)--(0.38353,0.19619)--(0.38323,0.1923)--(0.38295,0.18841)--%
      (0.38271,0.18452)--(0.38095,0.18063)}%
    \planningViolin{planningFIT}{%
      (0.61905,0.0951)--(0.61905,0.0951)--(0.61905,0.09909)--(0.61905,0.10308)--(0.61905,0.10707)--(0.61905,0.11105)--(0.61905,0.11504)--(0.61905,0.11903)--%
      (0.61905,0.12302)--(0.61905,0.127)--(0.61905,0.13099)--(0.61905,0.13498)--(0.61905,0.13897)--(0.61905,0.14295)--(0.61905,0.14694)--(0.61905,0.15093)--%
      (0.61905,0.15492)--(0.61905,0.15891)--(0.61905,0.16289)--(0.61905,0.16688)--(0.61905,0.17087)--(0.61905,0.17486)--(0.61905,0.17884)--(0.61905,0.18283)--%
      (0.61905,0.18682)--(0.61905,0.19081)--(0.61905,0.19479)--(0.61905,0.19878)--(0.61905,0.20277)--(0.61905,0.20676)--(0.61905,0.21074)--(0.61905,0.21473)--%
      (0.61905,0.21872)--(0.61905,0.22271)--(0.61905,0.22669)--(0.61905,0.23068)--(0.61905,0.23467)--(0.61905,0.23866)--(0.61905,0.24264)--(0.61905,0.24663)--%
      (0.61905,0.25062)--(0.61905,0.25461)--(0.61905,0.25859)--(0.61905,0.26258)--(0.61905,0.26657)--(0.61905,0.27056)--(0.61905,0.27454)--(0.61905,0.27853)--%
      (0.61905,0.28252)--(0.61905,0.28651)--(0.61905,0.29049)--(0.61905,0.29448)--(0.61905,0.29847)--(0.61905,0.30246)--(0.61905,0.30644)--(0.61905,0.31043)--%
      (0.61905,0.31442)--(0.61905,0.31841)--(0.61905,0.32239)--(0.61905,0.32638)--(0.61905,0.33037)--(0.61905,0.33436)--(0.61905,0.33835)--(0.61905,0.34233)--%
      (0.61905,0.34632)--(0.61905,0.35031)--(0.61905,0.3543)--(0.61905,0.35828)--(0.61905,0.36227)--(0.61905,0.36626)--(0.61905,0.37025)--(0.61905,0.37423)--%
      (0.61905,0.37822)--(0.61905,0.38221)--(0.61905,0.3862)--(0.61905,0.39018)--(0.61905,0.39417)--(0.61905,0.39816)--(0.61905,0.40215)--(0.61905,0.40613)--%
      (0.61905,0.41012)--(0.61905,0.41411)--(0.61905,0.4181)--(0.61905,0.42208)--(0.61905,0.42607)--(0.61905,0.43006)--(0.61905,0.43405)--(0.61905,0.43803)--%
      (0.61905,0.44202)--(0.61905,0.44601)--(0.61905,0.45)--(0.61905,0.45398)--(0.61905,0.45797)--(0.61905,0.46196)--(0.61905,0.46595)--(0.61905,0.46993)--%
      (0.61905,0.47392)--(0.61905,0.47791)--(0.61905,0.4819)--(0.61905,0.48588)--(0.61905,0.48987)--(0.61905,0.49386)--(0.61905,0.49785)--(0.61905,0.50183)--%
      (0.61905,0.50582)--(0.61905,0.50981)--(0.61905,0.5138)--(0.61905,0.51779)--(0.61905,0.52177)--(0.61905,0.52576)--(0.61905,0.52975)--(0.61905,0.53374)--%
      (0.61905,0.53772)--(0.61905,0.54171)--(0.61905,0.5457)--(0.61905,0.54969)--(0.61905,0.55367)--(0.61905,0.55766)--(0.61905,0.56165)--(0.61905,0.56564)--%
      (0.61905,0.56962)--(0.61905,0.57361)--(0.61905,0.5776)--(0.61905,0.58159)--(0.61905,0.58557)--(0.61905,0.58956)--(0.61905,0.59355)--(0.61905,0.59754)--%
      (0.61905,0.60152)--(0.61905,0.60551)--(0.61905,0.6095)--(0.61905,0.61349)--(0.61905,0.61747)--(0.61905,0.62146)--(0.61905,0.62545)--(0.61905,0.62944)--%
      (0.61905,0.63342)--(0.61905,0.63741)--(0.61905,0.6414)--(0.61905,0.64539)--(0.61905,0.64937)--(0.61905,0.65336)--(0.61905,0.65735)--(0.61905,0.66134)--%
      (0.61905,0.66532)--(0.61905,0.66931)--(0.61905,0.6733)--(0.61905,0.67729)--(0.61905,0.68127)--(0.61905,0.68526)--(0.61905,0.68925)--(0.61905,0.69324)--%
      (0.61905,0.69723)--(0.61905,0.70121)--(0.61905,0.7052)--(0.61905,0.70919)--(0.61905,0.71318)--(0.61905,0.71716)--(0.61905,0.72115)--(0.61905,0.72514)--%
      (0.61905,0.72913)--(0.61905,0.73311)--(0.61905,0.7371)--(0.61905,0.74109)--(0.61905,0.74508)--(0.61905,0.74906)--(0.61905,0.75305)--(0.61905,0.75704)--%
      (0.61905,0.76103)--(0.61905,0.76501)--(0.61905,0.769)--(0.61905,0.77299)--(0.61905,0.77698)--(0.61905,0.78096)--(0.61905,0.78495)--(0.61905,0.78894)--%
      (0.61905,0.79293)--(0.61905,0.79691)--(0.61905,0.8009)--(0.61905,0.80489)--(0.61905,0.80888)--(0.61905,0.81286)--(0.61905,0.81685)--(0.61905,0.82084)--%
      (0.61905,0.82483)--(0.61905,0.82881)--(0.61905,0.8328)--(0.61905,0.83679)--(0.61905,0.84078)--(0.61905,0.84476)--(0.61905,0.84875)--(0.61905,0.85274)--%
      (0.61905,0.85673)--(0.61905,0.86071)--(0.61905,0.8647)--(0.61905,0.86869)--(0.61905,0.87268)--(0.61905,0.87666)--(0.61905,0.88065)--(0.61905,0.88464)--%
      (0.61905,0.88863)--(0.61905,0.88863)--(0.61905,0.88863)--(0.62099,0.88464)--(0.62126,0.88065)--(0.62157,0.87666)--(0.62191,0.87268)--(0.62228,0.86869)--%
      (0.62269,0.8647)--(0.62313,0.86071)--(0.62362,0.85673)--(0.62414,0.85274)--(0.6247,0.84875)--(0.6253,0.84476)--(0.62593,0.84078)--(0.62661,0.83679)--%
      (0.62733,0.8328)--(0.62808,0.82881)--(0.62887,0.82483)--(0.62969,0.82084)--(0.63054,0.81685)--(0.63141,0.81286)--(0.63231,0.80888)--(0.63323,0.80489)--%
      (0.63417,0.8009)--(0.63511,0.79691)--(0.63606,0.79293)--(0.63701,0.78894)--(0.63796,0.78495)--(0.6389,0.78096)--(0.63982,0.77698)--(0.64073,0.77299)--%
      (0.64161,0.769)--(0.64246,0.76501)--(0.64329,0.76103)--(0.64408,0.75704)--(0.64483,0.75305)--(0.64554,0.74906)--(0.64621,0.74508)--(0.64684,0.74109)--%
      (0.64743,0.7371)--(0.64797,0.73311)--(0.64847,0.72913)--(0.64894,0.72514)--(0.64936,0.72115)--(0.64975,0.71716)--(0.65011,0.71318)--(0.65044,0.70919)--%
      (0.65075,0.7052)--(0.65104,0.70121)--(0.65131,0.69723)--(0.65158,0.69324)--(0.65184,0.68925)--(0.6521,0.68526)--(0.65237,0.68127)--(0.65265,0.67729)--%
      (0.65294,0.6733)--(0.65325,0.66931)--(0.65358,0.66532)--(0.65394,0.66134)--(0.65433,0.65735)--(0.65475,0.65336)--(0.6552,0.64937)--(0.65569,0.64539)--%
      (0.65621,0.6414)--(0.65677,0.63741)--(0.65736,0.63342)--(0.65799,0.62944)--(0.65866,0.62545)--(0.65935,0.62146)--(0.66008,0.61747)--(0.66084,0.61349)--%
      (0.66163,0.6095)--(0.66244,0.60551)--(0.66328,0.60152)--(0.66414,0.59754)--(0.66501,0.59355)--(0.66591,0.58956)--(0.66682,0.58557)--(0.66774,0.58159)--%
      (0.66868,0.5776)--(0.66962,0.57361)--(0.67057,0.56962)--(0.67152,0.56564)--(0.67247,0.56165)--(0.67343,0.55766)--(0.67438,0.55367)--(0.67533,0.54969)--%
      (0.67626,0.5457)--(0.67719,0.54171)--(0.6781,0.53772)--(0.67898,0.53374)--(0.67985,0.52975)--(0.68069,0.52576)--(0.68149,0.52177)--(0.68225,0.51779)--%
      (0.68297,0.5138)--(0.68364,0.50981)--(0.68426,0.50582)--(0.68481,0.50183)--(0.68529,0.49785)--(0.6857,0.49386)--(0.68604,0.48987)--(0.68628,0.48588)--%
      (0.68644,0.4819)--(0.68651,0.47791)--(0.68648,0.47392)--(0.68635,0.46993)--(0.68612,0.46595)--(0.6858,0.46196)--(0.68537,0.45797)--(0.68485,0.45398)--%
      (0.68422,0.45)--(0.68351,0.44601)--(0.6827,0.44202)--(0.68182,0.43803)--(0.68085,0.43405)--(0.67981,0.43006)--(0.67871,0.42607)--(0.67755,0.42208)--%
      (0.67634,0.4181)--(0.67508,0.41411)--(0.67379,0.41012)--(0.67248,0.40613)--(0.67114,0.40215)--(0.6698,0.39816)--(0.66845,0.39417)--(0.66709,0.39018)--%
      (0.66575,0.3862)--(0.66442,0.38221)--(0.6631,0.37822)--(0.66181,0.37423)--(0.66053,0.37025)--(0.65929,0.36626)--(0.65806,0.36227)--(0.65687,0.35828)--%
      (0.65571,0.3543)--(0.65457,0.35031)--(0.65346,0.34632)--(0.65238,0.34233)--(0.65132,0.33835)--(0.65029,0.33436)--(0.64929,0.33037)--(0.6483,0.32638)--%
      (0.64734,0.32239)--(0.64639,0.31841)--(0.64546,0.31442)--(0.64455,0.31043)--(0.64365,0.30644)--(0.64276,0.30246)--(0.64189,0.29847)--(0.64104,0.29448)--%
      (0.64019,0.29049)--(0.63936,0.28651)--(0.63854,0.28252)--(0.63774,0.27853)--(0.63695,0.27454)--(0.63617,0.27056)--(0.63541,0.26657)--(0.63466,0.26258)--%
      (0.63393,0.25859)--(0.63322,0.25461)--(0.63253,0.25062)--(0.63185,0.24663)--(0.6312,0.24264)--(0.63056,0.23866)--(0.62994,0.23467)--(0.62934,0.23068)--%
      (0.62877,0.22669)--(0.62821,0.22271)--(0.62767,0.21872)--(0.62716,0.21473)--(0.62666,0.21074)--(0.62619,0.20676)--(0.62573,0.20277)--(0.62529,0.19878)--%
      (0.62488,0.19479)--(0.62448,0.19081)--(0.6241,0.18682)--(0.62374,0.18283)--(0.62339,0.17884)--(0.62307,0.17486)--(0.62276,0.17087)--(0.62247,0.16688)--%
      (0.62219,0.16289)--(0.62193,0.15891)--(0.62169,0.15492)--(0.62146,0.15093)--(0.62124,0.14694)--(0.62104,0.14295)--(0.62085,0.13897)--(0.62068,0.13498)--%
      (0.62052,0.13099)--(0.62037,0.127)--(0.62023,0.12302)--(0.62011,0.11903)--(0.61999,0.11504)--(0.61988,0.11105)--(0.61979,0.10707)--(0.6197,0.10308)--%
      (0.61962,0.09909)--(0.61905,0.0951)}%
    \planningViolin{planningABCITC}{%
      (0.85714,0.04545)--(0.85714,0.04545)--(0.85714,0.04717)--(0.85714,0.04888)--(0.85714,0.0506)--(0.85714,0.05231)--(0.85714,0.05403)--(0.85714,0.05574)--%
      (0.85714,0.05746)--(0.85714,0.05917)--(0.85714,0.06088)--(0.85714,0.0626)--(0.85714,0.06431)--(0.85714,0.06603)--(0.85714,0.06774)--(0.85714,0.06946)--%
      (0.85714,0.07117)--(0.85714,0.07289)--(0.85714,0.0746)--(0.85714,0.07632)--(0.85714,0.07803)--(0.85714,0.07974)--(0.85714,0.08146)--(0.85714,0.08317)--%
      (0.85714,0.08489)--(0.85714,0.0866)--(0.85714,0.08832)--(0.85714,0.09003)--(0.85714,0.09175)--(0.85714,0.09346)--(0.85714,0.09517)--(0.85714,0.09689)--%
      (0.85714,0.0986)--(0.85714,0.10032)--(0.85714,0.10203)--(0.85714,0.10375)--(0.85714,0.10546)--(0.85714,0.10718)--(0.85714,0.10889)--(0.85714,0.11061)--%
      (0.85714,0.11232)--(0.85714,0.11403)--(0.85714,0.11575)--(0.85714,0.11746)--(0.85714,0.11918)--(0.85714,0.12089)--(0.85714,0.12261)--(0.85714,0.12432)--%
      (0.85714,0.12604)--(0.85714,0.12775)--(0.85714,0.12946)--(0.85714,0.13118)--(0.85714,0.13289)--(0.85714,0.13461)--(0.85714,0.13632)--(0.85714,0.13804)--%
      (0.85714,0.13975)--(0.85714,0.14147)--(0.85714,0.14318)--(0.85714,0.1449)--(0.85714,0.14661)--(0.85714,0.14832)--(0.85714,0.15004)--(0.85714,0.15175)--%
      (0.85714,0.15347)--(0.85714,0.15518)--(0.85714,0.1569)--(0.85714,0.15861)--(0.85714,0.16033)--(0.85714,0.16204)--(0.85714,0.16375)--(0.85714,0.16547)--%
      (0.85714,0.16718)--(0.85714,0.1689)--(0.85714,0.17061)--(0.85714,0.17233)--(0.85714,0.17404)--(0.85714,0.17576)--(0.85714,0.17747)--(0.85714,0.17919)--%
      (0.85714,0.1809)--(0.85714,0.18261)--(0.85714,0.18433)--(0.85714,0.18604)--(0.85714,0.18776)--(0.85714,0.18947)--(0.85714,0.19119)--(0.85714,0.1929)--%
      (0.85714,0.19462)--(0.85714,0.19633)--(0.85714,0.19804)--(0.85714,0.19976)--(0.85714,0.20147)--(0.85714,0.20319)--(0.85714,0.2049)--(0.85714,0.20662)--%
      (0.85714,0.20833)--(0.85714,0.21005)--(0.85714,0.21176)--(0.85714,0.21347)--(0.85714,0.21519)--(0.85714,0.2169)--(0.85714,0.21862)--(0.85714,0.22033)--%
      (0.85714,0.22205)--(0.85714,0.22376)--(0.85714,0.22548)--(0.85714,0.22719)--(0.85714,0.22891)--(0.85714,0.23062)--(0.85714,0.23233)--(0.85714,0.23405)--%
      (0.85714,0.23576)--(0.85714,0.23748)--(0.85714,0.23919)--(0.85714,0.24091)--(0.85714,0.24262)--(0.85714,0.24434)--(0.85714,0.24605)--(0.85714,0.24776)--%
      (0.85714,0.24948)--(0.85714,0.25119)--(0.85714,0.25291)--(0.85714,0.25462)--(0.85714,0.25634)--(0.85714,0.25805)--(0.85714,0.25977)--(0.85714,0.26148)--%
      (0.85714,0.2632)--(0.85714,0.26491)--(0.85714,0.26662)--(0.85714,0.26834)--(0.85714,0.27005)--(0.85714,0.27177)--(0.85714,0.27348)--(0.85714,0.2752)--%
      (0.85714,0.27691)--(0.85714,0.27863)--(0.85714,0.28034)--(0.85714,0.28205)--(0.85714,0.28377)--(0.85714,0.28548)--(0.85714,0.2872)--(0.85714,0.28891)--%
      (0.85714,0.29063)--(0.85714,0.29234)--(0.85714,0.29406)--(0.85714,0.29577)--(0.85714,0.29749)--(0.85714,0.2992)--(0.85714,0.30091)--(0.85714,0.30263)--%
      (0.85714,0.30434)--(0.85714,0.30606)--(0.85714,0.30777)--(0.85714,0.30949)--(0.85714,0.3112)--(0.85714,0.31292)--(0.85714,0.31463)--(0.85714,0.31634)--%
      (0.85714,0.31806)--(0.85714,0.31977)--(0.85714,0.32149)--(0.85714,0.3232)--(0.85714,0.32492)--(0.85714,0.32663)--(0.85714,0.32835)--(0.85714,0.33006)--%
      (0.85714,0.33177)--(0.85714,0.33349)--(0.85714,0.3352)--(0.85714,0.33692)--(0.85714,0.33863)--(0.85714,0.34035)--(0.85714,0.34206)--(0.85714,0.34378)--%
      (0.85714,0.34549)--(0.85714,0.34721)--(0.85714,0.34892)--(0.85714,0.35063)--(0.85714,0.35235)--(0.85714,0.35406)--(0.85714,0.35578)--(0.85714,0.35749)--%
      (0.85714,0.35921)--(0.85714,0.36092)--(0.85714,0.36264)--(0.85714,0.36435)--(0.85714,0.36606)--(0.85714,0.36778)--(0.85714,0.36949)--(0.85714,0.37121)--%
      (0.85714,0.37292)--(0.85714,0.37464)--(0.85714,0.37635)--(0.85714,0.37807)--(0.85714,0.37978)--(0.85714,0.3815)--(0.85714,0.38321)--(0.85714,0.38492)--%
      (0.85714,0.38664)--(0.85714,0.38664)--(0.85714,0.38664)--(0.85762,0.38492)--(0.8577,0.38321)--(0.85778,0.3815)--(0.85787,0.37978)--(0.85797,0.37807)--%
      (0.85808,0.37635)--(0.8582,0.37464)--(0.85833,0.37292)--(0.85847,0.37121)--(0.85862,0.36949)--(0.85878,0.36778)--(0.85895,0.36606)--(0.85914,0.36435)--%
      (0.85933,0.36264)--(0.85953,0.36092)--(0.85975,0.35921)--(0.85997,0.35749)--(0.8602,0.35578)--(0.86043,0.35406)--(0.86068,0.35235)--(0.86093,0.35063)--%
      (0.86118,0.34892)--(0.86144,0.34721)--(0.86169,0.34549)--(0.86195,0.34378)--(0.86221,0.34206)--(0.86247,0.34035)--(0.86272,0.33863)--(0.86297,0.33692)--%
      (0.86321,0.3352)--(0.86345,0.33349)--(0.86368,0.33177)--(0.8639,0.33006)--(0.86411,0.32835)--(0.86431,0.32663)--(0.8645,0.32492)--(0.86469,0.3232)--%
      (0.86487,0.32149)--(0.86504,0.31977)--(0.8652,0.31806)--(0.86536,0.31634)--(0.86553,0.31463)--(0.86569,0.31292)--(0.86586,0.3112)--(0.86605,0.30949)--%
      (0.86625,0.30777)--(0.86647,0.30606)--(0.86672,0.30434)--(0.867,0.30263)--(0.86732,0.30091)--(0.86769,0.2992)--(0.86812,0.29749)--(0.8686,0.29577)--%
      (0.86915,0.29406)--(0.86978,0.29234)--(0.87048,0.29063)--(0.87127,0.28891)--(0.87215,0.2872)--(0.87313,0.28548)--(0.8742,0.28377)--(0.87537,0.28205)--%
      (0.87665,0.28034)--(0.87802,0.27863)--(0.8795,0.27691)--(0.88107,0.2752)--(0.88273,0.27348)--(0.88447,0.27177)--(0.88629,0.27005)--(0.88819,0.26834)--%
      (0.89014,0.26662)--(0.89214,0.26491)--(0.89418,0.2632)--(0.89625,0.26148)--(0.89832,0.25977)--(0.9004,0.25805)--(0.90246,0.25634)--(0.90449,0.25462)--%
      (0.90647,0.25291)--(0.9084,0.25119)--(0.91027,0.24948)--(0.91205,0.24776)--(0.91374,0.24605)--(0.91533,0.24434)--(0.91681,0.24262)--(0.91817,0.24091)--%
      (0.9194,0.23919)--(0.92051,0.23748)--(0.92149,0.23576)--(0.92234,0.23405)--(0.92305,0.23233)--(0.92362,0.23062)--(0.92406,0.22891)--(0.92437,0.22719)--%
      (0.92455,0.22548)--(0.9246,0.22376)--(0.92454,0.22205)--(0.92436,0.22033)--(0.92406,0.21862)--(0.92367,0.2169)--(0.92317,0.21519)--(0.92258,0.21347)--%
      (0.9219,0.21176)--(0.92114,0.21005)--(0.92031,0.20833)--(0.9194,0.20662)--(0.91843,0.2049)--(0.91741,0.20319)--(0.91633,0.20147)--(0.91521,0.19976)--%
      (0.91405,0.19804)--(0.91285,0.19633)--(0.91164,0.19462)--(0.9104,0.1929)--(0.90915,0.19119)--(0.90789,0.18947)--(0.90664,0.18776)--(0.90538,0.18604)--%
      (0.90414,0.18433)--(0.90291,0.18261)--(0.9017,0.1809)--(0.90052,0.17919)--(0.89937,0.17747)--(0.89825,0.17576)--(0.89716,0.17404)--(0.89612,0.17233)--%
      (0.89511,0.17061)--(0.89414,0.1689)--(0.89322,0.16718)--(0.89235,0.16547)--(0.89151,0.16375)--(0.89072,0.16204)--(0.88997,0.16033)--(0.88927,0.15861)--%
      (0.8886,0.1569)--(0.88797,0.15518)--(0.88738,0.15347)--(0.88683,0.15175)--(0.8863,0.15004)--(0.88581,0.14832)--(0.88534,0.14661)--(0.8849,0.1449)--%
      (0.88448,0.14318)--(0.88407,0.14147)--(0.88368,0.13975)--(0.8833,0.13804)--(0.88293,0.13632)--(0.88257,0.13461)--(0.88221,0.13289)--(0.88184,0.13118)--%
      (0.88148,0.12946)--(0.8811,0.12775)--(0.88072,0.12604)--(0.88033,0.12432)--(0.87992,0.12261)--(0.87949,0.12089)--(0.87905,0.11918)--(0.87859,0.11746)--%
      (0.87811,0.11575)--(0.8776,0.11403)--(0.87708,0.11232)--(0.87653,0.11061)--(0.87596,0.10889)--(0.87536,0.10718)--(0.87475,0.10546)--(0.87412,0.10375)--%
      (0.87347,0.10203)--(0.87281,0.10032)--(0.87213,0.0986)--(0.87145,0.09689)--(0.87075,0.09517)--(0.87006,0.09346)--(0.86936,0.09175)--(0.86866,0.09003)--%
      (0.86797,0.08832)--(0.86728,0.0866)--(0.86661,0.08489)--(0.86595,0.08317)--(0.86531,0.08146)--(0.86469,0.07974)--(0.86409,0.07803)--(0.86351,0.07632)--%
      (0.86296,0.0746)--(0.86244,0.07289)--(0.86195,0.07117)--(0.86148,0.06946)--(0.86105,0.06774)--(0.86064,0.06603)--(0.86027,0.06431)--(0.85992,0.0626)--%
      (0.8596,0.06088)--(0.85931,0.05917)--(0.85905,0.05746)--(0.85881,0.05574)--(0.85859,0.05403)--(0.8584,0.05231)--(0.85823,0.0506)--(0.85808,0.04888)--%
      (0.85794,0.04717)--(0.85714,0.04545)}%
    \planningPoints{planningAIT}{%
      (0.09297,0.46475),(0.11075,0.47446),(0.12183,0.48835),(0.12301,0.49824),(0.08444,0.48293),(0.07962,0.51811),(0.09444,0.62558),(0.08849,0.59184),%
      (0.09749,0.4909),(0.07854,0.51668),(0.08431,0.54886),(0.12368,0.45271),(0.0823,0.59376),(0.12218,0.44495),(0.08848,0.59278),(0.11531,0.533),%
      (0.08202,0.42426),(0.0976,0.46469),(0.1093,0.47907),(0.10335,0.67869),(0.12244,0.51186),(0.11779,0.32141),(0.09134,0.50092),(0.09248,0.51921),%
      (0.09402,0.42579),(0.10523,0.36224),(0.07553,0.35033),(0.07632,0.70549),(0.09062,0.43898),(0.09232,0.57407),(0.09048,0.56246),(0.10498,0.64582),%
      (0.11727,0.56986),(0.08888,0.32353),(0.09838,0.42628),(0.10879,0.71368),(0.10029,0.47451),(0.08075,0.35336),(0.07859,0.37939),(0.10649,0.57129),%
      (0.09614,0.46237)}%
    \planningPoints{planningEIT}{%
      (0.34632,0.5393),(0.33313,0.52747),(0.34555,0.44607),(0.34295,0.36246),(0.3188,0.82187),(0.35091,0.52994),(0.33173,0.5),(0.35784,0.33083),%
      (0.32159,0.53163),(0.3238,0.48667),(0.35032,0.80455),(0.31947,0.33457),(0.35907,0.58378),(0.34563,0.486),(0.35463,0.79236),(0.3401,0.49723),%
      (0.32335,0.34969),(0.35074,0.65736),(0.35939,0.46912),(0.34232,0.7456),(0.35229,0.45427),(0.35751,0.39034),(0.33381,0.55094),(0.34744,0.59676),%
      (0.32937,0.43426),(0.35225,0.39616),(0.31629,0.63179),(0.34423,0.75319),(0.3568,0.52057),(0.33145,0.3133),(0.31702,0.59801),(0.34058,0.55831),%
      (0.31569,0.35142),(0.3377,0.37305),(0.34132,0.6519),(0.33188,0.51152),(0.31373,0.54544),(0.31596,0.44275)}%
    \planningPoints{planningFIT}{%
      (0.57773,0.56569),(0.56332,0.47137),(0.57592,0.55669),(0.57437,0.48794),(0.56196,0.22226),(0.57993,0.48752),(0.56444,0.55182),(0.56557,0.74696),%
      (0.55488,0.76147),(0.59444,0.62628),(0.56471,0.68568),(0.5551,0.40758),(0.55314,0.59204),(0.59929,0.58698),(0.55819,0.3401),(0.5525,0.75024),%
      (0.55366,0.42515),(0.5928,0.45829),(0.55291,0.41886),(0.55692,0.4872),(0.56019,0.75083),(0.57676,0.36512),(0.58875,0.46511),(0.56118,0.41526),%
      (0.55529,0.55185),(0.58712,0.61995),(0.57391,0.73955),(0.57857,0.58647),(0.55493,0.41626),(0.59804,0.46959),(0.56456,0.70422),(0.57026,0.44738),%
      (0.59863,0.29386),(0.56518,0.49315),(0.59923,0.47309),(0.56331,0.56318),(0.57518,0.4823),(0.55502,0.30242),(0.5968,0.45862),(0.55927,0.53259),%
      (0.59677,0.69313),(0.58333,0.32953),(0.57917,0.46003),(0.55323,0.34122),(0.57278,0.66211)}%
    \planningPoints{planningABCITC}{%
      (0.82556,0.20578),(0.8264,0.13084),(0.7951,0.20928),(0.82716,0.24869),(0.83207,0.25908),(0.82414,0.24269),(0.80972,0.13211),(0.81127,0.20526),%
      (0.79889,0.23852),(0.81096,0.16269),(0.82413,0.19005),(0.81811,0.24015),(0.79849,0.30925),(0.80776,0.33811),(0.79166,0.1962),(0.82021,0.13961),%
      (0.81134,0.25193),(0.80934,0.20232),(0.79703,0.18776),(0.83105,0.19687),(0.81841,0.20878),(0.79404,0.25085),(0.83601,0.22554),(0.79827,0.22769),%
      (0.81799,0.16198),(0.79792,0.17242),(0.83761,0.30949),(0.82042,0.23165),(0.83429,0.09398),(0.8065,0.16736),(0.82484,0.2373),(0.80408,0.23993),%
      (0.7924,0.13195),(0.83196,0.10968),(0.79623,0.1724),(0.83522,0.20013),(0.81966,0.10841),(0.81729,0.2265),(0.81443,0.20066),(0.79082,0.25221),%
      (0.80054,0.2368),(0.82314,0.10774),(0.82503,0.21693),(0.79631,0.20141),(0.79543,0.23068),(0.81337,0.23864),(0.82143,0.15279),(0.78993,0.21802),%
      (0.8228,0.23338),(0.82925,0.26658)}%
    \planningWhisker{planningAIT}{(0.14286,0.44495)--(0.14286,0.32141)}%
    \planningWhisker{planningAIT}{(0.14286,0.56986)--(0.14286,0.71368)}%
    \planningWhisker{planningAIT}{(0.13095,0.32141)--(0.15476,0.32141)}%
    \planningWhisker{planningAIT}{(0.13095,0.71368)--(0.15476,0.71368)}%
    \planningBox{planningAIT}{(0.11905,0.44495)--(0.16667,0.44495)--(0.16667,0.46027)--(0.15476,0.4909)--(0.16667,0.52153)--(0.16667,0.56986)--(0.11905,0.56986)--(0.11905,0.52153)--(0.13095,0.4909)--(0.11905,0.46027)--(0.11905,0.44495)}%
    \planningMedian{(0.13095,0.4909)--(0.15476,0.4909)}%
    \planningWhisker{planningEIT}{(0.38095,0.43639)--(0.38095,0.3133)}%
    \planningWhisker{planningEIT}{(0.38095,0.59351)--(0.38095,0.82187)}%
    \planningWhisker{planningEIT}{(0.36905,0.3133)--(0.39286,0.3133)}%
    \planningWhisker{planningEIT}{(0.36905,0.82187)--(0.39286,0.82187)}%
    \planningBox{planningEIT}{(0.35714,0.43639)--(0.40476,0.43639)--(0.40476,0.47603)--(0.39286,0.51605)--(0.40476,0.55607)--(0.40476,0.59351)--(0.35714,0.59351)--(0.35714,0.55607)--(0.36905,0.51605)--(0.35714,0.47603)--(0.35714,0.43639)}%
    \planningMedian{(0.36905,0.51605)--(0.39286,0.51605)}%
    \planningWhisker{planningFIT}{(0.61905,0.42515)--(0.61905,0.22226)}%
    \planningWhisker{planningFIT}{(0.61905,0.59204)--(0.61905,0.76147)}%
    \planningWhisker{planningFIT}{(0.60714,0.22226)--(0.63095,0.22226)}%
    \planningWhisker{planningFIT}{(0.60714,0.76147)--(0.63095,0.76147)}%
    \planningBox{planningFIT}{(0.59524,0.42515)--(0.64286,0.42515)--(0.64286,0.44846)--(0.63095,0.48752)--(0.64286,0.52658)--(0.64286,0.59204)--(0.59524,0.59204)--(0.59524,0.52658)--(0.60714,0.48752)--(0.59524,0.44846)--(0.59524,0.42515)}%
    \planningMedian{(0.60714,0.48752)--(0.63095,0.48752)}%
    \planningWhisker{planningABCITC}{(0.85714,0.1724)--(0.85714,0.09398)}%
    \planningWhisker{planningABCITC}{(0.85714,0.23861)--(0.85714,0.30949)}%
    \planningWhisker{planningABCITC}{(0.84524,0.09398)--(0.86905,0.09398)}%
    \planningWhisker{planningABCITC}{(0.84524,0.30949)--(0.86905,0.30949)}%
    \planningBox{planningABCITC}{(0.83333,0.1724)--(0.88095,0.1724)--(0.88095,0.19433)--(0.86905,0.20903)--(0.88095,0.22373)--(0.88095,0.23861)--(0.83333,0.23861)--(0.83333,0.22373)--(0.84524,0.20903)--(0.83333,0.19433)--(0.83333,0.1724)}%
    \planningMedian{(0.84524,0.20903)--(0.86905,0.20903)}%
    \planningMean{(0.08097,0.50140)--(0.10497,0.50140)}%
    \planningMean{(0.33432,0.52291)--(0.35832,0.52291)}%
    \planningMean{(0.56573,0.51660)--(0.58973,0.51660)}%
    \planningMean{(0.81356,0.20638)--(0.83756,0.20638)}%
  }}
\newcommand{\planningSuccessGOne}{%
  \planningPanel{\planningSuccessWidth}{\planningSuccessTitle}{0/0,.25/25,.5/50,.75/75,1/100}{%
    \planningBar{planningAIT}{0.142857}{0.82}%
    \planningBar{planningEIT}{0.380952}{0.76}%
    \planningBar{planningFIT}{0.619048}{0.9}%
    \planningBar{planningABCITC}{0.857143}{1}%
  }}

% r1pro
\newcommand{\planningCostROne}{%
  \planningPanel{\planningCostWidth}{\planningCostTitle}{0.12499/20,0.31695/40,0.50891/60,0.70086/80,0.89282/100}{%
    \planningViolin{planningAIT}{%
      (0.14286,0.16827)--(0.14286,0.16827)--(0.14286,0.17103)--(0.14286,0.17379)--(0.14286,0.17655)--(0.14286,0.1793)--(0.14286,0.18206)--(0.14286,0.18482)--%
      (0.14286,0.18758)--(0.14286,0.19034)--(0.14286,0.1931)--(0.14286,0.19586)--(0.14286,0.19862)--(0.14286,0.20138)--(0.14286,0.20414)--(0.14286,0.2069)--%
      (0.14286,0.20966)--(0.14286,0.21242)--(0.14286,0.21517)--(0.14286,0.21793)--(0.14286,0.22069)--(0.14286,0.22345)--(0.14286,0.22621)--(0.14286,0.22897)--%
      (0.14286,0.23173)--(0.14286,0.23449)--(0.14286,0.23725)--(0.14286,0.24001)--(0.14286,0.24277)--(0.14286,0.24553)--(0.14286,0.24829)--(0.14286,0.25104)--%
      (0.14286,0.2538)--(0.14286,0.25656)--(0.14286,0.25932)--(0.14286,0.26208)--(0.14286,0.26484)--(0.14286,0.2676)--(0.14286,0.27036)--(0.14286,0.27312)--%
      (0.14286,0.27588)--(0.14286,0.27864)--(0.14286,0.2814)--(0.14286,0.28416)--(0.14286,0.28691)--(0.14286,0.28967)--(0.14286,0.29243)--(0.14286,0.29519)--%
      (0.14286,0.29795)--(0.14286,0.30071)--(0.14286,0.30347)--(0.14286,0.30623)--(0.14286,0.30899)--(0.14286,0.31175)--(0.14286,0.31451)--(0.14286,0.31727)--%
      (0.14286,0.32003)--(0.14286,0.32278)--(0.14286,0.32554)--(0.14286,0.3283)--(0.14286,0.33106)--(0.14286,0.33382)--(0.14286,0.33658)--(0.14286,0.33934)--%
      (0.14286,0.3421)--(0.14286,0.34486)--(0.14286,0.34762)--(0.14286,0.35038)--(0.14286,0.35314)--(0.14286,0.3559)--(0.14286,0.35866)--(0.14286,0.36141)--%
      (0.14286,0.36417)--(0.14286,0.36693)--(0.14286,0.36969)--(0.14286,0.37245)--(0.14286,0.37521)--(0.14286,0.37797)--(0.14286,0.38073)--(0.14286,0.38349)--%
      (0.14286,0.38625)--(0.14286,0.38901)--(0.14286,0.39177)--(0.14286,0.39453)--(0.14286,0.39728)--(0.14286,0.40004)--(0.14286,0.4028)--(0.14286,0.40556)--%
      (0.14286,0.40832)--(0.14286,0.41108)--(0.14286,0.41384)--(0.14286,0.4166)--(0.14286,0.41936)--(0.14286,0.42212)--(0.14286,0.42488)--(0.14286,0.42764)--%
      (0.14286,0.4304)--(0.14286,0.43315)--(0.14286,0.43591)--(0.14286,0.43867)--(0.14286,0.44143)--(0.14286,0.44419)--(0.14286,0.44695)--(0.14286,0.44971)--%
      (0.14286,0.45247)--(0.14286,0.45523)--(0.14286,0.45799)--(0.14286,0.46075)--(0.14286,0.46351)--(0.14286,0.46627)--(0.14286,0.46902)--(0.14286,0.47178)--%
      (0.14286,0.47454)--(0.14286,0.4773)--(0.14286,0.48006)--(0.14286,0.48282)--(0.14286,0.48558)--(0.14286,0.48834)--(0.14286,0.4911)--(0.14286,0.49386)--%
      (0.14286,0.49662)--(0.14286,0.49938)--(0.14286,0.50214)--(0.14286,0.50489)--(0.14286,0.50765)--(0.14286,0.51041)--(0.14286,0.51317)--(0.14286,0.51593)--%
      (0.14286,0.51869)--(0.14286,0.52145)--(0.14286,0.52421)--(0.14286,0.52697)--(0.14286,0.52973)--(0.14286,0.53249)--(0.14286,0.53525)--(0.14286,0.53801)--%
      (0.14286,0.54077)--(0.14286,0.54352)--(0.14286,0.54628)--(0.14286,0.54904)--(0.14286,0.5518)--(0.14286,0.55456)--(0.14286,0.55732)--(0.14286,0.56008)--%
      (0.14286,0.56284)--(0.14286,0.5656)--(0.14286,0.56836)--(0.14286,0.57112)--(0.14286,0.57388)--(0.14286,0.57664)--(0.14286,0.57939)--(0.14286,0.58215)--%
      (0.14286,0.58491)--(0.14286,0.58767)--(0.14286,0.59043)--(0.14286,0.59319)--(0.14286,0.59595)--(0.14286,0.59871)--(0.14286,0.60147)--(0.14286,0.60423)--%
      (0.14286,0.60699)--(0.14286,0.60975)--(0.14286,0.61251)--(0.14286,0.61526)--(0.14286,0.61802)--(0.14286,0.62078)--(0.14286,0.62354)--(0.14286,0.6263)--%
      (0.14286,0.62906)--(0.14286,0.63182)--(0.14286,0.63458)--(0.14286,0.63734)--(0.14286,0.6401)--(0.14286,0.64286)--(0.14286,0.64562)--(0.14286,0.64838)--%
      (0.14286,0.65113)--(0.14286,0.65389)--(0.14286,0.65665)--(0.14286,0.65941)--(0.14286,0.66217)--(0.14286,0.66493)--(0.14286,0.66769)--(0.14286,0.67045)--%
      (0.14286,0.67321)--(0.14286,0.67597)--(0.14286,0.67873)--(0.14286,0.68149)--(0.14286,0.68425)--(0.14286,0.687)--(0.14286,0.68976)--(0.14286,0.69252)--%
      (0.14286,0.69528)--(0.14286,0.69804)--(0.14286,0.7008)--(0.14286,0.70356)--(0.14286,0.70632)--(0.14286,0.70908)--(0.14286,0.71184)--(0.14286,0.7146)--%
      (0.14286,0.71736)--(0.14286,0.71736)--(0.14286,0.71736)--(0.14604,0.7146)--(0.14634,0.71184)--(0.14666,0.70908)--(0.147,0.70632)--(0.14738,0.70356)--%
      (0.14777,0.7008)--(0.1482,0.69804)--(0.14865,0.69528)--(0.14913,0.69252)--(0.14964,0.68976)--(0.15018,0.687)--(0.15076,0.68425)--(0.15137,0.68149)--%
      (0.15201,0.67873)--(0.15269,0.67597)--(0.1534,0.67321)--(0.15414,0.67045)--(0.15493,0.66769)--(0.15575,0.66493)--(0.15661,0.66217)--(0.1575,0.65941)--%
      (0.15843,0.65665)--(0.1594,0.65389)--(0.1604,0.65113)--(0.16144,0.64838)--(0.16251,0.64562)--(0.16361,0.64286)--(0.16475,0.6401)--(0.16592,0.63734)--%
      (0.16712,0.63458)--(0.16835,0.63182)--(0.1696,0.62906)--(0.17088,0.6263)--(0.17218,0.62354)--(0.17351,0.62078)--(0.17485,0.61802)--(0.1762,0.61526)--%
      (0.17757,0.61251)--(0.17894,0.60975)--(0.18032,0.60699)--(0.18171,0.60423)--(0.18309,0.60147)--(0.18448,0.59871)--(0.18585,0.59595)--(0.18722,0.59319)--%
      (0.18857,0.59043)--(0.18991,0.58767)--(0.19123,0.58491)--(0.19252,0.58215)--(0.19379,0.57939)--(0.19503,0.57664)--(0.19624,0.57388)--(0.19741,0.57112)--%
      (0.19854,0.56836)--(0.19963,0.5656)--(0.20068,0.56284)--(0.20168,0.56008)--(0.20263,0.55732)--(0.20353,0.55456)--(0.20438,0.5518)--(0.20518,0.54904)--%
      (0.20592,0.54628)--(0.20661,0.54352)--(0.20723,0.54077)--(0.2078,0.53801)--(0.20831,0.53525)--(0.20877,0.53249)--(0.20916,0.52973)--(0.20949,0.52697)--%
      (0.20977,0.52421)--(0.20999,0.52145)--(0.21015,0.51869)--(0.21026,0.51593)--(0.21032,0.51317)--(0.21032,0.51041)--(0.21027,0.50765)--(0.21017,0.50489)--%
      (0.21002,0.50214)--(0.20983,0.49938)--(0.2096,0.49662)--(0.20933,0.49386)--(0.20901,0.4911)--(0.20867,0.48834)--(0.20829,0.48558)--(0.20787,0.48282)--%
      (0.20744,0.48006)--(0.20697,0.4773)--(0.20649,0.47454)--(0.20598,0.47178)--(0.20546,0.46902)--(0.20492,0.46627)--(0.20438,0.46351)--(0.20382,0.46075)--%
      (0.20326,0.45799)--(0.20269,0.45523)--(0.20213,0.45247)--(0.20156,0.44971)--(0.201,0.44695)--(0.20045,0.44419)--(0.1999,0.44143)--(0.19937,0.43867)--%
      (0.19884,0.43591)--(0.19833,0.43315)--(0.19784,0.4304)--(0.19736,0.42764)--(0.1969,0.42488)--(0.19646,0.42212)--(0.19604,0.41936)--(0.19564,0.4166)--%
      (0.19526,0.41384)--(0.1949,0.41108)--(0.19457,0.40832)--(0.19426,0.40556)--(0.19397,0.4028)--(0.1937,0.40004)--(0.19345,0.39728)--(0.19322,0.39453)--%
      (0.19301,0.39177)--(0.19281,0.38901)--(0.19263,0.38625)--(0.19247,0.38349)--(0.19232,0.38073)--(0.19218,0.37797)--(0.19205,0.37521)--(0.19193,0.37245)--%
      (0.19181,0.36969)--(0.1917,0.36693)--(0.19158,0.36417)--(0.19146,0.36141)--(0.19134,0.35866)--(0.1912,0.3559)--(0.19106,0.35314)--(0.19091,0.35038)--%
      (0.19074,0.34762)--(0.19055,0.34486)--(0.19034,0.3421)--(0.19011,0.33934)--(0.18985,0.33658)--(0.18957,0.33382)--(0.18926,0.33106)--(0.18892,0.3283)--%
      (0.18855,0.32554)--(0.18815,0.32278)--(0.18772,0.32003)--(0.18725,0.31727)--(0.18674,0.31451)--(0.1862,0.31175)--(0.18563,0.30899)--(0.18502,0.30623)--%
      (0.18437,0.30347)--(0.18369,0.30071)--(0.18298,0.29795)--(0.18223,0.29519)--(0.18146,0.29243)--(0.18065,0.28967)--(0.17982,0.28691)--(0.17896,0.28416)--%
      (0.17807,0.2814)--(0.17716,0.27864)--(0.17624,0.27588)--(0.17529,0.27312)--(0.17433,0.27036)--(0.17336,0.2676)--(0.17238,0.26484)--(0.17139,0.26208)--%
      (0.17039,0.25932)--(0.16939,0.25656)--(0.1684,0.2538)--(0.1674,0.25104)--(0.16641,0.24829)--(0.16543,0.24553)--(0.16445,0.24277)--(0.16349,0.24001)--%
      (0.16254,0.23725)--(0.16161,0.23449)--(0.16069,0.23173)--(0.1598,0.22897)--(0.15892,0.22621)--(0.15807,0.22345)--(0.15724,0.22069)--(0.15643,0.21793)--%
      (0.15566,0.21517)--(0.1549,0.21242)--(0.15418,0.20966)--(0.15348,0.2069)--(0.15281,0.20414)--(0.15216,0.20138)--(0.15155,0.19862)--(0.15096,0.19586)--%
      (0.1504,0.1931)--(0.14987,0.19034)--(0.14936,0.18758)--(0.14889,0.18482)--(0.14843,0.18206)--(0.14801,0.1793)--(0.14761,0.17655)--(0.14723,0.17379)--%
      (0.14688,0.17103)--(0.14286,0.16827)}%
    \planningViolin{planningEIT}{%
      (0.38095,0.07438)--(0.38095,0.07438)--(0.38095,0.0788)--(0.38095,0.08322)--(0.38095,0.08765)--(0.38095,0.09207)--(0.38095,0.09649)--(0.38095,0.10092)--%
      (0.38095,0.10534)--(0.38095,0.10976)--(0.38095,0.11418)--(0.38095,0.11861)--(0.38095,0.12303)--(0.38095,0.12745)--(0.38095,0.13188)--(0.38095,0.1363)--%
      (0.38095,0.14072)--(0.38095,0.14514)--(0.38095,0.14957)--(0.38095,0.15399)--(0.38095,0.15841)--(0.38095,0.16284)--(0.38095,0.16726)--(0.38095,0.17168)--%
      (0.38095,0.17611)--(0.38095,0.18053)--(0.38095,0.18495)--(0.38095,0.18937)--(0.38095,0.1938)--(0.38095,0.19822)--(0.38095,0.20264)--(0.38095,0.20707)--%
      (0.38095,0.21149)--(0.38095,0.21591)--(0.38095,0.22033)--(0.38095,0.22476)--(0.38095,0.22918)--(0.38095,0.2336)--(0.38095,0.23803)--(0.38095,0.24245)--%
      (0.38095,0.24687)--(0.38095,0.2513)--(0.38095,0.25572)--(0.38095,0.26014)--(0.38095,0.26456)--(0.38095,0.26899)--(0.38095,0.27341)--(0.38095,0.27783)--%
      (0.38095,0.28226)--(0.38095,0.28668)--(0.38095,0.2911)--(0.38095,0.29553)--(0.38095,0.29995)--(0.38095,0.30437)--(0.38095,0.30879)--(0.38095,0.31322)--%
      (0.38095,0.31764)--(0.38095,0.32206)--(0.38095,0.32649)--(0.38095,0.33091)--(0.38095,0.33533)--(0.38095,0.33975)--(0.38095,0.34418)--(0.38095,0.3486)--%
      (0.38095,0.35302)--(0.38095,0.35745)--(0.38095,0.36187)--(0.38095,0.36629)--(0.38095,0.37072)--(0.38095,0.37514)--(0.38095,0.37956)--(0.38095,0.38398)--%
      (0.38095,0.38841)--(0.38095,0.39283)--(0.38095,0.39725)--(0.38095,0.40168)--(0.38095,0.4061)--(0.38095,0.41052)--(0.38095,0.41494)--(0.38095,0.41937)--%
      (0.38095,0.42379)--(0.38095,0.42821)--(0.38095,0.43264)--(0.38095,0.43706)--(0.38095,0.44148)--(0.38095,0.44591)--(0.38095,0.45033)--(0.38095,0.45475)--%
      (0.38095,0.45917)--(0.38095,0.4636)--(0.38095,0.46802)--(0.38095,0.47244)--(0.38095,0.47687)--(0.38095,0.48129)--(0.38095,0.48571)--(0.38095,0.49014)--%
      (0.38095,0.49456)--(0.38095,0.49898)--(0.38095,0.5034)--(0.38095,0.50783)--(0.38095,0.51225)--(0.38095,0.51667)--(0.38095,0.5211)--(0.38095,0.52552)--%
      (0.38095,0.52994)--(0.38095,0.53436)--(0.38095,0.53879)--(0.38095,0.54321)--(0.38095,0.54763)--(0.38095,0.55206)--(0.38095,0.55648)--(0.38095,0.5609)--%
      (0.38095,0.56533)--(0.38095,0.56975)--(0.38095,0.57417)--(0.38095,0.57859)--(0.38095,0.58302)--(0.38095,0.58744)--(0.38095,0.59186)--(0.38095,0.59629)--%
      (0.38095,0.60071)--(0.38095,0.60513)--(0.38095,0.60955)--(0.38095,0.61398)--(0.38095,0.6184)--(0.38095,0.62282)--(0.38095,0.62725)--(0.38095,0.63167)--%
      (0.38095,0.63609)--(0.38095,0.64052)--(0.38095,0.64494)--(0.38095,0.64936)--(0.38095,0.65378)--(0.38095,0.65821)--(0.38095,0.66263)--(0.38095,0.66705)--%
      (0.38095,0.67148)--(0.38095,0.6759)--(0.38095,0.68032)--(0.38095,0.68475)--(0.38095,0.68917)--(0.38095,0.69359)--(0.38095,0.69801)--(0.38095,0.70244)--%
      (0.38095,0.70686)--(0.38095,0.71128)--(0.38095,0.71571)--(0.38095,0.72013)--(0.38095,0.72455)--(0.38095,0.72897)--(0.38095,0.7334)--(0.38095,0.73782)--%
      (0.38095,0.74224)--(0.38095,0.74667)--(0.38095,0.75109)--(0.38095,0.75551)--(0.38095,0.75994)--(0.38095,0.76436)--(0.38095,0.76878)--(0.38095,0.7732)--%
      (0.38095,0.77763)--(0.38095,0.78205)--(0.38095,0.78647)--(0.38095,0.7909)--(0.38095,0.79532)--(0.38095,0.79974)--(0.38095,0.80416)--(0.38095,0.80859)--%
      (0.38095,0.81301)--(0.38095,0.81743)--(0.38095,0.82186)--(0.38095,0.82628)--(0.38095,0.8307)--(0.38095,0.83513)--(0.38095,0.83955)--(0.38095,0.84397)--%
      (0.38095,0.84839)--(0.38095,0.85282)--(0.38095,0.85724)--(0.38095,0.86166)--(0.38095,0.86609)--(0.38095,0.87051)--(0.38095,0.87493)--(0.38095,0.87936)--%
      (0.38095,0.88378)--(0.38095,0.8882)--(0.38095,0.89262)--(0.38095,0.89705)--(0.38095,0.90147)--(0.38095,0.90589)--(0.38095,0.91032)--(0.38095,0.91474)--%
      (0.38095,0.91916)--(0.38095,0.92358)--(0.38095,0.92801)--(0.38095,0.93243)--(0.38095,0.93685)--(0.38095,0.94128)--(0.38095,0.9457)--(0.38095,0.95012)--%
      (0.38095,0.95455)--(0.38095,0.95455)--(0.38095,0.95455)--(0.38181,0.95012)--(0.38192,0.9457)--(0.38204,0.94128)--(0.38216,0.93685)--(0.3823,0.93243)--%
      (0.38244,0.92801)--(0.38259,0.92358)--(0.38275,0.91916)--(0.38292,0.91474)--(0.3831,0.91032)--(0.38329,0.90589)--(0.38348,0.90147)--(0.38368,0.89705)--%
      (0.38388,0.89262)--(0.38409,0.8882)--(0.38429,0.88378)--(0.3845,0.87936)--(0.38471,0.87493)--(0.38492,0.87051)--(0.38512,0.86609)--(0.38532,0.86166)--%
      (0.3855,0.85724)--(0.38568,0.85282)--(0.38585,0.84839)--(0.38601,0.84397)--(0.38615,0.83955)--(0.38628,0.83513)--(0.38639,0.8307)--(0.38649,0.82628)--%
      (0.38656,0.82186)--(0.38662,0.81743)--(0.38666,0.81301)--(0.38668,0.80859)--(0.38669,0.80416)--(0.38667,0.79974)--(0.38664,0.79532)--(0.3866,0.7909)--%
      (0.38654,0.78647)--(0.38647,0.78205)--(0.38638,0.77763)--(0.3863,0.7732)--(0.3862,0.76878)--(0.38611,0.76436)--(0.38601,0.75994)--(0.38592,0.75551)--%
      (0.38584,0.75109)--(0.38576,0.74667)--(0.3857,0.74224)--(0.38566,0.73782)--(0.38564,0.7334)--(0.38565,0.72897)--(0.38568,0.72455)--(0.38574,0.72013)--%
      (0.38584,0.71571)--(0.38598,0.71128)--(0.38616,0.70686)--(0.38638,0.70244)--(0.38665,0.69801)--(0.38698,0.69359)--(0.38735,0.68917)--(0.38778,0.68475)--%
      (0.38826,0.68032)--(0.38881,0.6759)--(0.38941,0.67148)--(0.39007,0.66705)--(0.3908,0.66263)--(0.39159,0.65821)--(0.39244,0.65378)--(0.39335,0.64936)--%
      (0.39432,0.64494)--(0.39536,0.64052)--(0.39646,0.63609)--(0.39762,0.63167)--(0.39883,0.62725)--(0.4001,0.62282)--(0.40143,0.6184)--(0.40281,0.61398)--%
      (0.40424,0.60955)--(0.40572,0.60513)--(0.40724,0.60071)--(0.4088,0.59629)--(0.4104,0.59186)--(0.41204,0.58744)--(0.4137,0.58302)--(0.41539,0.57859)--%
      (0.4171,0.57417)--(0.41883,0.56975)--(0.42057,0.56533)--(0.42231,0.5609)--(0.42406,0.55648)--(0.4258,0.55206)--(0.42752,0.54763)--(0.42923,0.54321)--%
      (0.43091,0.53879)--(0.43255,0.53436)--(0.43416,0.52994)--(0.43571,0.52552)--(0.43721,0.5211)--(0.43865,0.51667)--(0.44001,0.51225)--(0.4413,0.50783)--%
      (0.44249,0.5034)--(0.4436,0.49898)--(0.4446,0.49456)--(0.44549,0.49014)--(0.44628,0.48571)--(0.44694,0.48129)--(0.44749,0.47687)--(0.44791,0.47244)--%
      (0.4482,0.46802)--(0.44837,0.4636)--(0.44841,0.45917)--(0.44833,0.45475)--(0.44813,0.45033)--(0.44781,0.44591)--(0.44737,0.44148)--(0.44683,0.43706)--%
      (0.44619,0.43264)--(0.44546,0.42821)--(0.44464,0.42379)--(0.44376,0.41937)--(0.44281,0.41494)--(0.44181,0.41052)--(0.44076,0.4061)--(0.43969,0.40168)--%
      (0.43859,0.39725)--(0.43749,0.39283)--(0.43639,0.38841)--(0.43529,0.38398)--(0.43422,0.37956)--(0.43317,0.37514)--(0.43215,0.37072)--(0.43117,0.36629)--%
      (0.43023,0.36187)--(0.42934,0.35745)--(0.42849,0.35302)--(0.4277,0.3486)--(0.42695,0.34418)--(0.42625,0.33975)--(0.42559,0.33533)--(0.42497,0.33091)--%
      (0.42439,0.32649)--(0.42384,0.32206)--(0.42331,0.31764)--(0.42281,0.31322)--(0.42232,0.30879)--(0.42183,0.30437)--(0.42134,0.29995)--(0.42085,0.29553)--%
      (0.42034,0.2911)--(0.41982,0.28668)--(0.41927,0.28226)--(0.41869,0.27783)--(0.41808,0.27341)--(0.41743,0.26899)--(0.41673,0.26456)--(0.416,0.26014)--%
      (0.41523,0.25572)--(0.41441,0.2513)--(0.41354,0.24687)--(0.41264,0.24245)--(0.41169,0.23803)--(0.41071,0.2336)--(0.4097,0.22918)--(0.40865,0.22476)--%
      (0.40758,0.22033)--(0.40649,0.21591)--(0.40538,0.21149)--(0.40425,0.20707)--(0.40312,0.20264)--(0.402,0.19822)--(0.40087,0.1938)--(0.39975,0.18937)--%
      (0.39865,0.18495)--(0.39756,0.18053)--(0.3965,0.17611)--(0.39547,0.17168)--(0.39446,0.16726)--(0.39349,0.16284)--(0.39255,0.15841)--(0.39166,0.15399)--%
      (0.3908,0.14957)--(0.38998,0.14514)--(0.38921,0.14072)--(0.38848,0.1363)--(0.3878,0.13188)--(0.38715,0.12745)--(0.38656,0.12303)--(0.386,0.11861)--%
      (0.38548,0.11418)--(0.38501,0.10976)--(0.38457,0.10534)--(0.38417,0.10092)--(0.38381,0.09649)--(0.38348,0.09207)--(0.38318,0.08765)--(0.38291,0.08322)--%
      (0.38266,0.0788)--(0.38095,0.07438)}%
    \planningViolin{planningFIT}{%
      (0.61905,0.16433)--(0.61905,0.16433)--(0.61905,0.16746)--(0.61905,0.1706)--(0.61905,0.17374)--(0.61905,0.17687)--(0.61905,0.18001)--(0.61905,0.18314)--%
      (0.61905,0.18628)--(0.61905,0.18942)--(0.61905,0.19255)--(0.61905,0.19569)--(0.61905,0.19882)--(0.61905,0.20196)--(0.61905,0.2051)--(0.61905,0.20823)--%
      (0.61905,0.21137)--(0.61905,0.2145)--(0.61905,0.21764)--(0.61905,0.22077)--(0.61905,0.22391)--(0.61905,0.22705)--(0.61905,0.23018)--(0.61905,0.23332)--%
      (0.61905,0.23645)--(0.61905,0.23959)--(0.61905,0.24273)--(0.61905,0.24586)--(0.61905,0.249)--(0.61905,0.25213)--(0.61905,0.25527)--(0.61905,0.25841)--%
      (0.61905,0.26154)--(0.61905,0.26468)--(0.61905,0.26781)--(0.61905,0.27095)--(0.61905,0.27409)--(0.61905,0.27722)--(0.61905,0.28036)--(0.61905,0.28349)--%
      (0.61905,0.28663)--(0.61905,0.28976)--(0.61905,0.2929)--(0.61905,0.29604)--(0.61905,0.29917)--(0.61905,0.30231)--(0.61905,0.30544)--(0.61905,0.30858)--%
      (0.61905,0.31172)--(0.61905,0.31485)--(0.61905,0.31799)--(0.61905,0.32112)--(0.61905,0.32426)--(0.61905,0.3274)--(0.61905,0.33053)--(0.61905,0.33367)--%
      (0.61905,0.3368)--(0.61905,0.33994)--(0.61905,0.34307)--(0.61905,0.34621)--(0.61905,0.34935)--(0.61905,0.35248)--(0.61905,0.35562)--(0.61905,0.35875)--%
      (0.61905,0.36189)--(0.61905,0.36503)--(0.61905,0.36816)--(0.61905,0.3713)--(0.61905,0.37443)--(0.61905,0.37757)--(0.61905,0.38071)--(0.61905,0.38384)--%
      (0.61905,0.38698)--(0.61905,0.39011)--(0.61905,0.39325)--(0.61905,0.39638)--(0.61905,0.39952)--(0.61905,0.40266)--(0.61905,0.40579)--(0.61905,0.40893)--%
      (0.61905,0.41206)--(0.61905,0.4152)--(0.61905,0.41834)--(0.61905,0.42147)--(0.61905,0.42461)--(0.61905,0.42774)--(0.61905,0.43088)--(0.61905,0.43402)--%
      (0.61905,0.43715)--(0.61905,0.44029)--(0.61905,0.44342)--(0.61905,0.44656)--(0.61905,0.4497)--(0.61905,0.45283)--(0.61905,0.45597)--(0.61905,0.4591)--%
      (0.61905,0.46224)--(0.61905,0.46537)--(0.61905,0.46851)--(0.61905,0.47165)--(0.61905,0.47478)--(0.61905,0.47792)--(0.61905,0.48105)--(0.61905,0.48419)--%
      (0.61905,0.48733)--(0.61905,0.49046)--(0.61905,0.4936)--(0.61905,0.49673)--(0.61905,0.49987)--(0.61905,0.50301)--(0.61905,0.50614)--(0.61905,0.50928)--%
      (0.61905,0.51241)--(0.61905,0.51555)--(0.61905,0.51868)--(0.61905,0.52182)--(0.61905,0.52496)--(0.61905,0.52809)--(0.61905,0.53123)--(0.61905,0.53436)--%
      (0.61905,0.5375)--(0.61905,0.54064)--(0.61905,0.54377)--(0.61905,0.54691)--(0.61905,0.55004)--(0.61905,0.55318)--(0.61905,0.55632)--(0.61905,0.55945)--%
      (0.61905,0.56259)--(0.61905,0.56572)--(0.61905,0.56886)--(0.61905,0.57199)--(0.61905,0.57513)--(0.61905,0.57827)--(0.61905,0.5814)--(0.61905,0.58454)--%
      (0.61905,0.58767)--(0.61905,0.59081)--(0.61905,0.59395)--(0.61905,0.59708)--(0.61905,0.60022)--(0.61905,0.60335)--(0.61905,0.60649)--(0.61905,0.60963)--%
      (0.61905,0.61276)--(0.61905,0.6159)--(0.61905,0.61903)--(0.61905,0.62217)--(0.61905,0.62531)--(0.61905,0.62844)--(0.61905,0.63158)--(0.61905,0.63471)--%
      (0.61905,0.63785)--(0.61905,0.64098)--(0.61905,0.64412)--(0.61905,0.64726)--(0.61905,0.65039)--(0.61905,0.65353)--(0.61905,0.65666)--(0.61905,0.6598)--%
      (0.61905,0.66294)--(0.61905,0.66607)--(0.61905,0.66921)--(0.61905,0.67234)--(0.61905,0.67548)--(0.61905,0.67862)--(0.61905,0.68175)--(0.61905,0.68489)--%
      (0.61905,0.68802)--(0.61905,0.69116)--(0.61905,0.69429)--(0.61905,0.69743)--(0.61905,0.70057)--(0.61905,0.7037)--(0.61905,0.70684)--(0.61905,0.70997)--%
      (0.61905,0.71311)--(0.61905,0.71625)--(0.61905,0.71938)--(0.61905,0.72252)--(0.61905,0.72565)--(0.61905,0.72879)--(0.61905,0.73193)--(0.61905,0.73506)--%
      (0.61905,0.7382)--(0.61905,0.74133)--(0.61905,0.74447)--(0.61905,0.7476)--(0.61905,0.75074)--(0.61905,0.75388)--(0.61905,0.75701)--(0.61905,0.76015)--%
      (0.61905,0.76328)--(0.61905,0.76642)--(0.61905,0.76956)--(0.61905,0.77269)--(0.61905,0.77583)--(0.61905,0.77896)--(0.61905,0.7821)--(0.61905,0.78524)--%
      (0.61905,0.78837)--(0.61905,0.78837)--(0.61905,0.78837)--(0.61977,0.78524)--(0.61986,0.7821)--(0.61996,0.77896)--(0.62006,0.77583)--(0.62017,0.77269)--%
      (0.6203,0.76956)--(0.62042,0.76642)--(0.62056,0.76328)--(0.62071,0.76015)--(0.62086,0.75701)--(0.62102,0.75388)--(0.62119,0.75074)--(0.62137,0.7476)--%
      (0.62156,0.74447)--(0.62175,0.74133)--(0.62196,0.7382)--(0.62216,0.73506)--(0.62238,0.73193)--(0.6226,0.72879)--(0.62282,0.72565)--(0.62305,0.72252)--%
      (0.62329,0.71938)--(0.62353,0.71625)--(0.62378,0.71311)--(0.62403,0.70997)--(0.62428,0.70684)--(0.62455,0.7037)--(0.62481,0.70057)--(0.62508,0.69743)--%
      (0.62536,0.69429)--(0.62565,0.69116)--(0.62595,0.68802)--(0.62626,0.68489)--(0.62657,0.68175)--(0.6269,0.67862)--(0.62725,0.67548)--(0.62761,0.67234)--%
      (0.62799,0.66921)--(0.62838,0.66607)--(0.6288,0.66294)--(0.62924,0.6598)--(0.6297,0.65666)--(0.63018,0.65353)--(0.63069,0.65039)--(0.63123,0.64726)--%
      (0.63179,0.64412)--(0.63238,0.64098)--(0.63299,0.63785)--(0.63363,0.63471)--(0.63429,0.63158)--(0.63498,0.62844)--(0.63569,0.62531)--(0.63641,0.62217)--%
      (0.63716,0.61903)--(0.63792,0.6159)--(0.63869,0.61276)--(0.63947,0.60963)--(0.64026,0.60649)--(0.64104,0.60335)--(0.64183,0.60022)--(0.64261,0.59708)--%
      (0.64337,0.59395)--(0.64413,0.59081)--(0.64487,0.58767)--(0.64559,0.58454)--(0.64628,0.5814)--(0.64695,0.57827)--(0.64758,0.57513)--(0.64819,0.57199)--%
      (0.64876,0.56886)--(0.6493,0.56572)--(0.6498,0.56259)--(0.65027,0.55945)--(0.6507,0.55632)--(0.65109,0.55318)--(0.65145,0.55004)--(0.65179,0.54691)--%
      (0.65209,0.54377)--(0.65237,0.54064)--(0.65262,0.5375)--(0.65286,0.53436)--(0.65309,0.53123)--(0.65331,0.52809)--(0.65353,0.52496)--(0.65375,0.52182)--%
      (0.65398,0.51868)--(0.65422,0.51555)--(0.65449,0.51241)--(0.65478,0.50928)--(0.65511,0.50614)--(0.65548,0.50301)--(0.6559,0.49987)--(0.65636,0.49673)--%
      (0.65688,0.4936)--(0.65746,0.49046)--(0.6581,0.48733)--(0.65881,0.48419)--(0.65958,0.48105)--(0.66042,0.47792)--(0.66132,0.47478)--(0.66229,0.47165)--%
      (0.66333,0.46851)--(0.66442,0.46537)--(0.66557,0.46224)--(0.66677,0.4591)--(0.66802,0.45597)--(0.6693,0.45283)--(0.6706,0.4497)--(0.67193,0.44656)--%
      (0.67326,0.44342)--(0.67458,0.44029)--(0.6759,0.43715)--(0.67718,0.43402)--(0.67843,0.43088)--(0.67963,0.42774)--(0.68077,0.42461)--(0.68183,0.42147)--%
      (0.6828,0.41834)--(0.68369,0.4152)--(0.68446,0.41206)--(0.68513,0.40893)--(0.68567,0.40579)--(0.68608,0.40266)--(0.68636,0.39952)--(0.68651,0.39638)--%
      (0.68651,0.39325)--(0.68637,0.39011)--(0.68609,0.38698)--(0.68567,0.38384)--(0.68512,0.38071)--(0.68443,0.37757)--(0.68362,0.37443)--(0.68269,0.3713)--%
      (0.68164,0.36816)--(0.6805,0.36503)--(0.67926,0.36189)--(0.67794,0.35875)--(0.67654,0.35562)--(0.67509,0.35248)--(0.67358,0.34935)--(0.67204,0.34621)--%
      (0.67046,0.34307)--(0.66887,0.33994)--(0.66727,0.3368)--(0.66567,0.33367)--(0.66408,0.33053)--(0.6625,0.3274)--(0.66095,0.32426)--(0.65942,0.32112)--%
      (0.65793,0.31799)--(0.65648,0.31485)--(0.65507,0.31172)--(0.65371,0.30858)--(0.65239,0.30544)--(0.65111,0.30231)--(0.64988,0.29917)--(0.64869,0.29604)--%
      (0.64755,0.2929)--(0.64644,0.28976)--(0.64538,0.28663)--(0.64435,0.28349)--(0.64335,0.28036)--(0.64239,0.27722)--(0.64145,0.27409)--(0.64054,0.27095)--%
      (0.63965,0.26781)--(0.63878,0.26468)--(0.63793,0.26154)--(0.6371,0.25841)--(0.63628,0.25527)--(0.63548,0.25213)--(0.63469,0.249)--(0.63391,0.24586)--%
      (0.63315,0.24273)--(0.63241,0.23959)--(0.63167,0.23645)--(0.63096,0.23332)--(0.63025,0.23018)--(0.62957,0.22705)--(0.6289,0.22391)--(0.62826,0.22077)--%
      (0.62763,0.21764)--(0.62702,0.2145)--(0.62644,0.21137)--(0.62588,0.20823)--(0.62535,0.2051)--(0.62484,0.20196)--(0.62435,0.19882)--(0.62389,0.19569)--%
      (0.62346,0.19255)--(0.62305,0.18942)--(0.62267,0.18628)--(0.62232,0.18314)--(0.62199,0.18001)--(0.62169,0.17687)--(0.62141,0.17374)--(0.62115,0.1706)--%
      (0.62091,0.16746)--(0.61905,0.16433)}%
    \planningViolin{planningABCITC}{%
      (0.85714,0.04545)--(0.85714,0.04545)--(0.85714,0.04756)--(0.85714,0.04967)--(0.85714,0.05177)--(0.85714,0.05388)--(0.85714,0.05598)--(0.85714,0.05809)--%
      (0.85714,0.06019)--(0.85714,0.0623)--(0.85714,0.06441)--(0.85714,0.06651)--(0.85714,0.06862)--(0.85714,0.07072)--(0.85714,0.07283)--(0.85714,0.07493)--%
      (0.85714,0.07704)--(0.85714,0.07915)--(0.85714,0.08125)--(0.85714,0.08336)--(0.85714,0.08546)--(0.85714,0.08757)--(0.85714,0.08967)--(0.85714,0.09178)--%
      (0.85714,0.09389)--(0.85714,0.09599)--(0.85714,0.0981)--(0.85714,0.1002)--(0.85714,0.10231)--(0.85714,0.10442)--(0.85714,0.10652)--(0.85714,0.10863)--%
      (0.85714,0.11073)--(0.85714,0.11284)--(0.85714,0.11494)--(0.85714,0.11705)--(0.85714,0.11916)--(0.85714,0.12126)--(0.85714,0.12337)--(0.85714,0.12547)--%
      (0.85714,0.12758)--(0.85714,0.12968)--(0.85714,0.13179)--(0.85714,0.1339)--(0.85714,0.136)--(0.85714,0.13811)--(0.85714,0.14021)--(0.85714,0.14232)--%
      (0.85714,0.14442)--(0.85714,0.14653)--(0.85714,0.14864)--(0.85714,0.15074)--(0.85714,0.15285)--(0.85714,0.15495)--(0.85714,0.15706)--(0.85714,0.15916)--%
      (0.85714,0.16127)--(0.85714,0.16338)--(0.85714,0.16548)--(0.85714,0.16759)--(0.85714,0.16969)--(0.85714,0.1718)--(0.85714,0.1739)--(0.85714,0.17601)--%
      (0.85714,0.17812)--(0.85714,0.18022)--(0.85714,0.18233)--(0.85714,0.18443)--(0.85714,0.18654)--(0.85714,0.18864)--(0.85714,0.19075)--(0.85714,0.19286)--%
      (0.85714,0.19496)--(0.85714,0.19707)--(0.85714,0.19917)--(0.85714,0.20128)--(0.85714,0.20338)--(0.85714,0.20549)--(0.85714,0.2076)--(0.85714,0.2097)--%
      (0.85714,0.21181)--(0.85714,0.21391)--(0.85714,0.21602)--(0.85714,0.21812)--(0.85714,0.22023)--(0.85714,0.22234)--(0.85714,0.22444)--(0.85714,0.22655)--%
      (0.85714,0.22865)--(0.85714,0.23076)--(0.85714,0.23286)--(0.85714,0.23497)--(0.85714,0.23708)--(0.85714,0.23918)--(0.85714,0.24129)--(0.85714,0.24339)--%
      (0.85714,0.2455)--(0.85714,0.24761)--(0.85714,0.24971)--(0.85714,0.25182)--(0.85714,0.25392)--(0.85714,0.25603)--(0.85714,0.25813)--(0.85714,0.26024)--%
      (0.85714,0.26235)--(0.85714,0.26445)--(0.85714,0.26656)--(0.85714,0.26866)--(0.85714,0.27077)--(0.85714,0.27287)--(0.85714,0.27498)--(0.85714,0.27709)--%
      (0.85714,0.27919)--(0.85714,0.2813)--(0.85714,0.2834)--(0.85714,0.28551)--(0.85714,0.28761)--(0.85714,0.28972)--(0.85714,0.29183)--(0.85714,0.29393)--%
      (0.85714,0.29604)--(0.85714,0.29814)--(0.85714,0.30025)--(0.85714,0.30235)--(0.85714,0.30446)--(0.85714,0.30657)--(0.85714,0.30867)--(0.85714,0.31078)--%
      (0.85714,0.31288)--(0.85714,0.31499)--(0.85714,0.31709)--(0.85714,0.3192)--(0.85714,0.32131)--(0.85714,0.32341)--(0.85714,0.32552)--(0.85714,0.32762)--%
      (0.85714,0.32973)--(0.85714,0.33183)--(0.85714,0.33394)--(0.85714,0.33605)--(0.85714,0.33815)--(0.85714,0.34026)--(0.85714,0.34236)--(0.85714,0.34447)--%
      (0.85714,0.34657)--(0.85714,0.34868)--(0.85714,0.35079)--(0.85714,0.35289)--(0.85714,0.355)--(0.85714,0.3571)--(0.85714,0.35921)--(0.85714,0.36131)--%
      (0.85714,0.36342)--(0.85714,0.36553)--(0.85714,0.36763)--(0.85714,0.36974)--(0.85714,0.37184)--(0.85714,0.37395)--(0.85714,0.37605)--(0.85714,0.37816)--%
      (0.85714,0.38027)--(0.85714,0.38237)--(0.85714,0.38448)--(0.85714,0.38658)--(0.85714,0.38869)--(0.85714,0.3908)--(0.85714,0.3929)--(0.85714,0.39501)--%
      (0.85714,0.39711)--(0.85714,0.39922)--(0.85714,0.40132)--(0.85714,0.40343)--(0.85714,0.40554)--(0.85714,0.40764)--(0.85714,0.40975)--(0.85714,0.41185)--%
      (0.85714,0.41396)--(0.85714,0.41606)--(0.85714,0.41817)--(0.85714,0.42028)--(0.85714,0.42238)--(0.85714,0.42449)--(0.85714,0.42659)--(0.85714,0.4287)--%
      (0.85714,0.4308)--(0.85714,0.43291)--(0.85714,0.43502)--(0.85714,0.43712)--(0.85714,0.43923)--(0.85714,0.44133)--(0.85714,0.44344)--(0.85714,0.44554)--%
      (0.85714,0.44765)--(0.85714,0.44976)--(0.85714,0.45186)--(0.85714,0.45397)--(0.85714,0.45607)--(0.85714,0.45818)--(0.85714,0.46028)--(0.85714,0.46239)--%
      (0.85714,0.4645)--(0.85714,0.4645)--(0.85714,0.4645)--(0.85797,0.46239)--(0.85809,0.46028)--(0.85822,0.45818)--(0.85837,0.45607)--(0.85853,0.45397)--%
      (0.8587,0.45186)--(0.85889,0.44976)--(0.8591,0.44765)--(0.85933,0.44554)--(0.85957,0.44344)--(0.85983,0.44133)--(0.8601,0.43923)--(0.8604,0.43712)--%
      (0.86071,0.43502)--(0.86104,0.43291)--(0.86138,0.4308)--(0.86175,0.4287)--(0.86213,0.42659)--(0.86252,0.42449)--(0.86293,0.42238)--(0.86335,0.42028)--%
      (0.86379,0.41817)--(0.86424,0.41606)--(0.8647,0.41396)--(0.86517,0.41185)--(0.86565,0.40975)--(0.86615,0.40764)--(0.86665,0.40554)--(0.86717,0.40343)--%
      (0.86769,0.40132)--(0.86823,0.39922)--(0.86878,0.39711)--(0.86934,0.39501)--(0.86992,0.3929)--(0.87051,0.3908)--(0.87111,0.38869)--(0.87173,0.38658)--%
      (0.87237,0.38448)--(0.87303,0.38237)--(0.87371,0.38027)--(0.87441,0.37816)--(0.87513,0.37605)--(0.87588,0.37395)--(0.87665,0.37184)--(0.87745,0.36974)--%
      (0.87827,0.36763)--(0.87911,0.36553)--(0.87998,0.36342)--(0.88088,0.36131)--(0.88179,0.35921)--(0.88273,0.3571)--(0.88368,0.355)--(0.88465,0.35289)--%
      (0.88563,0.35079)--(0.88663,0.34868)--(0.88763,0.34657)--(0.88864,0.34447)--(0.88966,0.34236)--(0.89067,0.34026)--(0.89168,0.33815)--(0.89268,0.33605)--%
      (0.89367,0.33394)--(0.89466,0.33183)--(0.89563,0.32973)--(0.89658,0.32762)--(0.89752,0.32552)--(0.89844,0.32341)--(0.89935,0.32131)--(0.90023,0.3192)--%
      (0.9011,0.31709)--(0.90195,0.31499)--(0.90278,0.31288)--(0.90359,0.31078)--(0.90439,0.30867)--(0.90517,0.30657)--(0.90594,0.30446)--(0.90669,0.30235)--%
      (0.90743,0.30025)--(0.90816,0.29814)--(0.90888,0.29604)--(0.90959,0.29393)--(0.91028,0.29183)--(0.91097,0.28972)--(0.91165,0.28761)--(0.91232,0.28551)--%
      (0.91298,0.2834)--(0.91363,0.2813)--(0.91427,0.27919)--(0.91489,0.27709)--(0.91551,0.27498)--(0.91611,0.27287)--(0.9167,0.27077)--(0.91727,0.26866)--%
      (0.91783,0.26656)--(0.91836,0.26445)--(0.91888,0.26235)--(0.91938,0.26024)--(0.91986,0.25813)--(0.92032,0.25603)--(0.92075,0.25392)--(0.92116,0.25182)--%
      (0.92155,0.24971)--(0.92192,0.24761)--(0.92226,0.2455)--(0.92257,0.24339)--(0.92287,0.24129)--(0.92314,0.23918)--(0.92338,0.23708)--(0.9236,0.23497)--%
      (0.9238,0.23286)--(0.92398,0.23076)--(0.92413,0.22865)--(0.92427,0.22655)--(0.92438,0.22444)--(0.92447,0.22234)--(0.92453,0.22023)--(0.92458,0.21812)--%
      (0.9246,0.21602)--(0.9246,0.21391)--(0.92458,0.21181)--(0.92454,0.2097)--(0.92447,0.2076)--(0.92437,0.20549)--(0.92425,0.20338)--(0.92409,0.20128)--%
      (0.92391,0.19917)--(0.92369,0.19707)--(0.92344,0.19496)--(0.92315,0.19286)--(0.92282,0.19075)--(0.92244,0.18864)--(0.92202,0.18654)--(0.92155,0.18443)--%
      (0.92102,0.18233)--(0.92044,0.18022)--(0.91981,0.17812)--(0.91911,0.17601)--(0.91835,0.1739)--(0.91753,0.1718)--(0.91664,0.16969)--(0.91569,0.16759)--%
      (0.91467,0.16548)--(0.91358,0.16338)--(0.91243,0.16127)--(0.91121,0.15916)--(0.90993,0.15706)--(0.90859,0.15495)--(0.90719,0.15285)--(0.90574,0.15074)--%
      (0.90425,0.14864)--(0.9027,0.14653)--(0.90112,0.14442)--(0.89951,0.14232)--(0.89787,0.14021)--(0.89621,0.13811)--(0.89454,0.136)--(0.89286,0.1339)--%
      (0.89118,0.13179)--(0.88951,0.12968)--(0.88785,0.12758)--(0.88621,0.12547)--(0.88459,0.12337)--(0.883,0.12126)--(0.88146,0.11916)--(0.87995,0.11705)--%
      (0.87849,0.11494)--(0.87707,0.11284)--(0.87571,0.11073)--(0.8744,0.10863)--(0.87315,0.10652)--(0.87195,0.10442)--(0.87082,0.10231)--(0.86974,0.1002)--%
      (0.86872,0.0981)--(0.86777,0.09599)--(0.86686,0.09389)--(0.86602,0.09178)--(0.86523,0.08967)--(0.8645,0.08757)--(0.86381,0.08546)--(0.86318,0.08336)--%
      (0.8626,0.08125)--(0.86206,0.07915)--(0.86156,0.07704)--(0.86111,0.07493)--(0.86069,0.07283)--(0.86031,0.07072)--(0.85996,0.06862)--(0.85965,0.06651)--%
      (0.85936,0.06441)--(0.85911,0.0623)--(0.85887,0.06019)--(0.85866,0.05809)--(0.85848,0.05598)--(0.85831,0.05388)--(0.85816,0.05177)--(0.85803,0.04967)--%
      (0.85791,0.04756)--(0.85714,0.04545)}%
    \planningPoints{planningAIT}{%
      (0.09297,0.31122),(0.11075,0.35539),(0.12183,0.53162),(0.12301,0.44176),(0.08444,0.58256),(0.07962,0.45437),(0.09444,0.5199),(0.08849,0.30306),%
      (0.09749,0.54223)}%
    \planningPoints{planningEIT}{%
      (0.31664,0.54987),(0.32241,0.47133),(0.36177,0.47896),(0.3204,0.30441),(0.36028,0.48338),(0.32658,0.36875),(0.3534,0.45389),(0.32012,0.51944),%
      (0.33569,0.457),(0.34739,0.27409),(0.34144,0.21966),(0.36053,0.28597),(0.35589,0.44498),(0.32944,0.4222),(0.33057,0.41175),(0.33211,0.29538),%
      (0.34333,0.80926),(0.31363,0.42512),(0.31442,0.47391),(0.32872,0.23989),(0.33041,0.56637),(0.32858,0.58213)}%
    \planningPoints{planningFIT}{%
      (0.58117,0.37674),(0.59346,0.50297),(0.56507,0.56532),(0.57457,0.38929),(0.58498,0.41823),(0.57648,0.48683),(0.55694,0.27416),(0.55478,0.3475),%
      (0.58268,0.27075),(0.57233,0.68195),(0.58442,0.53655),(0.57123,0.39925),(0.58364,0.42753),(0.58104,0.28101),(0.5569,0.35598),(0.589,0.41813),%
      (0.56983,0.37854),(0.59593,0.51553),(0.55969,0.3807),(0.56189,0.5949),(0.58841,0.38384),(0.55757,0.5749),(0.59716,0.37299),(0.58373,0.39685),%
      (0.59272,0.41701),(0.5782,0.55995),(0.56145,0.42475)}%
    \planningPoints{planningABCITC}{%
      (0.82693,0.33834),(0.83558,0.14763),(0.81851,0.32436),(0.82848,0.27609),(0.8337,0.2353),(0.81,0.31077),(0.82363,0.22828),(0.80556,0.20018),%
      (0.82844,0.14835),(0.79248,0.18667),(0.82042,0.26026),(0.83299,0.21559),(0.80764,0.2748),(0.79321,0.15376),(0.81678,0.16116),(0.79188,0.31771),%
      (0.81389,0.17783),(0.81751,0.18755),(0.80807,0.11062),(0.78992,0.18902),(0.79215,0.31271),(0.81582,0.1464),(0.80141,0.27054),(0.81401,0.15664),%
      (0.81247,0.28563),(0.80005,0.21398),(0.81802,0.23308),(0.80254,0.20361),(0.80367,0.14773),(0.79297,0.19663),(0.83253,0.26845),(0.8028,0.33465),%
      (0.7932,0.17197),(0.79124,0.17692),(0.83738,0.24094),(0.79628,0.28478),(0.79059,0.23539),(0.79175,0.38452),(0.83089,0.25377),(0.79101,0.25398),%
      (0.79501,0.2945),(0.79828,0.23664),(0.81486,0.39933),(0.82685,0.32611),(0.79927,0.21404),(0.79338,0.35785)}%
    \planningWhisker{planningAIT}{(0.14286,0.35539)--(0.14286,0.30306)}%
    \planningWhisker{planningAIT}{(0.14286,0.53162)--(0.14286,0.58256)}%
    \planningWhisker{planningAIT}{(0.13095,0.30306)--(0.15476,0.30306)}%
    \planningWhisker{planningAIT}{(0.13095,0.58256)--(0.15476,0.58256)}%
    \planningBox{planningAIT}{(0.11905,0.35539)--(0.16667,0.35539)--(0.16667,0.36214)--(0.15476,0.45437)--(0.16667,0.53162)--(0.16667,0.53162)--(0.11905,0.53162)--(0.11905,0.53162)--(0.13095,0.45437)--(0.11905,0.36214)--(0.11905,0.35539)}%
    \planningMedian{(0.13095,0.45437)--(0.15476,0.45437)}%
    \planningWhisker{planningEIT}{(0.38095,0.3205)--(0.38095,0.21966)}%
    \planningWhisker{planningEIT}{(0.38095,0.48227)--(0.38095,0.58213)}%
    \planningWhisker{planningEIT}{(0.36905,0.21966)--(0.39286,0.21966)}%
    \planningWhisker{planningEIT}{(0.36905,0.58213)--(0.39286,0.58213)}%
    \planningBox{planningEIT}{(0.35714,0.3205)--(0.40476,0.3205)--(0.40476,0.39528)--(0.39286,0.44943)--(0.40476,0.48227)--(0.40476,0.48227)--(0.35714,0.48227)--(0.35714,0.48227)--(0.36905,0.44943)--(0.35714,0.39528)--(0.35714,0.3205)}%
    \planningMedian{(0.36905,0.44943)--(0.39286,0.44943)}%
    \planningWhisker{planningFIT}{(0.61905,0.37764)--(0.61905,0.27075)}%
    \planningWhisker{planningFIT}{(0.61905,0.50925)--(0.61905,0.68195)}%
    \planningWhisker{planningFIT}{(0.60714,0.27075)--(0.63095,0.27075)}%
    \planningWhisker{planningFIT}{(0.60714,0.68195)--(0.63095,0.68195)}%
    \planningBox{planningFIT}{(0.59524,0.37764)--(0.64286,0.37764)--(0.64286,0.37764)--(0.63095,0.41701)--(0.64286,0.45677)--(0.64286,0.50925)--(0.59524,0.50925)--(0.59524,0.45677)--(0.60714,0.41701)--(0.59524,0.37764)--(0.59524,0.37764)}%
    \planningMedian{(0.60714,0.41701)--(0.63095,0.41701)}%
    \planningWhisker{planningABCITC}{(0.85714,0.18689)--(0.85714,0.11062)}%
    \planningWhisker{planningABCITC}{(0.85714,0.28542)--(0.85714,0.39933)}%
    \planningWhisker{planningABCITC}{(0.84524,0.11062)--(0.86905,0.11062)}%
    \planningWhisker{planningABCITC}{(0.84524,0.39933)--(0.86905,0.39933)}%
    \planningBox{planningABCITC}{(0.83333,0.18689)--(0.88095,0.18689)--(0.88095,0.21254)--(0.86905,0.23534)--(0.88095,0.25815)--(0.88095,0.28542)--(0.83333,0.28542)--(0.83333,0.25815)--(0.84524,0.23534)--(0.83333,0.21254)--(0.83333,0.18689)}%
    \planningMedian{(0.84524,0.23534)--(0.86905,0.23534)}%
    \planningMean{(0.08097,0.44912)--(0.10497,0.44912)}%
    \planningMean{(0.30464,0.43353)--(0.32864,0.43353)}%
    \planningMean{(0.56917,0.43452)--(0.59317,0.43452)}%
    \planningMean{(0.81493,0.24011)--(0.83893,0.24011)}%
  }}
\newcommand{\planningSuccessROne}{%
  \planningPanel{\planningSuccessWidth}{\planningSuccessTitle}{0/0,.25/25,.5/50,.75/75,1/100}{%
    \planningBar{planningAIT}{0.142857}{0.18}%
    \planningBar{planningEIT}{0.380952}{0.44}%
    \planningBar{planningFIT}{0.619048}{0.54}%
    \planningBar{planningABCITC}{0.857143}{0.92}%
  }}

% aloha
\newcommand{\planningCostAloha}{%
  \planningPanel{\planningCostWidth}{\planningCostTitle}{0.11378/10,0.36506/20,0.61633/30,0.8676/40}{%
    \planningViolin{planningAIT}{%
      (0.14286,0.11623)--(0.14286,0.11623)--(0.14286,0.12031)--(0.14286,0.1244)--(0.14286,0.12849)--(0.14286,0.13258)--(0.14286,0.13667)--(0.14286,0.14075)--%
      (0.14286,0.14484)--(0.14286,0.14893)--(0.14286,0.15302)--(0.14286,0.15711)--(0.14286,0.16119)--(0.14286,0.16528)--(0.14286,0.16937)--(0.14286,0.17346)--%
      (0.14286,0.17754)--(0.14286,0.18163)--(0.14286,0.18572)--(0.14286,0.18981)--(0.14286,0.1939)--(0.14286,0.19798)--(0.14286,0.20207)--(0.14286,0.20616)--%
      (0.14286,0.21025)--(0.14286,0.21434)--(0.14286,0.21842)--(0.14286,0.22251)--(0.14286,0.2266)--(0.14286,0.23069)--(0.14286,0.23478)--(0.14286,0.23886)--%
      (0.14286,0.24295)--(0.14286,0.24704)--(0.14286,0.25113)--(0.14286,0.25521)--(0.14286,0.2593)--(0.14286,0.26339)--(0.14286,0.26748)--(0.14286,0.27157)--%
      (0.14286,0.27565)--(0.14286,0.27974)--(0.14286,0.28383)--(0.14286,0.28792)--(0.14286,0.29201)--(0.14286,0.29609)--(0.14286,0.30018)--(0.14286,0.30427)--%
      (0.14286,0.30836)--(0.14286,0.31245)--(0.14286,0.31653)--(0.14286,0.32062)--(0.14286,0.32471)--(0.14286,0.3288)--(0.14286,0.33288)--(0.14286,0.33697)--%
      (0.14286,0.34106)--(0.14286,0.34515)--(0.14286,0.34924)--(0.14286,0.35332)--(0.14286,0.35741)--(0.14286,0.3615)--(0.14286,0.36559)--(0.14286,0.36968)--%
      (0.14286,0.37376)--(0.14286,0.37785)--(0.14286,0.38194)--(0.14286,0.38603)--(0.14286,0.39012)--(0.14286,0.3942)--(0.14286,0.39829)--(0.14286,0.40238)--%
      (0.14286,0.40647)--(0.14286,0.41055)--(0.14286,0.41464)--(0.14286,0.41873)--(0.14286,0.42282)--(0.14286,0.42691)--(0.14286,0.43099)--(0.14286,0.43508)--%
      (0.14286,0.43917)--(0.14286,0.44326)--(0.14286,0.44735)--(0.14286,0.45143)--(0.14286,0.45552)--(0.14286,0.45961)--(0.14286,0.4637)--(0.14286,0.46779)--%
      (0.14286,0.47187)--(0.14286,0.47596)--(0.14286,0.48005)--(0.14286,0.48414)--(0.14286,0.48822)--(0.14286,0.49231)--(0.14286,0.4964)--(0.14286,0.50049)--%
      (0.14286,0.50458)--(0.14286,0.50866)--(0.14286,0.51275)--(0.14286,0.51684)--(0.14286,0.52093)--(0.14286,0.52502)--(0.14286,0.5291)--(0.14286,0.53319)--%
      (0.14286,0.53728)--(0.14286,0.54137)--(0.14286,0.54546)--(0.14286,0.54954)--(0.14286,0.55363)--(0.14286,0.55772)--(0.14286,0.56181)--(0.14286,0.56589)--%
      (0.14286,0.56998)--(0.14286,0.57407)--(0.14286,0.57816)--(0.14286,0.58225)--(0.14286,0.58633)--(0.14286,0.59042)--(0.14286,0.59451)--(0.14286,0.5986)--%
      (0.14286,0.60269)--(0.14286,0.60677)--(0.14286,0.61086)--(0.14286,0.61495)--(0.14286,0.61904)--(0.14286,0.62313)--(0.14286,0.62721)--(0.14286,0.6313)--%
      (0.14286,0.63539)--(0.14286,0.63948)--(0.14286,0.64356)--(0.14286,0.64765)--(0.14286,0.65174)--(0.14286,0.65583)--(0.14286,0.65992)--(0.14286,0.664)--%
      (0.14286,0.66809)--(0.14286,0.67218)--(0.14286,0.67627)--(0.14286,0.68036)--(0.14286,0.68444)--(0.14286,0.68853)--(0.14286,0.69262)--(0.14286,0.69671)--%
      (0.14286,0.7008)--(0.14286,0.70488)--(0.14286,0.70897)--(0.14286,0.71306)--(0.14286,0.71715)--(0.14286,0.72123)--(0.14286,0.72532)--(0.14286,0.72941)--%
      (0.14286,0.7335)--(0.14286,0.73759)--(0.14286,0.74167)--(0.14286,0.74576)--(0.14286,0.74985)--(0.14286,0.75394)--(0.14286,0.75803)--(0.14286,0.76211)--%
      (0.14286,0.7662)--(0.14286,0.77029)--(0.14286,0.77438)--(0.14286,0.77847)--(0.14286,0.78255)--(0.14286,0.78664)--(0.14286,0.79073)--(0.14286,0.79482)--%
      (0.14286,0.7989)--(0.14286,0.80299)--(0.14286,0.80708)--(0.14286,0.81117)--(0.14286,0.81526)--(0.14286,0.81934)--(0.14286,0.82343)--(0.14286,0.82752)--%
      (0.14286,0.83161)--(0.14286,0.8357)--(0.14286,0.83978)--(0.14286,0.84387)--(0.14286,0.84796)--(0.14286,0.85205)--(0.14286,0.85614)--(0.14286,0.86022)--%
      (0.14286,0.86431)--(0.14286,0.8684)--(0.14286,0.87249)--(0.14286,0.87657)--(0.14286,0.88066)--(0.14286,0.88475)--(0.14286,0.88884)--(0.14286,0.89293)--%
      (0.14286,0.89701)--(0.14286,0.9011)--(0.14286,0.90519)--(0.14286,0.90928)--(0.14286,0.91337)--(0.14286,0.91745)--(0.14286,0.92154)--(0.14286,0.92563)--%
      (0.14286,0.92972)--(0.14286,0.92972)--(0.14286,0.92972)--(0.14468,0.92563)--(0.1449,0.92154)--(0.14514,0.91745)--(0.14539,0.91337)--(0.14567,0.90928)--%
      (0.14597,0.90519)--(0.14629,0.9011)--(0.14664,0.89701)--(0.147,0.89293)--(0.14738,0.88884)--(0.14779,0.88475)--(0.14822,0.88066)--(0.14866,0.87657)--%
      (0.14913,0.87249)--(0.14961,0.8684)--(0.15011,0.86431)--(0.15063,0.86022)--(0.15115,0.85614)--(0.15169,0.85205)--(0.15224,0.84796)--(0.1528,0.84387)--%
      (0.15336,0.83978)--(0.15392,0.8357)--(0.15449,0.83161)--(0.15505,0.82752)--(0.15561,0.82343)--(0.15616,0.81934)--(0.1567,0.81526)--(0.15723,0.81117)--%
      (0.15775,0.80708)--(0.15826,0.80299)--(0.15875,0.7989)--(0.15923,0.79482)--(0.15969,0.79073)--(0.16013,0.78664)--(0.16055,0.78255)--(0.16096,0.77847)--%
      (0.16134,0.77438)--(0.16171,0.77029)--(0.16207,0.7662)--(0.16241,0.76211)--(0.16273,0.75803)--(0.16305,0.75394)--(0.16335,0.74985)--(0.16365,0.74576)--%
      (0.16395,0.74167)--(0.16424,0.73759)--(0.16453,0.7335)--(0.16482,0.72941)--(0.16512,0.72532)--(0.16543,0.72123)--(0.16575,0.71715)--(0.16609,0.71306)--%
      (0.16644,0.70897)--(0.16682,0.70488)--(0.16722,0.7008)--(0.16764,0.69671)--(0.1681,0.69262)--(0.16858,0.68853)--(0.1691,0.68444)--(0.16966,0.68036)--%
      (0.17026,0.67627)--(0.1709,0.67218)--(0.17158,0.66809)--(0.17231,0.664)--(0.17308,0.65992)--(0.1739,0.65583)--(0.17477,0.65174)--(0.17569,0.64765)--%
      (0.17666,0.64356)--(0.17767,0.63948)--(0.17873,0.63539)--(0.17985,0.6313)--(0.181,0.62721)--(0.1822,0.62313)--(0.18344,0.61904)--(0.18472,0.61495)--%
      (0.18603,0.61086)--(0.18737,0.60677)--(0.18874,0.60269)--(0.19013,0.5986)--(0.19153,0.59451)--(0.19294,0.59042)--(0.19435,0.58633)--(0.19575,0.58225)--%
      (0.19713,0.57816)--(0.19849,0.57407)--(0.19983,0.56998)--(0.20111,0.56589)--(0.20235,0.56181)--(0.20354,0.55772)--(0.20465,0.55363)--(0.20569,0.54954)--%
      (0.20664,0.54546)--(0.2075,0.54137)--(0.20826,0.53728)--(0.20891,0.53319)--(0.20944,0.5291)--(0.20985,0.52502)--(0.21014,0.52093)--(0.2103,0.51684)--%
      (0.21032,0.51275)--(0.2102,0.50866)--(0.20995,0.50458)--(0.20956,0.50049)--(0.20903,0.4964)--(0.20837,0.49231)--(0.20757,0.48822)--(0.20665,0.48414)--%
      (0.2056,0.48005)--(0.20443,0.47596)--(0.20315,0.47187)--(0.20177,0.46779)--(0.20029,0.4637)--(0.19872,0.45961)--(0.19708,0.45552)--(0.19536,0.45143)--%
      (0.19359,0.44735)--(0.19177,0.44326)--(0.1899,0.43917)--(0.18802,0.43508)--(0.18611,0.43099)--(0.18419,0.42691)--(0.18228,0.42282)--(0.18038,0.41873)--%
      (0.1785,0.41464)--(0.17665,0.41055)--(0.17483,0.40647)--(0.17306,0.40238)--(0.17134,0.39829)--(0.16968,0.3942)--(0.16808,0.39012)--(0.16655,0.38603)--%
      (0.16509,0.38194)--(0.1637,0.37785)--(0.16239,0.37376)--(0.16116,0.36968)--(0.16,0.36559)--(0.15893,0.3615)--(0.15793,0.35741)--(0.15702,0.35332)--%
      (0.15617,0.34924)--(0.1554,0.34515)--(0.15471,0.34106)--(0.15408,0.33697)--(0.15352,0.33288)--(0.15301,0.3288)--(0.15257,0.32471)--(0.15218,0.32062)--%
      (0.15183,0.31653)--(0.15153,0.31245)--(0.15127,0.30836)--(0.15105,0.30427)--(0.15086,0.30018)--(0.15069,0.29609)--(0.15054,0.29201)--(0.15041,0.28792)--%
      (0.15029,0.28383)--(0.15019,0.27974)--(0.15009,0.27565)--(0.14999,0.27157)--(0.1499,0.26748)--(0.1498,0.26339)--(0.1497,0.2593)--(0.14959,0.25521)--%
      (0.14948,0.25113)--(0.14936,0.24704)--(0.14922,0.24295)--(0.14908,0.23886)--(0.14893,0.23478)--(0.14877,0.23069)--(0.1486,0.2266)--(0.14841,0.22251)--%
      (0.14822,0.21842)--(0.14803,0.21434)--(0.14782,0.21025)--(0.14761,0.20616)--(0.1474,0.20207)--(0.14718,0.19798)--(0.14696,0.1939)--(0.14674,0.18981)--%
      (0.14652,0.18572)--(0.1463,0.18163)--(0.14609,0.17754)--(0.14588,0.17346)--(0.14567,0.16937)--(0.14547,0.16528)--(0.14528,0.16119)--(0.14509,0.15711)--%
      (0.14491,0.15302)--(0.14474,0.14893)--(0.14458,0.14484)--(0.14442,0.14075)--(0.14428,0.13667)--(0.14415,0.13258)--(0.14402,0.12849)--(0.1439,0.1244)--%
      (0.14379,0.12031)--(0.14286,0.11623)}%
    \planningViolin{planningEIT}{%
      (0.38095,0.1234)--(0.38095,0.1234)--(0.38095,0.12709)--(0.38095,0.13077)--(0.38095,0.13446)--(0.38095,0.13814)--(0.38095,0.14182)--(0.38095,0.14551)--%
      (0.38095,0.14919)--(0.38095,0.15288)--(0.38095,0.15656)--(0.38095,0.16025)--(0.38095,0.16393)--(0.38095,0.16762)--(0.38095,0.1713)--(0.38095,0.17499)--%
      (0.38095,0.17867)--(0.38095,0.18236)--(0.38095,0.18604)--(0.38095,0.18973)--(0.38095,0.19341)--(0.38095,0.1971)--(0.38095,0.20078)--(0.38095,0.20447)--%
      (0.38095,0.20815)--(0.38095,0.21184)--(0.38095,0.21552)--(0.38095,0.21921)--(0.38095,0.22289)--(0.38095,0.22657)--(0.38095,0.23026)--(0.38095,0.23394)--%
      (0.38095,0.23763)--(0.38095,0.24131)--(0.38095,0.245)--(0.38095,0.24868)--(0.38095,0.25237)--(0.38095,0.25605)--(0.38095,0.25974)--(0.38095,0.26342)--%
      (0.38095,0.26711)--(0.38095,0.27079)--(0.38095,0.27448)--(0.38095,0.27816)--(0.38095,0.28185)--(0.38095,0.28553)--(0.38095,0.28922)--(0.38095,0.2929)--%
      (0.38095,0.29659)--(0.38095,0.30027)--(0.38095,0.30396)--(0.38095,0.30764)--(0.38095,0.31133)--(0.38095,0.31501)--(0.38095,0.31869)--(0.38095,0.32238)--%
      (0.38095,0.32606)--(0.38095,0.32975)--(0.38095,0.33343)--(0.38095,0.33712)--(0.38095,0.3408)--(0.38095,0.34449)--(0.38095,0.34817)--(0.38095,0.35186)--%
      (0.38095,0.35554)--(0.38095,0.35923)--(0.38095,0.36291)--(0.38095,0.3666)--(0.38095,0.37028)--(0.38095,0.37397)--(0.38095,0.37765)--(0.38095,0.38134)--%
      (0.38095,0.38502)--(0.38095,0.38871)--(0.38095,0.39239)--(0.38095,0.39608)--(0.38095,0.39976)--(0.38095,0.40344)--(0.38095,0.40713)--(0.38095,0.41081)--%
      (0.38095,0.4145)--(0.38095,0.41818)--(0.38095,0.42187)--(0.38095,0.42555)--(0.38095,0.42924)--(0.38095,0.43292)--(0.38095,0.43661)--(0.38095,0.44029)--%
      (0.38095,0.44398)--(0.38095,0.44766)--(0.38095,0.45135)--(0.38095,0.45503)--(0.38095,0.45872)--(0.38095,0.4624)--(0.38095,0.46609)--(0.38095,0.46977)--%
      (0.38095,0.47346)--(0.38095,0.47714)--(0.38095,0.48083)--(0.38095,0.48451)--(0.38095,0.4882)--(0.38095,0.49188)--(0.38095,0.49556)--(0.38095,0.49925)--%
      (0.38095,0.50293)--(0.38095,0.50662)--(0.38095,0.5103)--(0.38095,0.51399)--(0.38095,0.51767)--(0.38095,0.52136)--(0.38095,0.52504)--(0.38095,0.52873)--%
      (0.38095,0.53241)--(0.38095,0.5361)--(0.38095,0.53978)--(0.38095,0.54347)--(0.38095,0.54715)--(0.38095,0.55084)--(0.38095,0.55452)--(0.38095,0.55821)--%
      (0.38095,0.56189)--(0.38095,0.56558)--(0.38095,0.56926)--(0.38095,0.57295)--(0.38095,0.57663)--(0.38095,0.58031)--(0.38095,0.584)--(0.38095,0.58768)--%
      (0.38095,0.59137)--(0.38095,0.59505)--(0.38095,0.59874)--(0.38095,0.60242)--(0.38095,0.60611)--(0.38095,0.60979)--(0.38095,0.61348)--(0.38095,0.61716)--%
      (0.38095,0.62085)--(0.38095,0.62453)--(0.38095,0.62822)--(0.38095,0.6319)--(0.38095,0.63559)--(0.38095,0.63927)--(0.38095,0.64296)--(0.38095,0.64664)--%
      (0.38095,0.65033)--(0.38095,0.65401)--(0.38095,0.6577)--(0.38095,0.66138)--(0.38095,0.66507)--(0.38095,0.66875)--(0.38095,0.67243)--(0.38095,0.67612)--%
      (0.38095,0.6798)--(0.38095,0.68349)--(0.38095,0.68717)--(0.38095,0.69086)--(0.38095,0.69454)--(0.38095,0.69823)--(0.38095,0.70191)--(0.38095,0.7056)--%
      (0.38095,0.70928)--(0.38095,0.71297)--(0.38095,0.71665)--(0.38095,0.72034)--(0.38095,0.72402)--(0.38095,0.72771)--(0.38095,0.73139)--(0.38095,0.73508)--%
      (0.38095,0.73876)--(0.38095,0.74245)--(0.38095,0.74613)--(0.38095,0.74982)--(0.38095,0.7535)--(0.38095,0.75718)--(0.38095,0.76087)--(0.38095,0.76455)--%
      (0.38095,0.76824)--(0.38095,0.77192)--(0.38095,0.77561)--(0.38095,0.77929)--(0.38095,0.78298)--(0.38095,0.78666)--(0.38095,0.79035)--(0.38095,0.79403)--%
      (0.38095,0.79772)--(0.38095,0.8014)--(0.38095,0.80509)--(0.38095,0.80877)--(0.38095,0.81246)--(0.38095,0.81614)--(0.38095,0.81983)--(0.38095,0.82351)--%
      (0.38095,0.8272)--(0.38095,0.83088)--(0.38095,0.83457)--(0.38095,0.83825)--(0.38095,0.84194)--(0.38095,0.84562)--(0.38095,0.8493)--(0.38095,0.85299)--%
      (0.38095,0.85667)--(0.38095,0.85667)--(0.38095,0.85667)--(0.38173,0.85299)--(0.38184,0.8493)--(0.38196,0.84562)--(0.38209,0.84194)--(0.38223,0.83825)--%
      (0.38239,0.83457)--(0.38256,0.83088)--(0.38274,0.8272)--(0.38294,0.82351)--(0.38315,0.81983)--(0.38338,0.81614)--(0.38362,0.81246)--(0.38387,0.80877)--%
      (0.38415,0.80509)--(0.38443,0.8014)--(0.38474,0.79772)--(0.38505,0.79403)--(0.38538,0.79035)--(0.38573,0.78666)--(0.38609,0.78298)--(0.38647,0.77929)--%
      (0.38686,0.77561)--(0.38726,0.77192)--(0.38768,0.76824)--(0.38811,0.76455)--(0.38856,0.76087)--(0.38902,0.75718)--(0.3895,0.7535)--(0.38999,0.74982)--%
      (0.3905,0.74613)--(0.39102,0.74245)--(0.39156,0.73876)--(0.39212,0.73508)--(0.3927,0.73139)--(0.39329,0.72771)--(0.3939,0.72402)--(0.39452,0.72034)--%
      (0.39517,0.71665)--(0.39584,0.71297)--(0.39652,0.70928)--(0.39722,0.7056)--(0.39794,0.70191)--(0.39867,0.69823)--(0.39942,0.69454)--(0.40019,0.69086)--%
      (0.40097,0.68717)--(0.40177,0.68349)--(0.40258,0.6798)--(0.4034,0.67612)--(0.40424,0.67243)--(0.40508,0.66875)--(0.40593,0.66507)--(0.4068,0.66138)--%
      (0.40767,0.6577)--(0.40855,0.65401)--(0.40943,0.65033)--(0.41033,0.64664)--(0.41123,0.64296)--(0.41214,0.63927)--(0.41306,0.63559)--(0.414,0.6319)--%
      (0.41494,0.62822)--(0.41589,0.62453)--(0.41686,0.62085)--(0.41784,0.61716)--(0.41883,0.61348)--(0.41984,0.60979)--(0.42087,0.60611)--(0.42191,0.60242)--%
      (0.42297,0.59874)--(0.42405,0.59505)--(0.42514,0.59137)--(0.42625,0.58768)--(0.42737,0.584)--(0.4285,0.58031)--(0.42964,0.57663)--(0.43078,0.57295)--%
      (0.43193,0.56926)--(0.43308,0.56558)--(0.43422,0.56189)--(0.43536,0.55821)--(0.43647,0.55452)--(0.43757,0.55084)--(0.43865,0.54715)--(0.43969,0.54347)--%
      (0.4407,0.53978)--(0.44167,0.5361)--(0.44259,0.53241)--(0.44346,0.52873)--(0.44427,0.52504)--(0.44502,0.52136)--(0.44571,0.51767)--(0.44632,0.51399)--%
      (0.44687,0.5103)--(0.44733,0.50662)--(0.44771,0.50293)--(0.44801,0.49925)--(0.44823,0.49556)--(0.44837,0.49188)--(0.44841,0.4882)--(0.44837,0.48451)--%
      (0.44825,0.48083)--(0.44804,0.47714)--(0.44775,0.47346)--(0.44738,0.46977)--(0.44693,0.46609)--(0.44641,0.4624)--(0.44581,0.45872)--(0.44514,0.45503)--%
      (0.44441,0.45135)--(0.44361,0.44766)--(0.44275,0.44398)--(0.44184,0.44029)--(0.44087,0.43661)--(0.43985,0.43292)--(0.43879,0.42924)--(0.43769,0.42555)--%
      (0.43654,0.42187)--(0.43536,0.41818)--(0.43415,0.4145)--(0.43291,0.41081)--(0.43164,0.40713)--(0.43035,0.40344)--(0.42903,0.39976)--(0.4277,0.39608)--%
      (0.42635,0.39239)--(0.425,0.38871)--(0.42363,0.38502)--(0.42226,0.38134)--(0.42089,0.37765)--(0.41952,0.37397)--(0.41816,0.37028)--(0.41681,0.3666)--%
      (0.41547,0.36291)--(0.41414,0.35923)--(0.41284,0.35554)--(0.41156,0.35186)--(0.41031,0.34817)--(0.40908,0.34449)--(0.40789,0.3408)--(0.40673,0.33712)--%
      (0.40561,0.33343)--(0.40453,0.32975)--(0.40348,0.32606)--(0.40248,0.32238)--(0.40153,0.31869)--(0.40061,0.31501)--(0.39974,0.31133)--(0.39891,0.30764)--%
      (0.39812,0.30396)--(0.39738,0.30027)--(0.39667,0.29659)--(0.396,0.2929)--(0.39537,0.28922)--(0.39478,0.28553)--(0.39421,0.28185)--(0.39368,0.27816)--%
      (0.39317,0.27448)--(0.39269,0.27079)--(0.39223,0.26711)--(0.39179,0.26342)--(0.39137,0.25974)--(0.39097,0.25605)--(0.39058,0.25237)--(0.3902,0.24868)--%
      (0.38984,0.245)--(0.38948,0.24131)--(0.38913,0.23763)--(0.38878,0.23394)--(0.38844,0.23026)--(0.3881,0.22657)--(0.38777,0.22289)--(0.38745,0.21921)--%
      (0.38712,0.21552)--(0.3868,0.21184)--(0.38649,0.20815)--(0.38618,0.20447)--(0.38587,0.20078)--(0.38557,0.1971)--(0.38528,0.19341)--(0.38499,0.18973)--%
      (0.38471,0.18604)--(0.38444,0.18236)--(0.38418,0.17867)--(0.38393,0.17499)--(0.38369,0.1713)--(0.38346,0.16762)--(0.38325,0.16393)--(0.38304,0.16025)--%
      (0.38284,0.15656)--(0.38266,0.15288)--(0.38249,0.14919)--(0.38233,0.14551)--(0.38219,0.14182)--(0.38205,0.13814)--(0.38193,0.13446)--(0.38181,0.13077)--%
      (0.38171,0.12709)--(0.38095,0.1234)}%
    \planningViolin{planningFIT}{%
      (0.61905,0.09216)--(0.61905,0.09216)--(0.61905,0.0965)--(0.61905,0.10083)--(0.61905,0.10516)--(0.61905,0.1095)--(0.61905,0.11383)--(0.61905,0.11816)--%
      (0.61905,0.1225)--(0.61905,0.12683)--(0.61905,0.13116)--(0.61905,0.1355)--(0.61905,0.13983)--(0.61905,0.14417)--(0.61905,0.1485)--(0.61905,0.15283)--%
      (0.61905,0.15717)--(0.61905,0.1615)--(0.61905,0.16583)--(0.61905,0.17017)--(0.61905,0.1745)--(0.61905,0.17883)--(0.61905,0.18317)--(0.61905,0.1875)--%
      (0.61905,0.19183)--(0.61905,0.19617)--(0.61905,0.2005)--(0.61905,0.20484)--(0.61905,0.20917)--(0.61905,0.2135)--(0.61905,0.21784)--(0.61905,0.22217)--%
      (0.61905,0.2265)--(0.61905,0.23084)--(0.61905,0.23517)--(0.61905,0.2395)--(0.61905,0.24384)--(0.61905,0.24817)--(0.61905,0.2525)--(0.61905,0.25684)--%
      (0.61905,0.26117)--(0.61905,0.26551)--(0.61905,0.26984)--(0.61905,0.27417)--(0.61905,0.27851)--(0.61905,0.28284)--(0.61905,0.28717)--(0.61905,0.29151)--%
      (0.61905,0.29584)--(0.61905,0.30017)--(0.61905,0.30451)--(0.61905,0.30884)--(0.61905,0.31318)--(0.61905,0.31751)--(0.61905,0.32184)--(0.61905,0.32618)--%
      (0.61905,0.33051)--(0.61905,0.33484)--(0.61905,0.33918)--(0.61905,0.34351)--(0.61905,0.34784)--(0.61905,0.35218)--(0.61905,0.35651)--(0.61905,0.36084)--%
      (0.61905,0.36518)--(0.61905,0.36951)--(0.61905,0.37385)--(0.61905,0.37818)--(0.61905,0.38251)--(0.61905,0.38685)--(0.61905,0.39118)--(0.61905,0.39551)--%
      (0.61905,0.39985)--(0.61905,0.40418)--(0.61905,0.40851)--(0.61905,0.41285)--(0.61905,0.41718)--(0.61905,0.42151)--(0.61905,0.42585)--(0.61905,0.43018)--%
      (0.61905,0.43452)--(0.61905,0.43885)--(0.61905,0.44318)--(0.61905,0.44752)--(0.61905,0.45185)--(0.61905,0.45618)--(0.61905,0.46052)--(0.61905,0.46485)--%
      (0.61905,0.46918)--(0.61905,0.47352)--(0.61905,0.47785)--(0.61905,0.48218)--(0.61905,0.48652)--(0.61905,0.49085)--(0.61905,0.49519)--(0.61905,0.49952)--%
      (0.61905,0.50385)--(0.61905,0.50819)--(0.61905,0.51252)--(0.61905,0.51685)--(0.61905,0.52119)--(0.61905,0.52552)--(0.61905,0.52985)--(0.61905,0.53419)--%
      (0.61905,0.53852)--(0.61905,0.54286)--(0.61905,0.54719)--(0.61905,0.55152)--(0.61905,0.55586)--(0.61905,0.56019)--(0.61905,0.56452)--(0.61905,0.56886)--%
      (0.61905,0.57319)--(0.61905,0.57752)--(0.61905,0.58186)--(0.61905,0.58619)--(0.61905,0.59052)--(0.61905,0.59486)--(0.61905,0.59919)--(0.61905,0.60353)--%
      (0.61905,0.60786)--(0.61905,0.61219)--(0.61905,0.61653)--(0.61905,0.62086)--(0.61905,0.62519)--(0.61905,0.62953)--(0.61905,0.63386)--(0.61905,0.63819)--%
      (0.61905,0.64253)--(0.61905,0.64686)--(0.61905,0.65119)--(0.61905,0.65553)--(0.61905,0.65986)--(0.61905,0.6642)--(0.61905,0.66853)--(0.61905,0.67286)--%
      (0.61905,0.6772)--(0.61905,0.68153)--(0.61905,0.68586)--(0.61905,0.6902)--(0.61905,0.69453)--(0.61905,0.69886)--(0.61905,0.7032)--(0.61905,0.70753)--%
      (0.61905,0.71186)--(0.61905,0.7162)--(0.61905,0.72053)--(0.61905,0.72487)--(0.61905,0.7292)--(0.61905,0.73353)--(0.61905,0.73787)--(0.61905,0.7422)--%
      (0.61905,0.74653)--(0.61905,0.75087)--(0.61905,0.7552)--(0.61905,0.75953)--(0.61905,0.76387)--(0.61905,0.7682)--(0.61905,0.77253)--(0.61905,0.77687)--%
      (0.61905,0.7812)--(0.61905,0.78554)--(0.61905,0.78987)--(0.61905,0.7942)--(0.61905,0.79854)--(0.61905,0.80287)--(0.61905,0.8072)--(0.61905,0.81154)--%
      (0.61905,0.81587)--(0.61905,0.8202)--(0.61905,0.82454)--(0.61905,0.82887)--(0.61905,0.83321)--(0.61905,0.83754)--(0.61905,0.84187)--(0.61905,0.84621)--%
      (0.61905,0.85054)--(0.61905,0.85487)--(0.61905,0.85921)--(0.61905,0.86354)--(0.61905,0.86787)--(0.61905,0.87221)--(0.61905,0.87654)--(0.61905,0.88087)--%
      (0.61905,0.88521)--(0.61905,0.88954)--(0.61905,0.89388)--(0.61905,0.89821)--(0.61905,0.90254)--(0.61905,0.90688)--(0.61905,0.91121)--(0.61905,0.91554)--%
      (0.61905,0.91988)--(0.61905,0.92421)--(0.61905,0.92854)--(0.61905,0.93288)--(0.61905,0.93721)--(0.61905,0.94154)--(0.61905,0.94588)--(0.61905,0.95021)--%
      (0.61905,0.95455)--(0.61905,0.95455)--(0.61905,0.95455)--(0.61977,0.95021)--(0.61987,0.94588)--(0.61999,0.94154)--(0.62011,0.93721)--(0.62025,0.93288)--%
      (0.62041,0.92854)--(0.62057,0.92421)--(0.62075,0.91988)--(0.62095,0.91554)--(0.62116,0.91121)--(0.62139,0.90688)--(0.62164,0.90254)--(0.6219,0.89821)--%
      (0.62217,0.89388)--(0.62246,0.88954)--(0.62277,0.88521)--(0.62309,0.88087)--(0.62342,0.87654)--(0.62377,0.87221)--(0.62413,0.86787)--(0.6245,0.86354)--%
      (0.62488,0.85921)--(0.62527,0.85487)--(0.62566,0.85054)--(0.62605,0.84621)--(0.62645,0.84187)--(0.62685,0.83754)--(0.62725,0.83321)--(0.62765,0.82887)--%
      (0.62803,0.82454)--(0.62841,0.8202)--(0.62879,0.81587)--(0.62914,0.81154)--(0.62949,0.8072)--(0.62982,0.80287)--(0.63013,0.79854)--(0.63043,0.7942)--%
      (0.6307,0.78987)--(0.63096,0.78554)--(0.63119,0.7812)--(0.63141,0.77687)--(0.6316,0.77253)--(0.63177,0.7682)--(0.63191,0.76387)--(0.63204,0.75953)--%
      (0.63215,0.7552)--(0.63224,0.75087)--(0.63232,0.74653)--(0.63238,0.7422)--(0.63244,0.73787)--(0.63248,0.73353)--(0.63253,0.7292)--(0.63257,0.72487)--%
      (0.63261,0.72053)--(0.63266,0.7162)--(0.63272,0.71186)--(0.6328,0.70753)--(0.6329,0.7032)--(0.63302,0.69886)--(0.63317,0.69453)--(0.63335,0.6902)--%
      (0.63357,0.68586)--(0.63383,0.68153)--(0.63414,0.6772)--(0.63449,0.67286)--(0.63489,0.66853)--(0.63535,0.6642)--(0.63587,0.65986)--(0.63645,0.65553)--%
      (0.63709,0.65119)--(0.63779,0.64686)--(0.63855,0.64253)--(0.63938,0.63819)--(0.64028,0.63386)--(0.64123,0.62953)--(0.64225,0.62519)--(0.64333,0.62086)--%
      (0.64446,0.61653)--(0.64565,0.61219)--(0.6469,0.60786)--(0.64819,0.60353)--(0.64953,0.59919)--(0.6509,0.59486)--(0.65232,0.59052)--(0.65376,0.58619)--%
      (0.65523,0.58186)--(0.65672,0.57752)--(0.65823,0.57319)--(0.65974,0.56886)--(0.66126,0.56452)--(0.66277,0.56019)--(0.66428,0.55586)--(0.66578,0.55152)--%
      (0.66725,0.54719)--(0.6687,0.54286)--(0.67012,0.53852)--(0.6715,0.53419)--(0.67284,0.52985)--(0.67414,0.52552)--(0.67538,0.52119)--(0.67657,0.51685)--%
      (0.67771,0.51252)--(0.67878,0.50819)--(0.67979,0.50385)--(0.68073,0.49952)--(0.68161,0.49519)--(0.68241,0.49085)--(0.68315,0.48652)--(0.68381,0.48218)--%
      (0.68439,0.47785)--(0.68491,0.47352)--(0.68535,0.46918)--(0.68572,0.46485)--(0.68601,0.46052)--(0.68624,0.45618)--(0.6864,0.45185)--(0.68649,0.44752)--%
      (0.68651,0.44318)--(0.68646,0.43885)--(0.68636,0.43452)--(0.68618,0.43018)--(0.68595,0.42585)--(0.68566,0.42151)--(0.68531,0.41718)--(0.68489,0.41285)--%
      (0.68443,0.40851)--(0.6839,0.40418)--(0.68332,0.39985)--(0.68269,0.39551)--(0.682,0.39118)--(0.68125,0.38685)--(0.68045,0.38251)--(0.6796,0.37818)--%
      (0.6787,0.37385)--(0.67775,0.36951)--(0.67675,0.36518)--(0.6757,0.36084)--(0.6746,0.35651)--(0.67346,0.35218)--(0.67227,0.34784)--(0.67105,0.34351)--%
      (0.66979,0.33918)--(0.66849,0.33484)--(0.66717,0.33051)--(0.66582,0.32618)--(0.66445,0.32184)--(0.66306,0.31751)--(0.66165,0.31318)--(0.66023,0.30884)--%
      (0.65881,0.30451)--(0.65739,0.30017)--(0.65597,0.29584)--(0.65456,0.29151)--(0.65316,0.28717)--(0.65177,0.28284)--(0.6504,0.27851)--(0.64905,0.27417)--%
      (0.64772,0.26984)--(0.64642,0.26551)--(0.64515,0.26117)--(0.6439,0.25684)--(0.64269,0.2525)--(0.64151,0.24817)--(0.64036,0.24384)--(0.63924,0.2395)--%
      (0.63816,0.23517)--(0.63711,0.23084)--(0.6361,0.2265)--(0.63512,0.22217)--(0.63417,0.21784)--(0.63326,0.2135)--(0.63238,0.20917)--(0.63153,0.20484)--%
      (0.63072,0.2005)--(0.62994,0.19617)--(0.62919,0.19183)--(0.62847,0.1875)--(0.62779,0.18317)--(0.62714,0.17883)--(0.62652,0.1745)--(0.62593,0.17017)--%
      (0.62537,0.16583)--(0.62484,0.1615)--(0.62434,0.15717)--(0.62387,0.15283)--(0.62343,0.1485)--(0.62302,0.14417)--(0.62264,0.13983)--(0.62228,0.1355)--%
      (0.62195,0.13116)--(0.62165,0.12683)--(0.62137,0.1225)--(0.62111,0.11816)--(0.62088,0.11383)--(0.62066,0.1095)--(0.62047,0.10516)--(0.6203,0.10083)--%
      (0.62014,0.0965)--(0.61905,0.09216)}%
    \planningViolin{planningABCITC}{%
      (0.85714,0.04545)--(0.85714,0.04545)--(0.85714,0.04748)--(0.85714,0.04951)--(0.85714,0.05153)--(0.85714,0.05356)--(0.85714,0.05559)--(0.85714,0.05761)--%
      (0.85714,0.05964)--(0.85714,0.06167)--(0.85714,0.06369)--(0.85714,0.06572)--(0.85714,0.06775)--(0.85714,0.06977)--(0.85714,0.0718)--(0.85714,0.07382)--%
      (0.85714,0.07585)--(0.85714,0.07788)--(0.85714,0.0799)--(0.85714,0.08193)--(0.85714,0.08396)--(0.85714,0.08598)--(0.85714,0.08801)--(0.85714,0.09004)--%
      (0.85714,0.09206)--(0.85714,0.09409)--(0.85714,0.09612)--(0.85714,0.09814)--(0.85714,0.10017)--(0.85714,0.1022)--(0.85714,0.10422)--(0.85714,0.10625)--%
      (0.85714,0.10827)--(0.85714,0.1103)--(0.85714,0.11233)--(0.85714,0.11435)--(0.85714,0.11638)--(0.85714,0.11841)--(0.85714,0.12043)--(0.85714,0.12246)--%
      (0.85714,0.12449)--(0.85714,0.12651)--(0.85714,0.12854)--(0.85714,0.13057)--(0.85714,0.13259)--(0.85714,0.13462)--(0.85714,0.13665)--(0.85714,0.13867)--%
      (0.85714,0.1407)--(0.85714,0.14272)--(0.85714,0.14475)--(0.85714,0.14678)--(0.85714,0.1488)--(0.85714,0.15083)--(0.85714,0.15286)--(0.85714,0.15488)--%
      (0.85714,0.15691)--(0.85714,0.15894)--(0.85714,0.16096)--(0.85714,0.16299)--(0.85714,0.16502)--(0.85714,0.16704)--(0.85714,0.16907)--(0.85714,0.17109)--%
      (0.85714,0.17312)--(0.85714,0.17515)--(0.85714,0.17717)--(0.85714,0.1792)--(0.85714,0.18123)--(0.85714,0.18325)--(0.85714,0.18528)--(0.85714,0.18731)--%
      (0.85714,0.18933)--(0.85714,0.19136)--(0.85714,0.19339)--(0.85714,0.19541)--(0.85714,0.19744)--(0.85714,0.19947)--(0.85714,0.20149)--(0.85714,0.20352)--%
      (0.85714,0.20554)--(0.85714,0.20757)--(0.85714,0.2096)--(0.85714,0.21162)--(0.85714,0.21365)--(0.85714,0.21568)--(0.85714,0.2177)--(0.85714,0.21973)--%
      (0.85714,0.22176)--(0.85714,0.22378)--(0.85714,0.22581)--(0.85714,0.22784)--(0.85714,0.22986)--(0.85714,0.23189)--(0.85714,0.23392)--(0.85714,0.23594)--%
      (0.85714,0.23797)--(0.85714,0.23999)--(0.85714,0.24202)--(0.85714,0.24405)--(0.85714,0.24607)--(0.85714,0.2481)--(0.85714,0.25013)--(0.85714,0.25215)--%
      (0.85714,0.25418)--(0.85714,0.25621)--(0.85714,0.25823)--(0.85714,0.26026)--(0.85714,0.26229)--(0.85714,0.26431)--(0.85714,0.26634)--(0.85714,0.26836)--%
      (0.85714,0.27039)--(0.85714,0.27242)--(0.85714,0.27444)--(0.85714,0.27647)--(0.85714,0.2785)--(0.85714,0.28052)--(0.85714,0.28255)--(0.85714,0.28458)--%
      (0.85714,0.2866)--(0.85714,0.28863)--(0.85714,0.29066)--(0.85714,0.29268)--(0.85714,0.29471)--(0.85714,0.29674)--(0.85714,0.29876)--(0.85714,0.30079)--%
      (0.85714,0.30281)--(0.85714,0.30484)--(0.85714,0.30687)--(0.85714,0.30889)--(0.85714,0.31092)--(0.85714,0.31295)--(0.85714,0.31497)--(0.85714,0.317)--%
      (0.85714,0.31903)--(0.85714,0.32105)--(0.85714,0.32308)--(0.85714,0.32511)--(0.85714,0.32713)--(0.85714,0.32916)--(0.85714,0.33119)--(0.85714,0.33321)--%
      (0.85714,0.33524)--(0.85714,0.33726)--(0.85714,0.33929)--(0.85714,0.34132)--(0.85714,0.34334)--(0.85714,0.34537)--(0.85714,0.3474)--(0.85714,0.34942)--%
      (0.85714,0.35145)--(0.85714,0.35348)--(0.85714,0.3555)--(0.85714,0.35753)--(0.85714,0.35956)--(0.85714,0.36158)--(0.85714,0.36361)--(0.85714,0.36563)--%
      (0.85714,0.36766)--(0.85714,0.36969)--(0.85714,0.37171)--(0.85714,0.37374)--(0.85714,0.37577)--(0.85714,0.37779)--(0.85714,0.37982)--(0.85714,0.38185)--%
      (0.85714,0.38387)--(0.85714,0.3859)--(0.85714,0.38793)--(0.85714,0.38995)--(0.85714,0.39198)--(0.85714,0.39401)--(0.85714,0.39603)--(0.85714,0.39806)--%
      (0.85714,0.40008)--(0.85714,0.40211)--(0.85714,0.40414)--(0.85714,0.40616)--(0.85714,0.40819)--(0.85714,0.41022)--(0.85714,0.41224)--(0.85714,0.41427)--%
      (0.85714,0.4163)--(0.85714,0.41832)--(0.85714,0.42035)--(0.85714,0.42238)--(0.85714,0.4244)--(0.85714,0.42643)--(0.85714,0.42846)--(0.85714,0.43048)--%
      (0.85714,0.43251)--(0.85714,0.43453)--(0.85714,0.43656)--(0.85714,0.43859)--(0.85714,0.44061)--(0.85714,0.44264)--(0.85714,0.44467)--(0.85714,0.44669)--%
      (0.85714,0.44872)--(0.85714,0.44872)--(0.85714,0.44872)--(0.85788,0.44669)--(0.85801,0.44467)--(0.85815,0.44264)--(0.85832,0.44061)--(0.8585,0.43859)--%
      (0.8587,0.43656)--(0.85893,0.43453)--(0.85919,0.43251)--(0.85947,0.43048)--(0.85978,0.42846)--(0.86013,0.42643)--(0.8605,0.4244)--(0.86091,0.42238)--%
      (0.86135,0.42035)--(0.86183,0.41832)--(0.86235,0.4163)--(0.8629,0.41427)--(0.86349,0.41224)--(0.86412,0.41022)--(0.86478,0.40819)--(0.86548,0.40616)--%
      (0.86622,0.40414)--(0.86699,0.40211)--(0.8678,0.40008)--(0.86864,0.39806)--(0.86951,0.39603)--(0.8704,0.39401)--(0.87133,0.39198)--(0.87228,0.38995)--%
      (0.87326,0.38793)--(0.87425,0.3859)--(0.87527,0.38387)--(0.8763,0.38185)--(0.87734,0.37982)--(0.8784,0.37779)--(0.87948,0.37577)--(0.88056,0.37374)--%
      (0.88166,0.37171)--(0.88276,0.36969)--(0.88387,0.36766)--(0.88499,0.36563)--(0.88613,0.36361)--(0.88727,0.36158)--(0.88843,0.35956)--(0.8896,0.35753)--%
      (0.89078,0.3555)--(0.89198,0.35348)--(0.89319,0.35145)--(0.89443,0.34942)--(0.89568,0.3474)--(0.89696,0.34537)--(0.89825,0.34334)--(0.89957,0.34132)--%
      (0.90091,0.33929)--(0.90226,0.33726)--(0.90363,0.33524)--(0.90502,0.33321)--(0.90641,0.33119)--(0.90781,0.32916)--(0.90921,0.32713)--(0.9106,0.32511)--%
      (0.91197,0.32308)--(0.91332,0.32105)--(0.91464,0.31903)--(0.91591,0.317)--(0.91713,0.31497)--(0.91829,0.31295)--(0.91938,0.31092)--(0.92039,0.30889)--%
      (0.92131,0.30687)--(0.92212,0.30484)--(0.92284,0.30281)--(0.92343,0.30079)--(0.92391,0.29876)--(0.92427,0.29674)--(0.9245,0.29471)--(0.9246,0.29268)--%
      (0.92458,0.29066)--(0.92444,0.28863)--(0.92417,0.2866)--(0.92379,0.28458)--(0.9233,0.28255)--(0.92271,0.28052)--(0.92203,0.2785)--(0.92126,0.27647)--%
      (0.92043,0.27444)--(0.91953,0.27242)--(0.91858,0.27039)--(0.91758,0.26836)--(0.91656,0.26634)--(0.91552,0.26431)--(0.91447,0.26229)--(0.91341,0.26026)--%
      (0.91236,0.25823)--(0.91133,0.25621)--(0.91031,0.25418)--(0.90931,0.25215)--(0.90834,0.25013)--(0.9074,0.2481)--(0.90649,0.24607)--(0.90561,0.24405)--%
      (0.90477,0.24202)--(0.90395,0.23999)--(0.90317,0.23797)--(0.90242,0.23594)--(0.9017,0.23392)--(0.901,0.23189)--(0.90032,0.22986)--(0.89966,0.22784)--%
      (0.89902,0.22581)--(0.89839,0.22378)--(0.89778,0.22176)--(0.89717,0.21973)--(0.89656,0.2177)--(0.89596,0.21568)--(0.89536,0.21365)--(0.89475,0.21162)--%
      (0.89413,0.2096)--(0.89351,0.20757)--(0.89287,0.20554)--(0.89222,0.20352)--(0.89155,0.20149)--(0.89086,0.19947)--(0.89015,0.19744)--(0.88943,0.19541)--%
      (0.88868,0.19339)--(0.88791,0.19136)--(0.88711,0.18933)--(0.88629,0.18731)--(0.88545,0.18528)--(0.88459,0.18325)--(0.88371,0.18123)--(0.88281,0.1792)--%
      (0.8819,0.17717)--(0.88097,0.17515)--(0.88003,0.17312)--(0.87909,0.17109)--(0.87814,0.16907)--(0.87719,0.16704)--(0.87625,0.16502)--(0.87532,0.16299)--%
      (0.8744,0.16096)--(0.87349,0.15894)--(0.8726,0.15691)--(0.87174,0.15488)--(0.87091,0.15286)--(0.87011,0.15083)--(0.86934,0.1488)--(0.8686,0.14678)--%
      (0.86791,0.14475)--(0.86725,0.14272)--(0.86663,0.1407)--(0.86606,0.13867)--(0.86552,0.13665)--(0.86503,0.13462)--(0.86457,0.13259)--(0.86416,0.13057)--%
      (0.86378,0.12854)--(0.86343,0.12651)--(0.86312,0.12449)--(0.86284,0.12246)--(0.86259,0.12043)--(0.86236,0.11841)--(0.86215,0.11638)--(0.86196,0.11435)--%
      (0.86178,0.11233)--(0.86162,0.1103)--(0.86147,0.10827)--(0.86133,0.10625)--(0.86119,0.10422)--(0.86105,0.1022)--(0.86092,0.10017)--(0.86078,0.09814)--%
      (0.86065,0.09612)--(0.86051,0.09409)--(0.86037,0.09206)--(0.86023,0.09004)--(0.86009,0.08801)--(0.85994,0.08598)--(0.85979,0.08396)--(0.85964,0.08193)--%
      (0.85949,0.0799)--(0.85934,0.07788)--(0.85919,0.07585)--(0.85905,0.07382)--(0.8589,0.0718)--(0.85876,0.06977)--(0.85863,0.06775)--(0.8585,0.06572)--%
      (0.85837,0.06369)--(0.85825,0.06167)--(0.85814,0.05964)--(0.85804,0.05761)--(0.85794,0.05559)--(0.85785,0.05356)--(0.85776,0.05153)--(0.85769,0.04951)--%
      (0.85762,0.04748)--(0.85714,0.04545)}%
    \planningPoints{planningAIT}{%
      (0.09297,0.70565),(0.11075,0.25931),(0.12183,0.65471),(0.12301,0.78214),(0.08444,0.49441),(0.07962,0.50401),(0.09444,0.5338),(0.08849,0.56107),%
      (0.09749,0.51249),(0.07854,0.44542),(0.08431,0.52348),(0.12368,0.78663),(0.0823,0.57713),(0.12218,0.51122),(0.08848,0.43923),(0.11531,0.61761),%
      (0.08202,0.50091),(0.0976,0.4675)}%
    \planningPoints{planningEIT}{%
      (0.34739,0.40838),(0.34144,0.49037),(0.36053,0.59859),(0.35589,0.39059),(0.32944,0.50168),(0.33057,0.35085),(0.33211,0.55123),(0.34333,0.45978),%
      (0.31363,0.40755),(0.31442,0.47442),(0.32872,0.74311),(0.33041,0.68159),(0.32858,0.47281),(0.34308,0.55128),(0.35536,0.45349),(0.32698,0.38355),%
      (0.33647,0.48641),(0.34689,0.57359),(0.33838,0.63926),(0.31884,0.39897),(0.31669,0.50439),(0.34458,0.23696),(0.33424,0.43881),(0.34632,0.639),%
      (0.33313,0.48079),(0.34555,0.63122),(0.34295,0.53368),(0.3188,0.53398),(0.35091,0.54675),(0.33173,0.30388)}%
    \planningPoints{planningFIT}{%
      (0.59593,0.227),(0.55969,0.50199),(0.56189,0.34771),(0.58841,0.51783),(0.55757,0.45417),(0.59716,0.53747),(0.58373,0.45117),(0.59272,0.47595),%
      (0.5782,0.4383),(0.56145,0.74483),(0.58883,0.49561),(0.59748,0.34951),(0.58041,0.76981),(0.59039,0.37209),(0.59561,0.33723),(0.5719,0.81971),%
      (0.58554,0.58376),(0.56747,0.41358),(0.59034,0.48299),(0.55439,0.4293),(0.58232,0.29789),(0.59489,0.33693),(0.56954,0.46924),(0.55511,0.52531),%
      (0.57868,0.36907),(0.55379,0.38899),(0.5758,0.40174),(0.57941,0.61304),(0.56997,0.69692),(0.55182,0.41755),(0.55406,0.46241),(0.57773,0.30079),%
      (0.56332,0.23864),(0.57592,0.52077),(0.57437,0.55598),(0.56196,0.35473),(0.57993,0.57232)}%
    \planningPoints{planningABCITC}{%
      (0.80254,0.22892),(0.80367,0.2388),(0.79297,0.3042),(0.83253,0.29079),(0.8028,0.18374),(0.7932,0.28328),(0.79124,0.18437),(0.83738,0.3918),%
      (0.79628,0.33675),(0.79059,0.30799),(0.79175,0.23451),(0.83089,0.29581),(0.79101,0.37445),(0.79501,0.21731),(0.79828,0.10238),(0.81486,0.17634),%
      (0.82685,0.23072),(0.79927,0.28084),(0.79338,0.15397),(0.82521,0.35377),(0.812,0.25126),(0.81666,0.29016),(0.79302,0.20153),(0.83613,0.29301),%
      (0.80266,0.20871),(0.80835,0.25701),(0.83672,0.36951),(0.80328,0.35961),(0.83732,0.28389),(0.8014,0.25219),(0.81327,0.34066),(0.79311,0.25038),%
      (0.8349,0.30668),(0.79736,0.32918),(0.83487,0.19969),(0.82143,0.31875),(0.81726,0.29369),(0.79133,0.21642),(0.81088,0.27945),(0.82556,0.2554),%
      (0.8264,0.35727),(0.7951,0.31328),(0.82716,0.32302),(0.83207,0.29174),(0.82414,0.2925),(0.80972,0.28091),(0.81127,0.33107),(0.79889,0.18004),%
      (0.81096,0.30124),(0.82413,0.27554)}%
    \planningWhisker{planningAIT}{(0.14286,0.49603)--(0.14286,0.43923)}%
    \planningWhisker{planningAIT}{(0.14286,0.60749)--(0.14286,0.70565)}%
    \planningWhisker{planningAIT}{(0.13095,0.43923)--(0.15476,0.43923)}%
    \planningWhisker{planningAIT}{(0.13095,0.70565)--(0.15476,0.70565)}%
    \planningBox{planningAIT}{(0.11905,0.49603)--(0.16667,0.49603)--(0.16667,0.49603)--(0.15476,0.51798)--(0.16667,0.55923)--(0.16667,0.60749)--(0.11905,0.60749)--(0.11905,0.55923)--(0.13095,0.51798)--(0.11905,0.49603)--(0.11905,0.49603)}%
    \planningMedian{(0.13095,0.51798)--(0.15476,0.51798)}%
    \planningWhisker{planningEIT}{(0.38095,0.41599)--(0.38095,0.23696)}%
    \planningWhisker{planningEIT}{(0.38095,0.55127)--(0.38095,0.74311)}%
    \planningWhisker{planningEIT}{(0.36905,0.23696)--(0.39286,0.23696)}%
    \planningWhisker{planningEIT}{(0.36905,0.74311)--(0.39286,0.74311)}%
    \planningBox{planningEIT}{(0.35714,0.41599)--(0.40476,0.41599)--(0.40476,0.44962)--(0.39286,0.48839)--(0.40476,0.52717)--(0.40476,0.55127)--(0.35714,0.55127)--(0.35714,0.52717)--(0.36905,0.48839)--(0.35714,0.44962)--(0.35714,0.41599)}%
    \planningMedian{(0.36905,0.48839)--(0.39286,0.48839)}%
    \planningWhisker{planningFIT}{(0.61905,0.36907)--(0.61905,0.227)}%
    \planningWhisker{planningFIT}{(0.61905,0.52531)--(0.61905,0.74483)}%
    \planningWhisker{planningFIT}{(0.60714,0.227)--(0.63095,0.227)}%
    \planningWhisker{planningFIT}{(0.60714,0.74483)--(0.63095,0.74483)}%
    \planningBox{planningFIT}{(0.59524,0.36907)--(0.64286,0.36907)--(0.64286,0.41385)--(0.63095,0.45417)--(0.64286,0.4945)--(0.64286,0.52531)--(0.59524,0.52531)--(0.59524,0.4945)--(0.60714,0.45417)--(0.59524,0.41385)--(0.59524,0.36907)}%
    \planningMedian{(0.60714,0.45417)--(0.63095,0.45417)}%
    \planningWhisker{planningABCITC}{(0.85714,0.23166)--(0.85714,0.15397)}%
    \planningWhisker{planningABCITC}{(0.85714,0.31196)--(0.85714,0.3918)}%
    \planningWhisker{planningABCITC}{(0.84524,0.15397)--(0.86905,0.15397)}%
    \planningWhisker{planningABCITC}{(0.84524,0.3918)--(0.86905,0.3918)}%
    \planningBox{planningABCITC}{(0.83333,0.23166)--(0.88095,0.23166)--(0.88095,0.26576)--(0.86905,0.28359)--(0.88095,0.30142)--(0.88095,0.31196)--(0.83333,0.31196)--(0.83333,0.30142)--(0.84524,0.28359)--(0.83333,0.26576)--(0.83333,0.23166)}%
    \planningMedian{(0.84524,0.28359)--(0.86905,0.28359)}%
    \planningMean{(0.08097,0.54871)--(0.10497,0.54871)}%
    \planningMean{(0.33539,0.49557)--(0.35939,0.49557)}%
    \planningMean{(0.58393,0.46682)--(0.60793,0.46682)}%
    \planningMean{(0.79054,0.27349)--(0.81454,0.27349)}%
  }}
\newcommand{\planningSuccessAloha}{%
  \planningPanel{\planningSuccessWidth}{\planningSuccessTitle}{0/0,.25/25,.5/50,.75/75,1/100}{%
    \planningBar{planningAIT}{0.142857}{0.36}%
    \planningBar{planningEIT}{0.380952}{0.58}%
    \planningBar{planningFIT}{0.619048}{0.72}%
    \planningBar{planningABCITC}{0.857143}{0.9}%
  }}

\definecolor{ink}{HTML}{25303B}
\newcommand{\creditlabel}[1]{%
  \ifnum#1=0 \textbf{(ours)}\else
    \ifcase#1\or\cite{aiticra}\or\cite{ait}\or\cite{fit}\fi
  \fi}
\newcommand{\planningPanel}[4]{#4}
\newcommand{\planningBar}[3]{%
  \pgfmathsetmacro{\yy}{-34-9.3*round(4.2*(#2-.142857))}

  \path[fill=#1!45,draw=#1!85!black,line width=.35pt] (32,\yy-4.65) rectangle ({32+94*#3},\yy+4.65);
  \node[anchor=west,font=\scriptsize] at (129,\yy) {\pgfmathtruncatemacro{\pct}{round(100*#3)}\pct\%};}
\newcommand{\sharedMetricLabels}{%
 \node[rotate=90,font=\footnotesize\bfseries] at (-13,50.5) {Solution Cost};
 \node[rotate=90,font=\footnotesize\bfseries] at (-13,-47.95) {Success Rate};}
\newcommand{\realTask}[4][]{%
\begin{tikzpicture}[x=1pt,y=1pt,every node/.style={inner sep=0pt,font=\scriptsize,text=ink}]
\if\relax\detokenize{#1}\relax
  \path[use as bounding box] (-6,-84) rectangle (151,108);
\else
  \path[use as bounding box] (-18,-84) rectangle (151,108);
\fi
#1
\node[font=\scriptsize\mdseries\unboldmath,text=black] at (76,-77) {(#3) #4-Planning Results};
\renewcommand{\planningPanel}[4]{%
 \begin{scope}[shift={(13,0)},x=135pt,y=101pt]
 \foreach \tick/\val in {##3}{
 \draw[ink,line width=.4pt] (0,\tick)--(-2pt,\tick);
 \node[anchor=east] at (-3pt,\tick){\val};}
 ##4
 \draw[ink,line width=.45pt] (0,1)--(0,0)--(1,0);
 \foreach \pos/\nm/\refid in {.142857/AIT/1,.380952/EIT/2,.619048/FIT/3,.857143/HBT/0}{
 \node at (\pos,-6pt) {\nm\textsuperscript{*}};
 \node at (\pos,-15pt) {\creditlabel{\refid}};}
 \end{scope}}
\csname planningCost#2\endcsname
\foreach \y/\nm in {-34/AIT,-43.3/EIT,-52.6/FIT,-61.9/HBT}{\node[anchor=east] at (28,\y) {\nm\textsuperscript{*}};}
\renewcommand{\planningPanel}[4]{##4}
\csname planningSuccess#2\endcsname
\end{tikzpicture}}
\noindent\resizebox{\linewidth}{!}{\hbox to 484pt{\realTask[\sharedMetricLabels]{Aloha}{d}{Loading Box in $\mathbb{R}^{12}$}\hfil\realTask{GOne}{e}{Display Gap in $\mathbb{R}^{14}$}\hfil\realTask{ROne}{f}{Cabinet Shelf in $\mathbb{R}^{18}$}}}\par
\endgroup

  \endgroup
  \caption[Real-world manipulation tasks and planning results]{Real-world manipulation tasks and planning results. In (a)--(c), the exponent of $\mathbb{R}$ gives the planning-space dimension, MaxTime denotes the time limit per trial, and $\Delta T$ is the mean time between consecutive displayed frames. In (d)--(f), the upper plots show recorded solution costs and the lower bars show planning success rates over 50 trials. Shaded violin plots show the cost distributions, dots indicate individual cost records, and black lines mark the medians. \FigVideoText{Videos comparing robot trajectories generated by HBT* and other planners in these experiments are available at:} \href{https://robotzld-lab.github.io/HoneyBee_Tree}{\FigVideoText{\textcolor{blue}{https://robotzld-lab.github.io/HoneyBee\_Tree}}}}
  \label{fig:real-world-planning}
  \newpage
\endgroup

\FloatBarrier

% !TeX root = ../main.tex
\section{DISCUSSION}

\subsection{Comparison with SOTA Planners}

We compared \planner{} with the SOTA planners across 12 simulated planning problems and three real-world manipulation tasks. In simulation, \planner{} achieved the shortest median initial solution time in all 12 cases and the lowest median initial solution cost in 10 (Tab.~\ref{tab:simulation-benchmark-summary}). In the Dividing Walls benchmark, the reduction in median initial solution time relative to FIT* increased from 22.16\% in $\mathbb{R}^{4}$ to 47.45\% in $\mathbb{R}^{32}$. This trend suggests that \planner{} is particularly effective in high-dimensional environments with multiple narrow passages.

In the three real-world tasks, FIT* achieved the highest planning success rate and the lowest median solution cost among the reference planners (Fig.~\ref{fig:real-world-planning}d--f). Compared with FIT*, \planner{} increased the planning success rate by 25.00\% and reduced the median solution cost by approximately 28.83\% in the box loading task. In the display gap task, \planner{} achieved a 100\% planning success rate, 11.11\% higher than that of FIT*, and reduced the median solution cost by approximately 49.81\%. In the cabinet transfer task, \planner{} increased the planning success rate by 70.37\% and reduced the median solution cost by approximately 37.54\%.

These results highlight the effectiveness of \planner{} in finding high-quality feasible paths under strict planning time limits, particularly for high-DOF robotic manipulation in confined spaces.

\subsection{Role of Honeybee-Inspired Sampling and Adaptive Bidirectional Search}

The adaptive bidirectional search mechanism allows \planner{} to explore the configuration space from both the start and the goal, facilitating early path discovery. A successful initial connection provides an upper bound on the solution cost, allowing subsequent informed sampling to focus on regions that may yield shorter paths.

Inspired by the collective foraging behavior of honeybees, the adaptive sampling strategy allocates more samples to promising regions according to their contributions to the search. In a narrow passage, a sample may become useful only after subsequent batches supply nearby configurations. Delayed credit assignment allows \planner{} to account for these later contributions when updating regional quality estimates. This feedback may help the planner maintain sampling near a passage where the search still needs additional connections. Together, these mechanisms are designed to balance early path discovery and subsequent path optimization.

\subsection{Limitations and Future Work}

Although \planner{} consistently achieved shorter median initial solution times, its advantages in final solution cost were less consistent. For instance, in DW-$\mathbb{R}^{32}$, the median initial solution cost of \planner{} was 16.35\% lower than that of FIT*, whereas its median final solution cost was 10.55\% higher than that of EIT* (Tab.~\ref{tab:simulation-benchmark-summary}). Further refinement of the regional sampling strategy could improve the balance between rapid initial exploration and subsequent path optimization.

The effectiveness of delayed credit assignment depends on whether the search has an opportunity to use previously generated samples. Pruning may remove samples before the planner can evaluate their contributions, and tracking sample origins and regional quality adds computational overhead. Since the initial bidirectional connection can yield a feasible path before regional sampling begins, the aggregate results cannot isolate the contribution of delayed feedback to initial path discovery. Ablation studies are needed to quantify the individual contributions of the proposed mechanisms.

The current implementation focuses on geometric path planning in static environments. The reported planning success rates do not establish how often the robots successfully execute the planned motions. Extending \planner{} to dynamic environments and incorporating additional optimization objectives, such as obstacle clearance and energy efficiency, could broaden its applicability to practical robotic systems.

\section{CONCLUSION}

In this article, we proposed Honeybee Tree (\planner{}), a sampling-based motion planner inspired by the foraging and recruitment behaviors of honeybees. The honeybee-inspired adaptive sampling strategy concentrates samples in promising regions, the delayed credit assignment mechanism refines regional quality estimates across batches, and the adaptive bidirectional search mechanism facilitates early path discovery and subsequent path optimization. Through extensive simulations across multiple dimensions and real-world experiments, we demonstrated that \planner{} consistently achieves faster initial path convergence and generally shorter initial path lengths than popular SOTA algorithms. Furthermore, the high planning success rates across real-world manipulation tasks demonstrate the effectiveness and practical potential of \planner{} for high-dimensional motion planning in confined spaces.

In future work, we plan to integrate \planner{} into OMPL 2.0~\cite{ompl2}, making it accessible to the broader motion planning community. Moreover, further experiments across a broader range of real-world motion planning tasks could demonstrate the potential of \planner{} in practical robotic applications.

% !TeX root = ../main.tex
\clearpage
\section*{ACKNOWLEDGMENTS}

\textbf{Author contributions:} Conceptualization: L.Z., Y.C., and T.S. Methodology: L.Z., Y.C., and F.W. Software: L.Z. and Y.C. Validation: Y.C. and F.W. Visualization: L.Z. and Y.C. Supervision: T.S., Z.B., J.H., Z.M., and A.K. Writing---original draft: L.Z. and Y.C. Writing---review and editing: L.Z., Y.C., T.S., F.W., Z.B., J.H., Z.M., and A.K.\par
\textbf{Funding.} This work was supported by the project “Research on Key Technologies and Development of General-Purpose Intelligent Robots for Factory-Based Fruit and Vegetable Production” under the Agricultural Science and Technology Program of Shanghai’s 2024 Science and Technology Innovation Action Plan (Grant No.~24N32800100).\par
\textbf{Competing interests:} The authors declare that they have no competing interests.

% !TeX root = ../main.tex
\section*{DATA AVAILABILITY}
\begingroup\raggedright The source code and experimental configurations of \planner{} are available at: \mbox{\url{https://github.com/RobotzLd-lab/HoneyBee_Tree}}\newline A website showcasing our method and experimental results is available at: \url{https://robotzld-lab.github.io/HoneyBee_Tree}\newline The simulation and real-world experimental data collected by the authors are available upon reasonable request to the corresponding author. Any additional inquiries regarding the data can be directed to the corresponding author.\par\endgroup

\bibliographystyle{IEEEtran}
\bibliography{reference}
\thispagestyle{fancy}
\end{document}